\ifdefined\PMISFASTPREVIEW\else
\documentclass[11pt,a4paper]{article}
\fi
\usepackage[a4paper,left=25mm,right=25mm,top=25mm,bottom=25mm,headheight=14pt,headsep=8mm,footskip=10mm]{geometry}
\usepackage[T1]{fontenc}
\usepackage[utf8]{inputenc}
\usepackage{mathptmx}
\usepackage[scaled=0.92]{helvet}
\usepackage{amsmath}
\usepackage{amsfonts}
\usepackage{textcomp}
\usepackage{microtype}
\usepackage[table]{xcolor}
\usepackage{graphicx}
\usepackage{booktabs}
\usepackage{array}
\usepackage{longtable}
\usepackage{enumitem}
\usepackage{needspace}
\usepackage{placeins}
\usepackage{ragged2e}
\usepackage{url}
\usepackage{titlesec}
\usepackage{fancyhdr}
\usepackage{lineno}

\usepackage[backend=biber,style=authoryear,sorting=nyt,maxcitenames=2,mincitenames=1,doi=true,url=true]{biblatex}
\usepackage[hidelinks]{hyperref}
\DeclareUnicodeCharacter{2212}{\ensuremath{-}}
\DeclareUnicodeCharacter{03B4}{\ensuremath{\delta}}
\DeclareUnicodeCharacter{0394}{\ensuremath{\Delta}}
\DeclareUnicodeCharacter{2032}{\ensuremath{'}}
\DeclareUnicodeCharacter{1D4AE}{\ensuremath{\mathcal{S}}}
\DeclareUnicodeCharacter{207B}{\textsuperscript{\ensuremath{-}}}
\DeclareUnicodeCharacter{00B7}{\ensuremath{\cdot}}
\DeclareUnicodeCharacter{2248}{\ensuremath{\approx}}
\DeclareUnicodeCharacter{2113}{\ensuremath{\ell}}
\DeclareUnicodeCharacter{2208}{\ensuremath{\in}}
\DeclareUnicodeCharacter{2265}{\ensuremath{\geq}}
\DeclareUnicodeCharacter{2264}{\ensuremath{\leq}}
\DeclareUnicodeCharacter{00B3}{\textsuperscript{3}}
\DeclareUnicodeCharacter{2076}{\textsuperscript{6}}
\DeclareUnicodeCharacter{00B1}{\ensuremath{\pm}}
\DeclareUnicodeCharacter{207F}{\textsuperscript{\textit{n}}}
\DeclareUnicodeCharacter{03C1}{\ensuremath{\rho}}
\DeclareUnicodeCharacter{2078}{\textsuperscript{8}}
\DeclareUnicodeCharacter{00B9}{\textsuperscript{1}}
\DeclareUnicodeCharacter{2074}{\textsuperscript{4}}
\DeclareUnicodeCharacter{03B5}{\ensuremath{\varepsilon}}
\DeclareUnicodeCharacter{2192}{\ensuremath{\rightarrow}}
\DeclareUnicodeCharacter{00D7}{\ensuremath{\times}}
\titleformat{\section}{\normalfont\large\bfseries}{\thesection}{0.6em}{}
\titleformat{\subsection}{\normalfont\normalsize\bfseries}{\thesubsection}{0.6em}{}
\titleformat{\subsubsection}{\normalfont\normalsize\bfseries\itshape}{\thesubsubsection}{0.6em}{}
\titlespacing*{\section}{0pt}{2.0ex plus 0.6ex minus 0.3ex}{1.0ex plus 0.2ex}
\titlespacing*{\subsection}{0pt}{1.6ex plus 0.5ex minus 0.3ex}{0.7ex plus 0.2ex}
\titlespacing*{\subsubsection}{0pt}{1.2ex plus 0.4ex minus 0.2ex}{0.5ex}

\setlist{nosep,leftmargin=*,topsep=2pt}
\hypersetup{pdftitle={Exact test-trial copies in motor-imagery EEG benchmarks: controlled effects on scores and decoder rankings, and a separate-run test of model selection},pdfsubject={Preprint},pdfauthor={Ali Amini, Ali Beikmohammadi, Ali Motie Nasrabadi, Robertas Damaševičius},pdfcreator={},pdfproducer={}}
\ifdefined\PMISSUPPLEMENTONLY
\hypersetup{pdftitle={Supplementary Information: Exact test-trial copies in motor-imagery EEG benchmarks: controlled effects on scores and decoder rankings, and a separate-run test of model selection}}
\fi
\long\def\pmisskiparticle#1\pmisendarticle{}
\let\pmisendarticle\relax
\def\pmisendmainview{\end{document}}

\newcounter{algline}
\newlength{\algindent}
\newcommand{\algrule}{\par\noindent\rule{\linewidth}{0.6pt}\par}
\newcommand{\algpart}[1]{\par\noindent #1}
\newcommand{\algio}[2]{\par\hangindent=4.2em\hangafter=1\noindent\makebox[4.2em][l]{\textbf{#1}}\ignorespaces #2}
\newcommand{\algstep}[2][0]{\par\stepcounter{algline}\hangindent=\dimexpr 3.8em+#1\algindent\relax\hangafter=1\noindent\makebox[1.3em][r]{\scriptsize\thealgline}\hspace*{\dimexpr 0.9em+#1\algindent\relax}\ignorespaces #2}
\newcommand{\algnote}[1]{{\unskip\nobreak\hfill\penalty50\hskip1em\null\nobreak\hfill\mbox{\itshape\ensuremath{\triangleright}~#1}\parfillskip=0pt\par}}
\newenvironment{pmisalgorithmcont}[1]{\begin{table}[!htb]\setlength{\parskip}{2pt}\linespread{1.0}\small\RaggedRight\algrule #1\par\vspace{-3pt}\algrule}{\par\vspace{-3pt}\algrule\end{table}}
\newenvironment{pmisalgorithm}[1]{\setcounter{algline}{0}\begin{pmisalgorithmcont}{#1}}{\end{pmisalgorithmcont}}
\begin{document}
\ifdefined\PMISFASTPREVIEW
\fancyhead[R]{\footnotesize\bfseries TITLE+ABSTRACT ONLY}
\fi
\ifdefined\PMISSUPPLEMENTONLY\expandafter\pmisskiparticle\fi
\begin{refsection}

\begin{center}{\LARGE\bfseries Exact test-trial copies in motor-imagery EEG benchmarks: controlled effects on scores and decoder rankings, and a separate-run test of model selection\par}\vspace{8pt}{\normalsize Ali Amini\textsuperscript{1}, Ali Beikmohammadi\textsuperscript{2*}, Ali Motie Nasrabadi\textsuperscript{3}, Robertas Damaševičius\textsuperscript{1}\par}\vspace{6pt}{\footnotesize\textsuperscript{1}Centre of Real Time Computer Systems, Faculty of Informatics, Kaunas University of Technology, Kaunas, Lithuania.\par\textsuperscript{2}Department of Computer and Systems Sciences, Stockholm University, Stockholm, Sweden.\par\textsuperscript{3}Department of Biomedical Engineering, Faculty of Engineering, Shahed University, Tehran, Iran.\par\vspace{3pt}\textsuperscript{*}Corresponding author: Ali Beikmohammadi (\href{mailto:beikmohammadi@dsv.su.se}{beikmohammadi@dsv.su.se}).\par}\vspace{4pt}\end{center}

\begin{abstract}

Exact copies of test trials in training data can inflate electroencephalography (EEG) decoding accuracy, distort decoder rankings and alter model selection. We investigated these consequences using four public motor-imagery datasets and five decoder architectures. Fixed-support identity swaps showed that, relative to a matched partner-trial copy, a trial's own copy increased its mean correct-class probability in every participant at the final-epoch or deterministic linear read-out, with mean effects ranging from 1.18 to 34.20 probability points on the respective pipelines' scales. On matched Lee2019 training sets, own-copy exposure changed 17.9--29.6~\% of scored-trial decisions between correct and incorrect, compared with 1.1--4.0~\% under placebo swaps. In HS-Stroke, natural duplicates inflated balanced accuracy (BA) by 2.25, 9.40 and 19.25 percentage points for tangent-space logistic regression, EEGNet and ShallowConvNet, respectively, reversing the ranking of the two convolutional decoders (distortion: 9.85 BA points; 95~\% CI [8.28, 11.43]). Direct exposure accounted for 12.18 of EEGNet's 14.15 BA points of inflation on exposed trials along a half-density decomposition path. Single-copy effects only partially predicted sliding-window inflation and did not reliably predict ranking distortion. In a separate-run evaluation involving 83 participants, contamination changed the early-stopped model selection but not the final-epoch selection. The estimated cost of the early-stopped selection change was 9.01 BA points (95~\% re-selection interval [0.00, 11.16]), leaving its statistical significance inconclusive. These findings highlight the need to assess performance inflation, decoder rankings and model-selection changes separately, and to evaluate the cost of model selection on uncontaminated data.

\end{abstract}

\ifdefined\PMISFASTPREVIEW
\expandafter\endinput\fi


\section{Introduction}

Benchmarks of electroencephalography (EEG) decoders are used not only to report accuracy but also to compare decoders and to choose one. When exact copies of test trials are present in a decoder's training data, its reported accuracy is not a valid estimate of performance on unseen trials; inflation by duplicated test data is a known problem \parencite{Barz2020,Magar2022}. Whether the resulting comparison, or the choice based on it, is also wrong is a separate question that inflated scores alone cannot answer. If copies inflate all decoders equally, every score is too high but the order of the decoders is preserved. If the inflation is unequal, two decoders can exchange places without changing which one ranks first. Even when the first-ranked decoder changes, the new choice need not perform worse on data that played no part in making it. Score inflation, reordering, a changed choice and the cost of that choice are therefore distinct claims, and each requires its own evidence.

This study investigates these consequences through controlled exposure to exact copies of test trials. The effect of an individual copy is measured relative to a matched partner-trial copy while maintaining the size, class distribution and run composition of the training set. This experimental design enables systematic investigation of how individual decoding pipelines respond to trial duplication and how these effects translate into benchmark-level performance, decoder rankings and model selection.

Exact duplicates also occur in public motor-imagery releases. Examples are the byte-identical runs in Shin2022 \parencite{Shin2022,BCIReport2026} and the runs repeated within sessions in the first public version of HS-Stroke \parencite{Lu2026}, which its producers have since removed \parencite{Luo2026}; both sets of duplicates were reported by others. These releases make the question practically relevant. The effect of duplicates on an EEG benchmark is also difficult to anticipate. Cohorts are small, so a single benchmark can determine which architecture a study adopts, and decoders differ widely in how strongly they fit individual trials, so the same copies need not inflate them equally. In addition, a copy has two distinct effects: it exposes the decoder to the trial on which it will be scored (exposure), and it adds a further training example from that trial's run and class (added support). Which of the two drives benchmark inflation may determine whether the problem can be diagnosed from single trials; Section 4.4 tests this possibility.

Several parts of this problem have been studied before. Leakage inflates EEG decoding accuracy by amounts that differ between models \parencite{Kilgallen2025,DelPup2025}, and the effect of a training sample on its own prediction is known as self-influence or memorisation \parencite{Feldman2020,Zhang2023}. \textcite{Xiao2026} showed that contamination rarely reorders language-model leaderboards unless it is unequal across models. The closest study is that of \textcite{Cui2026}, who showed that reusing the same experimental materials across participants inflates cross-participant EEG decoding accuracy and can change which method a benchmark ranks first. In a nested experiment, they also chose a model on validation data with shared or with new materials and scored both choices on an untouched outer test set, which is a direct precedent for scoring a contaminated choice on clean data (Section 2.4). These studies motivate tracing the consequences of exact copies of individual scored trials within participants.

The novelty of this study lies in following exact copies of the scored trials themselves, within participants and under controlled exposure, from a single prediction to the selected architecture. Four elements are combined for this purpose. First, a fixed-support identity swap with exact refits compares two training sets that differ, by design, only in which of two matched scored trials is copied. Second, a randomised split-half design separates own-copy exposure from added support along a specified path. Third, ranking distortion is measured directly, and two pre-specified forecasts test how far single-copy effects predict benchmark behaviour. Fourth, an architecture is selected for each participant by cross-fitting on the other participants and is evaluated on a physically separate, clean recording run, with the selection repeated when its uncertainty is estimated. To our knowledge, the specific question addressed by this last element has not been tested: do exact copies of the scored trials themselves, in the within-participant training data used to select an EEG decoder, lead to a worse choice on a separate, clean recording run?

We therefore ask how exact copies of scored test trials change what a benchmark reports and which architecture it selects. The question has four parts, each with its own quantity and design (Figure 1a; Table 2):

\begin{itemize}
\item Q1: How much are scores inflated, and how much of the inflation is due to exposure and how much to added support?
\item Q2: Does the order of decoders change?
\item Q3: Does the selected architecture change?
\item Q4: Is the contaminated choice worse on clean data? A contaminated benchmark can give only an apparent answer, on its own trials; a direct answer requires a separate clean run.
\end{itemize}

None of these answers implies the next, so each was measured directly. We also tested whether a trial-level measurement, the effect of one copy on its own trial, forecasts the benchmark-level answers. The study makes three contributions:

\begin{enumerate}
\item We quantify the effect of a scored trial's own copy using fixed-support identity swaps and full refits, validate the trial-level measurement, and estimate exposure and support contributions through a randomised split-half design along a specified allocation path (Sections 3.9 and 4.1--4.2).
\item We investigate how unequal inflation affects decoder rankings and model selection, and test two pre-specified forecasts from single-copy effects under overlapping-window and controlled-dose conditions (Sections 4.3--4.4).
\item We evaluate the cost of contamination-driven model selection on a physically separate clean recording run in a previously unexamined cohort, using cross-fitted architecture selection, clean refits and uncertainty estimation that repeats the selection procedure (Section 4.5).
\end{enumerate}

\begin{figure}[!tbp]
\centering
\includegraphics{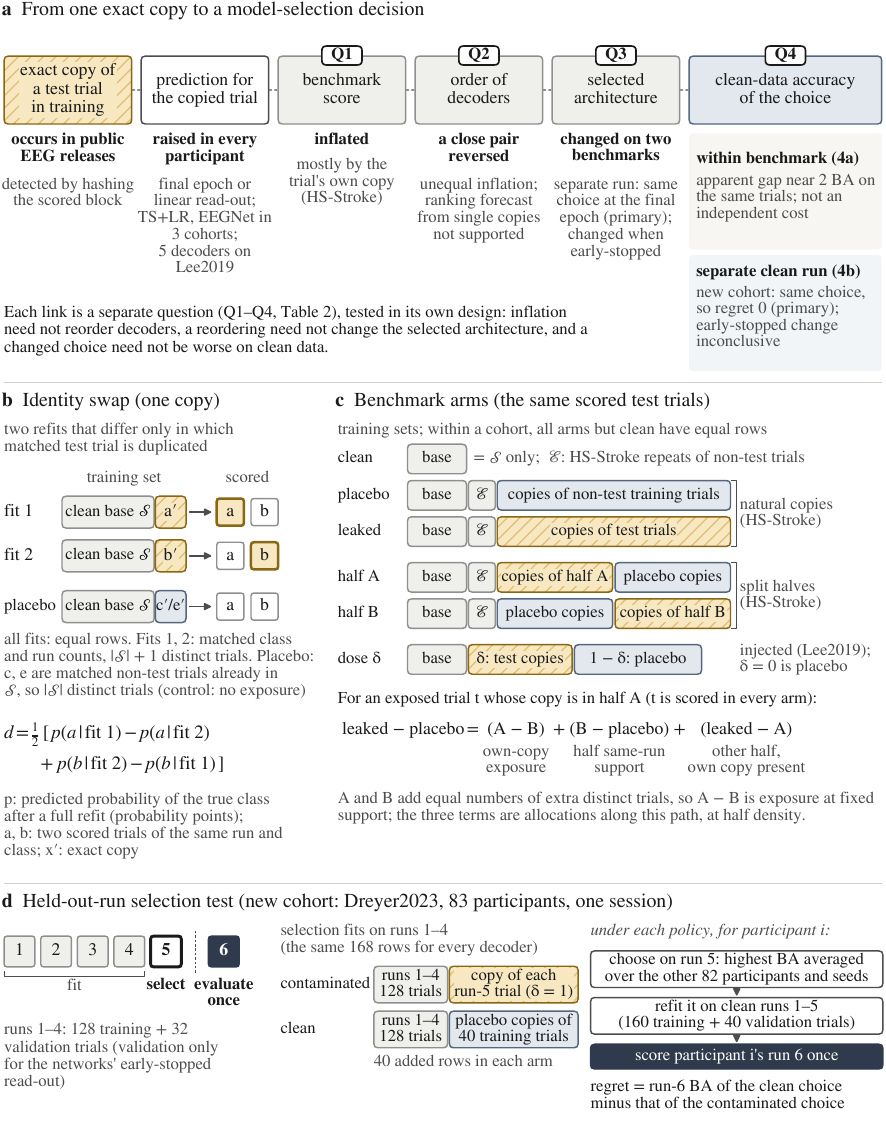}
\par\vspace{4pt}\begin{minipage}{\linewidth}\footnotesize \textbf{Figure 1.} Study design (a schematic; no data).
(a) The chain from an exact copy of a test trial in training data to the clean-data accuracy of the selected architecture.
Q1--Q4 are the questions of Table 2, and the text under each card summarises this study's answer (Section 4); the questions are linked but logically independent, since no answer implies the next. Q4 has two answers that are never pooled: 4a, the apparent choice gap within the benchmark, which is not an independent cost, and 4b, the held-out-run selection regret on a separate clean run.
(b) The fixed-support identity swap and its placebo control (Section 3.3). Fits 1 and 2 each have $|\mathcal{S}|+1$ distinct trials and the two placebo fits $|\mathcal{S}|$ each ($c$ and $e$ are already in $\mathcal{S}$), so support is matched within each swap, not between the two.
(c) Benchmark arms for the same scored test trials (Section 3.4): the split-half arms separate the trial's own copy (exposure) from the extra same-run trials that copies add (support), and the Lee2019 dose arm fixes the training-set size while varying the fraction of added rows that copy scored trials. On HS-Stroke only, every arm except clean also contains the same rows $\mathcal{E}$, which repeat non-test trials, so a comparison with the clean arm does not isolate the copies of test trials.
(d) The held-out-run selection test (Section 3.7).
Colours mark roles that are also named in words: ochre with hatching, copies of scored test trials; cool grey, placebo copies and clean data; warm grey, the shared clean base and rows $\mathcal{E}$; dark slate, the separate evaluation run.
BA, balanced accuracy; TS+LR, tangent-space logistic regression.\end{minipage}
\end{figure}

\section{Related work}

\subsection{Leakage and the evaluation unit in EEG}

Shared participants \parencite{Brookshire2024}, block structure \parencite{Li2021}, repeated stimuli \parencite{Kilgallen2025}, segments of one participant on both sides of a split \parencite{Aggul2026}, partitioning \parencite{DelPup2025} and trial-wise splits \parencite{Lei2025} inflate EEG decoding accuracy; in EEG foundation models, subject identity can act as a shortcut \parencite{Lin2026}, and dataset identity is readily decodable from frozen embeddings \parencite{Zare2026}.
These mechanisms differ from bit-identical trial copies, but each shows that the evaluation unit determines what an accuracy means.
These studies chiefly quantify inflation, but some report that it differs between models: under a repeated-stimulus confound the most accurate models were the most overestimated \parencite{Kilgallen2025}, and leaky non-nested validation favoured larger models \parencite{DelPup2025}.
In the HS-Stroke release analysed here, the producers re-ran their own benchmark after removing the duplicates and reported, in version 6 of the release, changed accuracies for five deep models (four in an update notice and EEGNet in the release description) and a different best method \parencite{Luo2026}. This is a change of the best model reported under their protocol rather than an estimate of selection regret.

\subsection{Self-influence and fixed-support contrasts}

The effect of including a sample on its own prediction is studied as self-influence and memorisation \parencite{Feldman2020,Zhang2023}; influence functions \parencite{Koh2017} and datamodels \parencite{Ilyas2022} relate training examples to predictions more generally.
Our identity swap is a fixed-support form of self-influence measured with exact refits: two matched scored trials exchange which one's copy enters a training set of fixed size and composition.
It applies self-influence measurement and the fixed-size exposure contrasts of \textcite{Cui2026} to within-participant EEG decoding; what is specific to this study is the EEG setting, the use of exact refits and the data.
For the linear decoder we also use a one-step approximation of the refit; its relation to logistic-regression diagnostics and approximate leave-one-out estimation is classical \parencite{Pregibon1981,Rad2020}.

\subsection{Contamination and rankings}

On language-model leaderboards a paraphrase-controlled ranking correlated with the standard one at 0.997, and reordering required contamination that differed between models \parencite{Xiao2026}.
Duplicate-row effects grew with model capacity across 2,047 tabular datasets \parencite{Roth2026}; and on a synthetic sleep-health dataset, standard cross-validation overestimated a gradient-boosted model's accuracy by 18.6 points relative to duplicate-aware evaluation, after which the model rankings were not reliable \parencite{Rangaiah2026}.
A rival strictly overtakes a clean leader when its excess inflation exceeds the leader's clean margin. This margin condition provides an interpretive tool for differential contamination (Section 3.5).

\subsection{Evaluating a contaminated choice on untouched data}

\textcite{Cui2026} measured how a contaminated choice performs on untouched EEG data, for a different kind of exposure.
They compare training sets that include or withhold the test materials while holding the test trials and training participants fixed, across participants.
In emotion EEG the gain from shared materials, averaged over representations, ranged from about 1 to 21 points.
On one emotion benchmark it reversed the advantage of foundation models over handcrafted features, the method ranked first on the conventional benchmark was not first on new materials, and sealed prospective tests in further EEG datasets matched its predictions.

Their nested experiment is the closest to ours.
Within each of 45 outer training pools of one emotion dataset, nine configurations (handcrafted differential-entropy features, CBraMod and LaBraM, each with three ℓ2 penalties) were compared on held-out training participants, either on the materials those models were trained on or on new materials.
The configuration chosen by each validation was refitted on the whole pool and scored on a common outer test set with new materials.
Shared-material validation chose CBraMod in 45 of the 45 pools and new-material validation chose the handcrafted features in 36; the outer accuracy of the new-material choice minus that of the shared-material choice was +0.3 [−1.4, +2.0] percentage points, an interval that includes zero.

Our design differs from theirs in three respects.
The exposed item is an exact copy of a scored trial itself, within a participant, rather than material shared through other people.
The control is a pairwise swap that holds training-set size and class and run counts fixed, with exact refits, plus split-half arms that separate exposure from added support.
The evaluation is a physically separate recording run of the same participants, after refitting within participant.
Apart from the shared-material experiment of \textcite{Cui2026}, our literature search identified no EEG study that tests whether contaminated selection data degrade the selected model on separate clean data, and none that does so, with a pre-specified protocol, for exact copies of the scored trials and a physically separate recording run.

\section{Materials and methods}

The study follows the effect of exact copies from a single trial to the selected architecture, in three stages (Figure 1). The first stage measures the effect of one copy on the prediction for its own trial, using the fixed-support identity swap on HS-Stroke, Shin2022 and Lee2019 (Section 3.3; Algorithm 1). The second stage compares training sets for the same scored trials on HS-Stroke and Lee2019; it measures score inflation, separates exposure from added support, quantifies ranking distortion and tests the forecasts made from single-copy effects (Sections 3.4--3.6; Algorithm 2, part A). The third stage is the held-out-run selection test on Dreyer2023, which selects an architecture on one recording run and evaluates it on another (Section 3.7; Algorithm 2, part B). Section 3.9 validates the trial-level measurement.

Not every decoder described in Section 3.2 was used at every stage. TS+LR and EEGNet were used for the identity swap in all three cohorts, whereas all five architectures were compared only in the identity swap on Lee2019. The split-half decomposition is reported for TS+LR and EEGNet, and the temporal shifts and the sliding windows used the same two decoders. The natural-duplicate comparison, the controlled doses and the held-out-run test used TS+LR, EEGNet and ShallowConvNet.

The outcomes are measured on two scales that are not interchangeable. Trial-level effects are changes in the predicted probability of the correct class, in probability points; inflation, decoder gaps, ranking distortion and selection regret are differences in balanced accuracy (BA, defined in Section 3.4), in BA points. Probability-point effects also carry each decoder's logit scale; Section 3.9 adds readings that do not. In this section, x′ denotes a bit-identical copy of trial x, \ensuremath{\mathcal{S}} a clean training set with one row per distinct non-test trial, and δ the dose, that is, the fraction of scored trials whose copy is in the training data.

\subsection{Data, exact-identity audit and cohort roles}

In motor-imagery EEG, trials are recorded in runs, and runs in sessions. Two trials are considered identical when their scored multichannel sample blocks are identical after channel selection and before filtering. A scored test trial is considered exposed if an identical block is present in the training data. The procedure for establishing trial identity is described in Supplementary Section S1.2.

Four published, de-identified motor-imagery releases were analysed, each with a different role (Table 1); none replicates another. All analyses are within participant. Natural copies in HS-Stroke and Shin2022 show the effects of duplication as it occurs in a public release; injected copies in Lee2019 and Dreyer2023 are controlled interventions and do not estimate how often copies occur.

\Needspace{10\baselineskip}

\nolinenumbers
{\footnotesize\setlength{\tabcolsep}{3pt}
\begin{longtable}{@{}>{\RaggedRight\arraybackslash}p{0.1375\linewidth}>{\RaggedRight\arraybackslash}p{0.1375\linewidth}>{\RaggedRight\arraybackslash}p{0.1647\linewidth}>{\RaggedRight\arraybackslash}p{0.1647\linewidth}>{\RaggedRight\arraybackslash}p{0.1647\linewidth}>{\RaggedRight\arraybackslash}p{0.1647\linewidth}@{}}
\multicolumn{6}{@{}p{\linewidth}@{}}{\small\RaggedRight \textbf{Table 1.} Cohorts, their roles and the independence of their evidence. Windows, preprocessing and splits are specified in full in Supplementary Table S4; licences and paradigms in Supplementary Table S2.}\\[3pt]
\toprule
{}cohort & participants & exact copies & designs used & scored window; channels; split & evidence status and independence \\
\midrule
\endfirsthead
\multicolumn{6}{l}{\footnotesize\itshape (continued)}\\
\toprule
{}cohort & participants & exact copies & designs used & scored window; channels; split & evidence status and independence \\
\midrule
\endhead
\bottomrule
\endlastfoot
{}HS-Stroke, figshare version 1 \parencite{Lu2026,Luo2026} & 14 chronic-stroke patients & natural: cumulative run files repeat earlier runs (61--69 \% of scored trials exposed in the benchmark folds, depending on the fold seed); removed by the producers from version 2 & identity swap; benchmark inflation; split-half decomposition; three-decoder comparison & 4-s imagery window; 11 channels; 5 folds per participant from the run files, under three (benchmarks) or five (identity swap) fold seeds & cohort analysed first (outcomes partly known before later analyses): effects of natural duplicates on a comparison; two earlier TS+LR benchmark contrasts (Supplementary Table S22, rows 1--2) reproduce an earlier analysis in this project \\
{}Shin2022 \parencite{Shin2022} & 9 of 10 (one has no byte-identical run pair) & natural: byte-identical run pairs & identity swap & first 0.96 s of feedback; 16 channels; the test trials of one recording against all other distinct recordings & trial-level evidence only; the release's benchmark contrasts belong to an earlier analysis and are not reported here \\
{}Lee2019 \parencite{Lee2019} & 54 healthy & injected & identity swap (five decoders); shifted copies; sliding windows; controlled doses & 4-s window (identity swap), 2-s windows (shifts, sliding windows); 20 sensorimotor channels; leave one run out (4 runs × 100 trials) & first identity swap prospective; every later analysis is a new endpoint on known participants \\
{}Dreyer2023 \parencite{Dreyer2023} & 83 of 87 (86 with all six runs; 3 excluded by the audit) & injected into the selection run only & held-out-run selection test & cue window [0, 1.25) s before feedback (primary); 20 sensorimotor channels; runs 1--4 fit, run 5 selects, run 6 evaluates & new cohort: a public release that none of our earlier analyses had used; prospective \\
\end{longtable}}

Before the Dreyer2023 protocol was fixed, the producer's original files were audited without fitting any model or examining any outcome (Supplementary S1.3 and Table S3); a converted copy of the release was rejected because it failed a reader-equivalence criterion set in advance. Two amendments to the data-handling plan were made before any fit: the data reader was corrected for files with extreme calibration headers, and an amplitude screen that excluded correctly scaled participants because of slow drifts was replaced by a scaling test, with the cohort defined by the original screen (n = 70) kept as a pre-declared sensitivity analysis (Supplementary Table S16). The examination of 516 runs identified an exact cross-participant duplicate: one run of one participant equalled a run of another participant sample for sample, under a different participant identifier and with different file headers; a further run was truncated. Both duplicate holders and the truncated participant were excluded, leaving 83 participants, so that no eligible participant's evaluation run appears in another participant's training data. The duplicate is a single observation in one release, not a prevalence estimate.

The decoder comparisons were conducted across three cohorts, with multiple endpoints derived from the same model fits within each cohort (Supplementary Table S5). In HS-Stroke, the ranking and model-selection analyses partially reuse fits from the benchmark analysis in Section 4.2. Two TS+LR benchmark contrasts reproduce an earlier analysis within the same research project, whereas the earlier Shin2022 benchmark contrasts are not included in this study. The reused contrasts do not constitute independent evidence (Supplementary Section S6.2 and Table S22). The Lee2019 ranking and selection analyses share model fits and previously analysed participants. Dreyer2023 constitutes a previously unexamined cohort within this research project.

\subsection{Decoders, training and read-outs}

TS+LR (tangent-space logistic regression), a standard Riemannian pipeline \parencite{Barachant2012}, computes shrinkage covariance matrices of the 8--30 Hz signal, projects them to a tangent space at a multiplicity-weighted Karcher mean recomputed for every training set, and fits ℓ2-penalised logistic regression ($C=1$). The HS-Stroke swap effects and benchmark accuracies use scikit-learn's L-BFGS solver with its default tolerance ($10^{-4}$); this fit is deterministic but is not guaranteed to reach the exact optimum. The Lee2019, Shin2022 and Dreyer2023 results use a damped-Newton solver for the same objective, with a nominal gradient tolerance of $10^{-10}$; for TS+LR, only damped-Newton solutions are called the \textit{exact optimum}. Neither solver uses a training seed, so TS+LR results have no seed variation, but a deterministic numerical error can remain. For the HS-Stroke swap, a separate implementation with a damped-Newton solver reproduced the reported probability-scale results, although it failed two of its own numerical criteria (Supplementary Section S4.1 and Table S16).

EEGNet-8,2 \parencite{Lawhern2018} and ShallowConvNet \parencite{Schirrmeister2017} were trained with published, untuned recipes (Adam at 10⁻³, batch 64, 100 epochs) on 4--40 Hz signals at 128 Hz (250 Hz for Shin2022 EEGNet) with per-trial or per-window channel standardisation.
TCFormer \parencite{Altaheri2025}, a temporal convolutional transformer trained from scratch, and CBraMod \parencite{Wang2025}, a foundation model fine-tuned from its released weights or from random initialisation, or used as a frozen encoder with a linear probe (ℓ2-penalised logistic regression, damped-Newton solver), were trained with their official recipes.
For CBraMod, the official implementation and the released checkpoint were used; their verification is described in Supplementary S4.2.
All filtering is local to the trial or window (Supplementary Table S4; recipes in Supplementary Table S7).

Neural decoders are read out at the final epoch and, where a validation set exists, at the epoch of minimum validation loss (the \textit{early-stopped} read-out: epoch selection within the same training run, not patience-based stopping); TS+LR has one read-out.
Validation sets are drawn from the training base, are identical in every arm of a task, and never contain a scored test trial or its copy.
The standard recipes were fixed in advance and were not tuned on any outcome of this study; only the validation of Section 3.9 screened alternative recipes, on development participants and by a locked rule. Training bases differ between decoders in some experiments: on the Lee2019 pairs of Table 3b, TS+LR is fitted on 300 trials per fold and the networks on 240 with a 60-trial validation set, and refitting TS+LR on the networks' 240 trials changed its d by +0.57 [0.40, 0.74] probability points on the 1,080 pairs of the validation-split experiment, of which the 216 pairs of Table 3b are a subset (Supplementary Table S48). Differences between decoders are therefore descriptive, not effects of architecture alone.

\subsection{The fixed-support identity swap and its controls}

Adding a test trial's copy to training does two things: the decoder sees the trial it will be scored on (\textit{exposure}), and it gains one more example from the same run and class (\textit{added support}). The identity swap isolates exposure by holding the added support fixed. Let $a$ and $b$ be two test trials of the same class from the same participant, session and run, drawn outcome-blind from metadata, and let $\mathcal{S}$ be the clean training set (one row per distinct non-test trial), which contains neither $a$ nor $b$. One decoder is fitted on $\mathcal{S}$ plus a copy of $a$, another on $\mathcal{S}$ plus a copy of $b$ (Figure 1b; Algorithm 1). The two training sets have the same number of rows, the same number of distinct trials and matched class and run counts; their only designed difference is which of the two matched trials is duplicated. Both fits score both trials, so that each trial is scored once when its own copy is in training and once when its partner's copy is there instead. The identity-swap effect is the difference between these two scores, averaged over the two directions:

\begin{linenomath*}\[d = \tfrac{1}{2}\left[\big(p(a \mid \mathcal{S}+a') - p(a \mid \mathcal{S}+b')\big) + \big(p(b \mid \mathcal{S}+b') - p(b \mid \mathcal{S}+a')\big)\right],\]\end{linenomath*}

where $x'$ is a bit-identical copy of $x$, $\mathcal{S}+x'$ is $\mathcal{S}$ with $x'$ added, and $p(x \mid \mathcal{S}+z')$ is the predicted probability, in \textit{probability points} (0--100), of the correct class of a scored trial $x$ after a full refit on $\mathcal{S}+z'$, where $z$ is the copied trial. The factor of 100 is applied once, in the definition of $p$, so $d$ is in probability points without further scaling. A positive $d$ means that a trial's own copy raises its correct-class probability by more than the copy of a matched trial does. Paired neural fits share initialisation, row order and dropout masks, so the arms differ only in data. Pair-level effects are averaged within each class, the two class means are given equal weight to obtain one value per participant, and these participant values are then averaged across participants (Section 3.8).

The following notation is used in Algorithms 1 and 2. It applies to Section 3 only; Section 5.2 defines the symbols of its accounting identity separately. Participants are indexed by $j=1,\dots,n$, test folds by $f$, decoders by $h$ and training seeds by $s=1,\dots,K_h$. For fold $f$ of participant $j$, $\mathcal{T}_{jf}$ is the set of scored test trials, $\mathcal{W}_{jf}$ the validation set (empty if none was held out), $\mathcal{S}_{jf}$ the clean training set, which excludes any validation trials, and $\mathcal{P}_{jf}$ the set of matched pairs $(a,b)$ on which decoder $h$ is tested. $\mathcal{P}_j=\bigcup_f\mathcal{P}_{jf}$ contains all of a participant's pairs (on HS-Stroke, those of the primary fold seed; four further fold seeds were a sensitivity analysis for TS+LR, Supplementary S6.1). Subscripts are omitted where the participant and fold are clear.

A training set is a multiset of rows. The operator $\uplus$ joins two multisets and keeps every row, so copies are never merged, and $\mathcal{S}+x'$ is shorthand for $\mathcal{S}\uplus\{x'\}$. A copy $x'$ is an additional row representing the same trial identity as $x$ (Section 3.1). Hence $|\mathcal{M}|$ is the number of rows in a training set $\mathcal{M}$, whereas $\operatorname{supp}(\mathcal{M})$ is the set of distinct trials that those rows represent.

The operator $\operatorname{Fit}_h(\mathcal{M};\mathcal{W},\xi)$ fits decoder $h$ on $\mathcal{M}$ using its prescribed training and initialisation scheme and returns the fitted decoder $\theta$ at one read-out; each read-out (Section 3.2) is analysed separately. Every fit is a complete, independent refit from its prescribed initial state (for example, random or released pretrained weights, or a new linear probe on a frozen encoder) and never continues from another arm's fitted model. For a network, $\mathcal{W}$ is used only to choose the early-stopped epoch, and $\xi$ denotes its random inputs: any random initialisation, the order in which row positions are visited and the dropout masks. The fits of TS+LR and of the CBraMod linear probe are deterministic and use neither $\mathcal{W}$ nor $\xi$. All fits for a pair that use training seed $s$ share the random inputs $\xi_s$ (on Shin2022, so do all pairs of a participant). Probabilities are averaged over $K_h=20$ training seeds for EEGNet on Shin2022, and $K_h=1$ in every other swap. Let $y_x$ be the class of trial $x$, let $\Pr_\theta(y\mid x)\in[0,1]$ be the probability that $\theta$ assigns to class $y$, and let $\theta_{zs}=\operatorname{Fit}_h(\mathcal{S}+z';\mathcal{W},\xi_s)$. Then
\begin{linenomath*}\[p_\theta(x)=100\,\Pr\nolimits_\theta(y_x\mid x),\qquad p(x\mid\mathcal{S}+z')=\frac{1}{K_h}\sum_{s=1}^{K_h}p_{\theta_{zs}}(x).\]\end{linenomath*}

Two operators summarise the results. For a quantity $v$ defined on a set $\mathcal{A}$ of trials or pairs, $\operatorname{CB}$ is the class-balanced mean, where $\mathcal{A}_y$ contains the members of class $y$ and a pair has the class of its two trials; both classes were present for every participant. For participant values $v_1,\dots,v_n$ with mean $\bar v$, $\operatorname{Summary}$ returns the mean, its 95 \% t interval and the number $k$ of positive values:
\begin{linenomath*}\[\operatorname*{CB}_{x\in\mathcal{A}}v(x)=\frac{1}{2}\sum_{y=1}^{2}\frac{1}{|\mathcal{A}_y|}\sum_{x\in\mathcal{A}_y}v(x),\qquad\operatorname{Summary}(v_1,\dots,v_n)=\Big(\bar v,\;\bar v\pm t_{0.975,\,n-1}\,\frac{\operatorname{SD}(v)}{\sqrt{n}},\;k\Big).\]\end{linenomath*}
Here $\operatorname{SD}(v)$ is the sample standard deviation (divisor $n-1$), $t_{0.975,\,n-1}$ is the 0.975 quantile of the t distribution with $n-1$ degrees of freedom, and $k=\sum_j\mathbf{1}[v_j>0]$, where $\mathbf{1}[\cdot]$ is 1 if the condition in brackets holds and 0 otherwise.

Two controls were used, with different acceptance standards. A \textit{placebo swap} exchanges copies of two matched non-test training trials, $c$ and $e$, while $a$ and $b$ are still scored; it involves no exposure. Because its sign (below) is drawn at random, independently of the outcomes, its expected mean is zero by construction for any pipeline, conditional on the fitted predictions; the signed placebo shows refitting variability and cannot show that the estimator is unbiased, which needs known non-zero effects (Section 3.9). It was run for the subset $\mathcal{P}^{0}_{jf}\subseteq\mathcal{P}_{jf}$ of pairs for which such trials were available, with $\mathcal{P}^{0}_{j}=\bigcup_f\mathcal{P}^{0}_{jf}$. This subset contains every pair on Lee2019 and Shin2022; on HS-Stroke, it contains the pairs for which the run file that supplies $a'$ and $b'$ also holds copies of two suitable trials. The trials $c$ and $e$ are distinct, belong to $\mathcal{S}_{jf}$, have the pair's class and, on HS-Stroke and Lee2019, also come from its session; on Shin2022, only the class is matched. Every fit has $|\mathcal{S}|+1$ rows, but each placebo fit has $|\mathcal{S}|$ distinct trials ($c$ and $e$ are already in $\mathcal{S}$) and each identity-swap fit has $|\mathcal{S}|+1$: support is matched within each swap, not between the two. The benchmark placebo arm (Section 3.4) is another control. The placebo effect $d^{0}$ is the expression for $d$ with $c'$ and $e'$ in place of $a'$ and $b'$, multiplied by a sign $\sigma\in\{-1,+1\}$ that was drawn for each pair, with equal probabilities, before any outcome. We write $\mathcal{C}$ for the set of trials copied for a pair: $a$ and $b$, together with $c$ and $e$ if the pair is in $\mathcal{P}^{0}_{jf}$. For participant $j$, $\bar d_j$ is the class-balanced mean of $d$ over $\mathcal{P}_j$, and $\bar d^{\,0}_j$ is that of $d^{0}$ over $\mathcal{P}^{0}_j$. An \textit{A/A control} repeats a fit with identical inputs and seeds and is required to reproduce its predictions bit for bit. In the identity swaps, this control was pre-specified for the trained networks, for one pair per participant and fold (on Shin2022, with each training seed). These pairs form the set $\mathcal{P}^{\mathrm{AA}}_{jf}\subseteq\mathcal{P}_{jf}$, which is empty for TS+LR and the CBraMod linear probe; $\theta^{\circ}_s$ denotes the repeated fit.

\begin{pmisalgorithm}{\textbf{Algorithm 1.} Fixed-support identity swap, for one decoder $h$, one cohort and one read-out (Section 3.3). Participant and fold subscripts are omitted inside the first loop.}
\algio{Require:}{$\mathcal{T}_{jf},\,\mathcal{S}_{jf},\,\mathcal{W}_{jf}$ and $\mathcal{P}^{0}_{jf},\,\mathcal{P}^{\mathrm{AA}}_{jf}\subseteq\mathcal{P}_{jf}$ for each participant $j=1,\dots,n$ and fold $f$; $\xi_1,\dots,\xi_{K_h}$ for each $(a,b)\in\mathcal{P}_{jf}$; $c,\,e,\,\sigma$ for each $(a,b)\in\mathcal{P}^{0}_{jf}$}
\algio{Ensure:}{$\operatorname{Summary}$ of the identity-swap effect $d$ and of the placebo effect $d^{0}$, in probability points}
\algstep{\textbf{for} $j=1,\dots,n$, each fold $f$ and each $(a,b)\in\mathcal{P}_{jf}$ \textbf{do}}
\algstep[1]{\textbf{assert} $a\neq b,\;\; y_a=y_b,\;\; \{a,b\}\subseteq\mathcal{T},\;\; \mathcal{T}\cap\operatorname{supp}(\mathcal{S}\uplus\mathcal{W})=\emptyset$}
\algstep[1]{\textbf{assert} $|\mathcal{S}+a'|=|\mathcal{S}+b'|,\;\; |\operatorname{supp}(\mathcal{S}+a')|=|\operatorname{supp}(\mathcal{S}+b')|=|\mathcal{S}|+1$ \algnote{fixed support}}
\algstep[1]{$\mathcal{C}\leftarrow\{a,b\}$}
\algstep[1]{\textbf{if} $(a,b)\in\mathcal{P}^{0}$ \textbf{then} $\mathcal{C}\leftarrow\mathcal{C}\cup\{c,e\}$ \algnote{$c\neq e;\; c,e\in\mathcal{S}$; support stays $|\mathcal{S}|$}}
\algstep[1]{\textbf{for each} $z\in\mathcal{C}$ and $s=1,\dots,K_h$ \textbf{do}}
\algstep[2]{$\theta_{zs}\leftarrow\operatorname{Fit}_h(\mathcal{S}+z';\,\mathcal{W},\,\xi_s)$ \algnote{full refit; $\xi_s$ shared by all $z\in\mathcal{C}$}}
\algstep[1]{\textbf{for each} $x\in\{a,b\}$ and $z\in\mathcal{C}$ \textbf{do}}
\algstep[2]{$p(x\mid\mathcal{S}+z')\leftarrow\frac{1}{K_h}\sum_{s=1}^{K_h}p_{\theta_{zs}}(x)$ \algnote{probability points}}
\algstep[1]{$d(a,b)\leftarrow\tfrac{1}{2}\big[\big(p(a\mid\mathcal{S}+a')-p(a\mid\mathcal{S}+b')\big)+\big(p(b\mid\mathcal{S}+b')-p(b\mid\mathcal{S}+a')\big)\big]$}
\algstep[1]{\textbf{if} $(a,b)\in\mathcal{P}^{0}$ \textbf{then} \algnote{placebo swap}}
\algstep[2]{$d^{0}(a,b)\leftarrow\tfrac{\sigma}{2}\big[\big(p(a\mid\mathcal{S}+c')-p(a\mid\mathcal{S}+e')\big)+\big(p(b\mid\mathcal{S}+e')-p(b\mid\mathcal{S}+c')\big)\big]$}
\algstep[1]{\textbf{if} $(a,b)\in\mathcal{P}^{\mathrm{AA}}$ \textbf{then} \algnote{A/A control}}
\algstep[2]{\textbf{for} $s=1,\dots,K_h$ \textbf{do}}
\algstep[3]{$\theta^{\circ}_{s}\leftarrow\operatorname{Fit}_h(\mathcal{S}+a';\,\mathcal{W},\,\xi_s)$}
\algstep[3]{\textbf{assert} $p_{\theta^{\circ}_{s}}(x)=p_{\theta_{as}}(x)$ for all $x\in\mathcal{T}$ \algnote{bit for bit}}
\algstep{\textbf{for} $j=1,\dots,n$ \textbf{do}}
\algstep[1]{$\bar d_j\leftarrow\operatorname{CB}_{(a,b)\in\mathcal{P}_j}d(a,b),\qquad \bar d^{\,0}_j\leftarrow\operatorname{CB}_{(a,b)\in\mathcal{P}^{0}_j}d^{0}(a,b)$}
\algstep{\textbf{return} $\operatorname{Summary}(\bar d_1,\dots,\bar d_n),\;\; \operatorname{Summary}(\bar d^{\,0}_1,\dots,\bar d^{\,0}_n)$}
\end{pmisalgorithm}

For the linear decoder we also predicted $d$ without refitting, by one Newton step from the base model with the copy's own curvature; the pre-specified criterion was a predicted-to-exact ratio of participant means within [0.8, 1.25] and a pair-level correlation of at least 0.9.
To measure temporal specificity on Lee2019, the copy was replaced by the same trial's window shifted in time by 62.5 ms to 2 s, so that its sample overlap with the scored 2-s window ran from 96.9 \% to 0 \%; a pre-cue window of the same trial served as a further reference.

\subsection{Benchmark arms, the exposure--support decomposition and controlled doses}

For the same test trials we compare three training sets, or arms (Figure 1c; Algorithm 2, part A). The \textit{clean} arm has one row per distinct non-test trial. The \textit{leaked} arm contains copies of test trials (the release's natural copies on HS-Stroke, injected copies on Lee2019). The \textit{placebo} arm contains, in their place, the same number of copies of class-matched non-test training trials (also session-matched on HS-Stroke). Leaked and placebo have the same number of rows and matched class counts, whereas the clean arm has fewer rows.

Let $\mathcal{M}^{\alpha}$ be the training set of arm $\alpha$ in one fold, with the fold's subscripts omitted. On HS-Stroke, the release's training rows consist of $\mathcal{S}$, the rows $\mathcal{X}$ that copy scored test trials, and the rows $\mathcal{E}$ that repeat non-test trials already in $\mathcal{S}$. The placebo rows $\mathcal{Z}$ replace $\mathcal{X}$ position by position; each is a copy of a trial drawn with replacement from $\mathcal{S}$. Draws always match the replaced trial's class, and also its session and acquisition run, its session, or its participant, whichever is available first. In the run-file split used here, no draw can match the run, and all matched the session (Supplementary S3.2). The three arms are then
\begin{linenomath*}\[\mathcal{M}^{\mathrm{clean}}=\mathcal{S},\qquad\mathcal{M}^{\mathrm{leaked}}=\mathcal{S}\uplus\mathcal{E}\uplus\mathcal{X},\qquad\mathcal{M}^{\mathrm{placebo}}=\mathcal{S}\uplus\mathcal{E}\uplus\mathcal{Z}.\]\end{linenomath*}
The leaked and placebo arms share $\mathcal{E}$, so the primary leaked − placebo contrast compares $\mathcal{X}$ with $\mathcal{Z}$. The clean arm contains neither $\mathcal{E}$ nor $\mathcal{X}$, so a comparison with it does not isolate $\mathcal{X}$. Equal row counts do not imply equal support: $|\mathcal{M}^{\mathrm{leaked}}|=|\mathcal{M}^{\mathrm{placebo}}|$, but $|\operatorname{supp}(\mathcal{M}^{\mathrm{leaked}})|=|\operatorname{supp}(\mathcal{M}^{\mathrm{placebo}})|+|\operatorname{supp}(\mathcal{X})|$. The random inputs of arm $\alpha$ are $\xi^{\alpha}$. In a given fold and for a given decoder, they are the same for every arm except clean, which has fewer rows and shares only the initialisation.

The leaked − placebo difference in balanced accuracy (BA, the mean per-class recall, in percentage points; differences in \textit{BA points}) therefore removes the effect of extra rows. It does not, however, remove the support added by the exposed trials: the leaked set holds the exposed test trials as extra \textit{distinct} trials (median 220 on HS-Stroke), whereas the placebo copies duplicate trials already in training, so the leaked − placebo contrast still combines exposure with the support of these extra trials. A learning-curve bound on the support component, computed in the pre-specified HS-Stroke benchmark analysis, was withdrawn because its premises did not hold (unequal optimisation and non-exchangeable removed trials; Supplementary S3.2 and Table S16); the split-half design below replaces it.

Let $u=1,\dots,U$ index the fold seeds: $U=3$ on HS-Stroke, and $U=1$ on Lee2019, where each run is held out once. Training-seed replicates are analysed separately. Each test trial is scored once per fold seed, and $\mathcal{T}_{ju}=\bigcup_f\mathcal{T}_{juf}$ pools participant $j$'s trials over the folds of fold seed $u$. Let $\hat y_\theta(x)$ be the class that a fitted decoder $\theta$ predicts for trial $x$. If $\theta$ is decoder $h$ fitted on arm $\alpha$ of the fold that scores $x$, the correctness indicator is $\chi^{\alpha}_{hu}(x)=\mathbf{1}[\hat y_\theta(x)=y_x]$. It uses the hard prediction rather than the probability $p_\theta(x)$; on Lee2019 and Dreyer2023, a prediction counts as correct if $p_\theta(x)>50$. Balanced accuracy, in percentage points, and inflation, in BA points, are
\begin{linenomath*}\[\mathrm{BA}_{jh}(\alpha)=\frac{100}{U}\sum_{u=1}^{U}\operatorname*{CB}_{x\in\mathcal{T}_{ju}}\chi^{\alpha}_{hu}(x),\qquad I_{jh}=\mathrm{BA}_{jh}(\mathrm{leaked})-\mathrm{BA}_{jh}(\mathrm{placebo}).\]\end{linenomath*}

To separate exposure from same-run support on HS-Stroke, the exposed test trials of each fold, $\operatorname{supp}(\mathcal{X})$, were split at random into two halves, A and B, stratified by session, run, class and copy multiplicity. The operator $\operatorname{Halve}(\mathcal{X},\mathcal{Z})$ makes this split. It returns $\mathcal{X}_{\mathrm{A}}$ and $\mathcal{X}_{\mathrm{B}}$, the rows of $\mathcal{X}$ that copy each half's trials, and $\mathcal{Z}_{\mathrm{A}}$ and $\mathcal{Z}_{\mathrm{B}}$, the placebo rows at the same positions. Each half arm keeps only its own half's test copies and replaces the other half's copies, at their positions, by the placebo arm's session- and class-matched copies of non-test training trials: $\mathcal{M}^{\mathrm{A}}=\mathcal{S}\uplus\mathcal{E}\uplus\mathcal{X}_{\mathrm{A}}\uplus\mathcal{Z}_{\mathrm{B}}$ and $\mathcal{M}^{\mathrm{B}}=\mathcal{S}\uplus\mathcal{E}\uplus\mathcal{Z}_{\mathrm{A}}\uplus\mathcal{X}_{\mathrm{B}}$. The leaked, placebo and both half arms therefore have the same number of rows and the two half arms the same number of extra distinct trials. For a trial whose copy is in half A, three contrasts follow (Figure 1c). The trial scored in arm A minus the same trial in arm B is exposure at fixed support; arm B minus the placebo arm is the support of half of the same-run test copies, without the trial's own copy; and the leaked arm minus arm A is the further increment from the other half's copies with the trial's own copy present. For a trial whose copy is in half B, the roles of the two arms are exchanged. The three terms, (A~−~B), (B~−~placebo) and (leaked~−~A), sum to the leaked − placebo contrast on exposed trials. They are identified at half exposure density and along this path: the last term is measured with exposure present and may include interactions, so the support shares are allocations along the path, not uniquely identified causal shares. A full-density decomposition in the reverse order would need, for each scored trial, an arm holding every other test copy but not that trial's own copy; such target-specific arms were not fitted.

Let $\mathcal{Q}=\operatorname{supp}(\mathcal{X}_{\mathrm{A}}\uplus\mathcal{X}_{\mathrm{B}})$ be the trials of one fold that have a copy in arm A or arm B, and let $\mathcal{Q}_{ju}$ pool these sets over the folds of participant $j$ and fold seed $u$. For $x\in\mathcal{Q}_{ju}$, $\chi^{\mathrm{own}}_{hu}(x)$ is the correctness in the arm (A or B) that contains a copy of $x$, and $\chi^{\mathrm{other}}_{hu}(x)$ is the correctness in the other of these two arms. Each path term is a class-balanced mean of per-trial differences in correctness, where $\alpha$ and $\alpha'$ are each an arm or one of the labels own and other:
\begin{linenomath*}\[\Gamma_{jh}(\alpha,\alpha')=\frac{100}{U}\sum_{u=1}^{U}\operatorname*{CB}_{x\in\mathcal{Q}_{ju}}\big[\chi^{\alpha}_{hu}(x)-\chi^{\alpha'}_{hu}(x)\big].\]\end{linenomath*}
On HS-Stroke, the contrast on exposed trials is the sum of the three path terms:
\begin{linenomath*}\[\Gamma_{jh}(\mathrm{leaked},\mathrm{placebo})=\underbrace{\Gamma_{jh}(\mathrm{own},\mathrm{other})}_{\text{exposure}}+\underbrace{\Gamma_{jh}(\mathrm{other},\mathrm{placebo})}_{\text{half support}}+\underbrace{\Gamma_{jh}(\mathrm{leaked},\mathrm{own})}_{\text{further increment}}.\]\end{linenomath*}
All terms are in BA points, but they are not differences between whole-arm BAs, because own and other combine arms A and B trial by trial. Without subscripts (Figure 4d), $\Gamma$ refers to a given decoder.

On Lee2019, the amount of contamination was controlled directly. A dose δ ∈ \{0.2, 0.4, 0.6, 1.0\} places copies of that fraction of the 100 scored held-out-run trials in training. Every non-clean arm holds the 240 base rows ($\mathcal{S}$) plus 100 extra rows (50 per class). At dose $\delta$, the extra rows are $\mathcal{X}_\delta$, one copy of each of $100\delta$ scored trials, and $\mathcal{Z}_\delta$, one further copy of each of $100(1-\delta)$ base trials, so $\mathcal{M}^{\mathrm{leaked}}=\mathcal{S}\uplus\mathcal{X}_\delta\uplus\mathcal{Z}_\delta$. The placebo arm, $\mathcal{M}^{\mathrm{placebo}}=\mathcal{S}\uplus\mathcal{Z}_0$, is the $\delta=0$ point, and every dose has the same number of rows; the clean arm is again $\mathcal{S}$, and there are no repeats corresponding to $\mathcal{E}$. The copies are class-stratified and nested across doses: as $\delta$ increases, $\mathcal{X}_\delta$ gains rows and $\mathcal{Z}_\delta$ loses rows. TS+LR, EEGNet and ShallowConvNet were fitted in two training-seed replicates (TS+LR, being deterministic, gives identical values in both). At $\delta=0.4$, a second arm holds copies of 40 other scored trials, disjoint from the first 40, and the same base copies. In the notation above, $\mathcal{M}^{\mathrm{A}}$ is the leaked arm, with $\mathcal{X}_{\mathrm{A}}=\mathcal{X}_{0.4}$, and $\mathcal{M}^{\mathrm{B}}=\mathcal{S}\uplus\mathcal{X}_{\mathrm{B}}\uplus\mathcal{Z}_{0.4}$ is the second arm, where $\mathcal{X}_{\mathrm{B}}$ contains the 40 other copies. For a trial copied in either of these two arms, its score in the arm that holds its own copy minus its score in the other arm measures own-copy exposure at fixed same-run support, and its score in that other arm minus its placebo score measures same-run support; these terms, $\Gamma_{jh}(\mathrm{own},\mathrm{other})$ and $\Gamma_{jh}(\mathrm{other},\mathrm{placebo})$, are stitched per-trial contrasts rather than the score of a single fitted decoder (Supplementary Table S33). The third path term is used only on HS-Stroke, because no Lee2019 arm adds exactly the copies in $\mathcal{X}_{\mathrm{A}}$ and $\mathcal{X}_{\mathrm{B}}$. We write $\mathcal{K}$ for the set of pairs $(\alpha,\alpha')$ for which $\Gamma_{jh}(\alpha,\alpha')$ is defined: on HS-Stroke, the three path terms (own, other), (other, placebo) and (leaked, own) and their total (leaked, placebo); on Lee2019 at $\delta=0.4$, (own, other) and (other, placebo). At every other Lee2019 dose, $\mathcal{K}=\emptyset$. These contrasts were computed for all three decoders; on HS-Stroke, they are reported for TS+LR and EEGNet (Table 4).

\subsection{From scores to selection: four questions and their estimands}

Table 2 lists the quantity that answers each question.
A benchmark's decision depends on gaps between decoders: for decoders $h$ and $g$, participant $j$'s gap on arm $\alpha$ is $G_{j,hg}(\alpha)=\mathrm{BA}_{jh}(\alpha)-\mathrm{BA}_{jg}(\alpha)$, and contamination distorts it by $D_{j,hg}=G_{j,hg}(\mathrm{leaked})-G_{j,hg}(\mathrm{placebo})$. Without subscripts, as in Table 2, $G$ and $D$ refer to a given pair of decoders.
The \textit{clean winner} is the top decoder on the placebo arm (HS-Stroke, Lee2019) or on the clean, placebo-copy selection arm (Dreyer2023), and the \textit{contaminated choice} is the top decoder on the leaked or contaminated arm.

In both cases, the top decoder is chosen by the same operator. The candidates have a fixed, predefined order, $\mathcal{H}=(\text{TS+LR},\,\text{EEGNet},\,\text{ShallowConvNet})$. For a vector of scores $v=(v_h)_{h\in\mathcal{H}}$ in BA points, $\operatorname{Sel}_\tau(v)$ is the first candidate in this order whose score is within the tolerance $\tau$ of the highest score:
\begin{linenomath*}\[\operatorname{Sel}_\tau(v)=\min\big\{h\in\mathcal{H}:\,v_h\geq\max_{g\in\mathcal{H}}v_g-\tau\big\},\]\end{linenomath*}
where the minimum is taken in the order of $\mathcal{H}$. For the benchmarks, $\tau=0$, so the order resolves exact ties only. Let $\overline{\mathrm{BA}}_h(\alpha)=\frac{1}{n}\sum_{j=1}^{n}\mathrm{BA}_{jh}(\alpha)$, and let $\overline{\mathrm{BA}}(\alpha)$ be the vector of these means over $\mathcal{H}$. In the benchmarks, the clean winner is $w=\operatorname{Sel}_0(\overline{\mathrm{BA}}(\mathrm{placebo}))$, the contaminated choice is $w^{*}=\operatorname{Sel}_0(\overline{\mathrm{BA}}(\mathrm{leaked}))$, and the apparent choice gap (Table 2, question 4a) is $\Lambda=\overline{\mathrm{BA}}_{w}(\mathrm{placebo})-\overline{\mathrm{BA}}_{w^{*}}(\mathrm{placebo})\geq 0$. The held-out-run test uses $\tau=0.01$ BA points (Section 3.7).

\begin{table}[!htbp]
{\small\RaggedRight \textbf{Table 2.} Four questions, the quantity that answers each, where it is measured and where the Results report it.
Question 4 has two answers that are never pooled.\par}\vspace{3pt}
\noindent{\small\setlength{\tabcolsep}{3pt}%
\begin{tabular}{@{}>{\RaggedRight\arraybackslash}p{0.2738\linewidth}>{\RaggedRight\arraybackslash}p{0.2738\linewidth}>{\RaggedRight\arraybackslash}p{0.2738\linewidth}>{\RaggedRight\arraybackslash}p{0.1387\linewidth}@{}}
\toprule
{}question & quantity & measured on & results \\
\midrule
{}1. How much are scores inflated, and by what? & BA(leaked) − BA(placebo), per decoder; its split into exposure and support & the contaminated benchmark & Section 4.2 (also 4.3--4.5) \\
{}2. Does the order of decoders change? & ranking distortion D = G(leaked) − G(placebo) & the contaminated benchmark & Section 4.3; forecast in 4.4 \\
{}3. Does the selected architecture change? & top-ranked architecture, contaminated vs clean & the benchmark or a selection run & Sections 4.3, 4.5 \\
{}4a. Is the selected architecture worse on clean data? (within the benchmark) & apparent choice gap: placebo-arm accuracy of the clean winner minus that of the contaminated choice & the placebo arm of the same test trials whose scores also define the clean winner: non-negative by construction, not an independent cost & Section 4.3 \\
{}4b. Is the selected architecture worse on clean data? (held-out run) & held-out-run selection regret: accuracy of the clean choice minus that of the contaminated choice & a separate run never used for fitting or selection & Section 4.5 \\
\bottomrule
\end{tabular}}%
\end{table}

Only the held-out-run selection regret estimates a cost on new data.
The apparent choice gap is measured on the same test trials whose placebo-arm scores choose the clean winner, so its cohort mean cannot be negative, and neither a t interval nor a bootstrap that re-selects on the same scores accounts for choosing and scoring on the same trials.
It is a diagnostic of how far apart the two choices are on those trials.

For a clean score leader $w$ and a rival $r$ with clean margin $m=\mathrm{BA}_w-\mathrm{BA}_r$, a strict overtake occurs when the rival's inflation exceeds the leader's inflation by more than $m$. The selected architecture additionally depends on the scores of the other candidates and the specified tie-breaking rule (including its tolerance). This margin condition describes the differential-contamination mechanism discussed by \textcite{Xiao2026}; Section 5.2 writes the inflation itself as an accounting identity.

\begin{pmisalgorithm}{\textbf{Algorithm 2.} Comparison and selection within a contaminated benchmark (part A) and on a separate clean run (part B, continued in Section 3.7). Part A gives the within-benchmark answers to Q1--Q3 and only an apparent answer to Q4; part B measures a change of choice (Q3) and its cost (Q4) on a separate clean run (Table 2).}
\algpart{\textbf{Part A. Benchmark arms} (HS-Stroke, or Lee2019 at one dose $\delta>0$; one read-out and one training-seed replicate; Sections 3.4--3.5). Subscripts $j$, $u$ and $f$ of sets and training sets are omitted inside the first loop.}
\algio{Require:}{$\mathcal{H},\,\mathcal{K}$; for each $j$, $u$ and $f$: $\mathcal{T},\,\mathcal{S},\,\mathcal{W}$ and $\xi^{\alpha}$; on HS-Stroke, $\mathcal{E},\,\mathcal{X},\,\mathcal{Z}$; on Lee2019, $\mathcal{X}_\delta,\,\mathcal{Z}_\delta,\,\mathcal{Z}_0$ and, if \mbox{$\delta=0.4$}, $\mathcal{X}_{\mathrm{B}}$}
\algio{Ensure:}{$\operatorname{Summary}$ over participants of $I_{jh}$ for each $h\in\mathcal{H}$, of $\Gamma_{jh}(\alpha,\alpha')$ for each $h\in\mathcal{H}$ and $(\alpha,\alpha')\in\mathcal{K}$ (HS-Stroke: three path terms and their total; Lee2019: two terms at \mbox{$\delta=0.4$} and none at other doses), and of $D_{j,hg}$ for each pair $h\neq g$ in $\mathcal{H}$; choices $w$ and $w^{*}$; apparent choice gap $\Lambda$}
\algstep{\textbf{for} $j=1,\dots,n$, $u=1,\dots,U$ and each fold $f$ \textbf{do}}
\algstep[1]{$\mathcal{M}^{\mathrm{clean}}\leftarrow\mathcal{S}$}
\algstep[1]{\textbf{if} cohort $=$ HS-Stroke \textbf{then}}
\algstep[2]{$\mathcal{M}^{\mathrm{leaked}}\leftarrow\mathcal{S}\uplus\mathcal{E}\uplus\mathcal{X},\qquad \mathcal{M}^{\mathrm{placebo}}\leftarrow\mathcal{S}\uplus\mathcal{E}\uplus\mathcal{Z}$}
\algstep[2]{$(\mathcal{X}_{\mathrm{A}},\mathcal{X}_{\mathrm{B}},\mathcal{Z}_{\mathrm{A}},\mathcal{Z}_{\mathrm{B}})\leftarrow\operatorname{Halve}(\mathcal{X},\mathcal{Z})$}
\algstep[2]{$\mathcal{M}^{\mathrm{A}}\leftarrow\mathcal{S}\uplus\mathcal{E}\uplus\mathcal{X}_{\mathrm{A}}\uplus\mathcal{Z}_{\mathrm{B}},\qquad \mathcal{M}^{\mathrm{B}}\leftarrow\mathcal{S}\uplus\mathcal{E}\uplus\mathcal{Z}_{\mathrm{A}}\uplus\mathcal{X}_{\mathrm{B}}$}
\algstep[1]{\textbf{else} \algnote{cohort $=$ Lee2019}}
\algstep[2]{$\mathcal{M}^{\mathrm{leaked}}\leftarrow\mathcal{S}\uplus\mathcal{X}_\delta\uplus\mathcal{Z}_\delta,\qquad \mathcal{M}^{\mathrm{placebo}}\leftarrow\mathcal{S}\uplus\mathcal{Z}_0$}
\algstep[2]{\textbf{if} $\delta=0.4$ \textbf{then} $\mathcal{X}_{\mathrm{A}}\leftarrow\mathcal{X}_\delta,\quad \mathcal{M}^{\mathrm{A}}\leftarrow\mathcal{M}^{\mathrm{leaked}},\quad \mathcal{M}^{\mathrm{B}}\leftarrow\mathcal{S}\uplus\mathcal{X}_{\mathrm{B}}\uplus\mathcal{Z}_\delta$}
\algstep[1]{\textbf{assert} $\mathcal{T}\cap\operatorname{supp}(\mathcal{M}^{\mathrm{placebo}}\uplus\mathcal{W})=\emptyset$ and $|\mathcal{M}^{\alpha}|=|\mathcal{M}^{\mathrm{placebo}}|$ for every arm $\alpha\neq\mathrm{clean}$}
\algstep[1]{\textbf{for each} $h\in\mathcal{H}$ and arm $\alpha$ \textbf{do}}
\algstep[2]{$\theta\leftarrow\operatorname{Fit}_h(\mathcal{M}^{\alpha};\,\mathcal{W},\,\xi^{\alpha}),\qquad \chi^{\alpha}_{hu}(x)\leftarrow\mathbf{1}[\hat y_\theta(x)=y_x]$ for all $x\in\mathcal{T}$}
\algstep[1]{\textbf{if} cohort $=$ HS-Stroke or $\delta=0.4$ \textbf{then}}
\algstep[2]{\textbf{assert} $\operatorname{supp}(\mathcal{X}_{\mathrm{A}})\cap\operatorname{supp}(\mathcal{X}_{\mathrm{B}})=\emptyset,\;\; |\operatorname{supp}(\mathcal{M}^{\mathrm{A}})|=|\operatorname{supp}(\mathcal{M}^{\mathrm{B}})|$ \algnote{fixed support}}
\algstep[2]{$\mathcal{Q}\leftarrow\operatorname{supp}(\mathcal{X}_{\mathrm{A}}\uplus\mathcal{X}_{\mathrm{B}})$}
\algstep[2]{\textbf{for each} $h\in\mathcal{H}$ and $x\in\mathcal{Q}$ \textbf{do}}
\algstep[3]{$\big(\chi^{\mathrm{own}}_{hu}(x),\chi^{\mathrm{other}}_{hu}(x)\big)\leftarrow\big(\chi^{\mathrm{A}}_{hu}(x),\chi^{\mathrm{B}}_{hu}(x)\big)$ \textbf{if} $x\in\operatorname{supp}(\mathcal{X}_{\mathrm{A}})$, \textbf{else} $\big(\chi^{\mathrm{B}}_{hu}(x),\chi^{\mathrm{A}}_{hu}(x)\big)$}
\algstep{\textbf{for} $j=1,\dots,n$ and each $h\in\mathcal{H}$ \textbf{do}}
\algstep[1]{$\mathrm{BA}_{jh}(\alpha)\leftarrow\frac{100}{U}\sum_{u=1}^{U}\operatorname{CB}_{x\in\mathcal{T}_{ju}}\chi^{\alpha}_{hu}(x)$ for each arm $\alpha$}
\algstep[1]{$I_{jh}\leftarrow\mathrm{BA}_{jh}(\mathrm{leaked})-\mathrm{BA}_{jh}(\mathrm{placebo})$ \algnote{Q1: inflation}}
\algstep[1]{\textbf{if} cohort $=$ HS-Stroke or $\delta=0.4$ \textbf{then}}
\algstep[2]{$\Gamma_{jh}(\mathrm{own},\mathrm{other})\leftarrow\frac{100}{U}\sum_{u=1}^{U}\operatorname{CB}_{x\in\mathcal{Q}_{ju}}\big[\chi^{\mathrm{own}}_{hu}(x)-\chi^{\mathrm{other}}_{hu}(x)\big]$ \algnote{Q1: exposure}}
\algstep[2]{$\Gamma_{jh}(\mathrm{other},\mathrm{placebo})\leftarrow\frac{100}{U}\sum_{u=1}^{U}\operatorname{CB}_{x\in\mathcal{Q}_{ju}}\big[\chi^{\mathrm{other}}_{hu}(x)-\chi^{\mathrm{placebo}}_{hu}(x)\big]$ \algnote{Q1: support}}
\algstep[1]{\textbf{if} cohort $=$ HS-Stroke \textbf{then}}
\algstep[2]{$\Gamma_{jh}(\mathrm{leaked},\mathrm{own})\leftarrow\frac{100}{U}\sum_{u=1}^{U}\operatorname{CB}_{x\in\mathcal{Q}_{ju}}\big[\chi^{\mathrm{leaked}}_{hu}(x)-\chi^{\mathrm{own}}_{hu}(x)\big]$ \algnote{Q1: increment}}
\algstep[2]{$\Gamma_{jh}(\mathrm{leaked},\mathrm{placebo})\leftarrow\Gamma_{jh}(\mathrm{own},\mathrm{other})+\Gamma_{jh}(\mathrm{other},\mathrm{placebo})+\Gamma_{jh}(\mathrm{leaked},\mathrm{own})$ \algnote{Q1: total}}
\algstep{\textbf{for} $j=1,\dots,n$ and each pair $h\neq g$ in $\mathcal{H}$ \textbf{do}}
\algstep[1]{$G_{j,hg}(\alpha)\leftarrow\mathrm{BA}_{jh}(\alpha)-\mathrm{BA}_{jg}(\alpha)$ for $\alpha\in\{\mathrm{placebo},\mathrm{leaked}\}$}
\algstep[1]{$D_{j,hg}\leftarrow G_{j,hg}(\mathrm{leaked})-G_{j,hg}(\mathrm{placebo})$ \algnote{Q2: distortion}}
\algstep{$w\leftarrow\operatorname{Sel}_0\big(\overline{\mathrm{BA}}(\mathrm{placebo})\big),\qquad w^{*}\leftarrow\operatorname{Sel}_0\big(\overline{\mathrm{BA}}(\mathrm{leaked})\big)$ \algnote{Q3: choices}}
\algstep{$\Lambda\leftarrow\overline{\mathrm{BA}}_{w}(\mathrm{placebo})-\overline{\mathrm{BA}}_{w^{*}}(\mathrm{placebo})$ \algnote{Q4a: $\Lambda\geq0$ by construction}}
\algstep{\textbf{return} $\operatorname{Summary}(I_{1h},\dots,I_{nh})$ for each $h\in\mathcal{H}$; $\operatorname{Summary}\big(\Gamma_{1h}(\alpha,\alpha'),\dots,\Gamma_{nh}(\alpha,\alpha')\big)$ for each $h\in\mathcal{H}$ and $(\alpha,\alpha')\in\mathcal{K}$; $\operatorname{Summary}(D_{1,hg},\dots,D_{n,hg})$ for each pair $h\neq g$ in $\mathcal{H}$; $w,\; w^{*},\; \Lambda$}
\end{pmisalgorithm}

\subsection{Pre-specified forecasts from single-copy effects}

Two forecasts, both on Lee2019 and both fixed before their outcomes, tested whether effects measured on single copies carry over to benchmarks.

Forecast 1 concerned sliding windows. The single-copy shift curve (Section 3.3), mapped through a fixed functional, was to predict the inflation produced by overlapping 2-s windows in two tracks. In the \textit{fixed-density} track, 300 offset-0 base windows were joined by one window of each exposed anchor trial at a given lag, so that the share of copied windows was constant; the outcome was the retention of the copy effect at each lag. In the \textit{realistic} track, training sets were built with sliding windows at strides of 1,000, 500 and 250 ms (50 \%, 75 \% and 87.5 \% overlap); the outcome was the share q of the exact-copy effect realised without any exact copy. Competing predictors were the plain fraction of overlapping samples, an any-overlap indicator, a count predictor and an exact-copy-only predictor; a forecast that a competitor beat significantly was classed as contradicted.

Forecast 2 concerned ranking distortion. The distortion of a decoder gap was predicted to equal δ times the difference between the two decoders' single-copy accuracy effects, measured beforehand on the same participants (the slope dc; Supplementary Table S30). To be supported, the prediction had to beat, in squared error, a no-distortion baseline and a ceiling baseline (every exposed trial counted as correct, given each participant's observed placebo-arm predictions); be accurate at every dose; and, for the primary pair (ShallowConvNet − EEGNet), place the dose at which the early-stopped gap changes sign inside its predicted 95 \% interval. By a rule fixed in advance, the overall classification of the forecast was the lower of the classifications of the two training-seed replicates.

\subsection{The held-out-run selection test}

The held-out-run test separates fitting, selection and evaluation by assigning them to different recording runs (Figure 1d; Algorithm 2, part B). Each Dreyer2023 participant recorded six runs in one session: two calibration runs with sham feedback, then four runs with online feedback \parencite{Dreyer2023}. Runs 1--4 fit the three candidate architectures (TS+LR, EEGNet and ShallowConvNet), run 5 selects one of them and run 6 evaluates it, after a refit on clean runs 1--5. The trials of participant $j$'s six runs are $\mathcal{R}_{j1},\dots,\mathcal{R}_{j6}$, with 40 trials per run and 20 per class. The scored window is the 1.25 s after the cue, before any feedback; a cue-and-feedback window (0--4 s) is secondary.

The selection stage uses two arms with equal numbers of rows. Each architecture is fitted on runs 1--4 and scored on run 5 twice: with a clean training set, which holds placebo copies but no copy of a run-5 trial, and with one exact copy of every run-5 trial added (δ = 1.0, a deliberate stress test). In each arm, every architecture is fitted on the same 168 rows: 128 trials of runs 1--4 ($\mathcal{S}_j$) plus 40 added rows (in the clean arm, $\mathcal{Z}_j$, placebo copies of 40 of those training trials, 20 per class; in the contaminated arm, one copy of each run-5 trial). The other 32 trials of runs 1--4 ($\mathcal{W}_j$) are the validation set of the networks' early-stopped read-out; TS+LR, fitted exactly, does not use them. Both training and validation sets are class-balanced and were drawn from metadata alone. For arm $\pi\in\{\mathrm{clean},\mathrm{contaminated}\}$, $\mathcal{M}^{\pi}_j$ is the training set, and $V^{\pi}_{jh}$ is the run-5 BA of architecture $h$ after training on it. BA is averaged over training seeds $s=1,\dots,K_h$, with $K_h=5$ for the networks and $K_h=1$ for TS+LR; for each participant and seed, both arms use the same random inputs $\xi_{js}$, and $\theta_s$ is the decoder fitted with seed $s$.

There are two selection policies, one based on the clean arm and one on the contaminated arm, and each policy has the label $\pi$ of its arm. Under policy $\pi$, the architecture for participant $i$, $h^{\pi}_i$, is the one with the highest run-5 balanced accuracy averaged over the other participants and training seeds (leave-one-participant-out cross-fitting: 83 folds), with ties within 0.01 BA resolved by a fixed, predefined order of the candidate architectures, that is, by $\operatorname{Sel}_{0.01}$ (Section 3.5). This mirrors how a benchmark is used: no participant's own selection- or evaluation-run data inform the architecture scored on that participant, so the regret estimates the cost, on a new participant's untouched run, of choosing from a contaminated rather than a clean benchmark of other participants.

The chosen architecture is refitted on clean runs 1--5 (160 training and 40 validation trials, the same rows for every architecture) and scored once on participant $i$'s run 6; the run-6 accuracy of the clean choice minus that of the contaminated choice is the held-out-run selection regret. Because the refits do not depend on the policy, every architecture was refitted once per training seed for each participant. The training and validation sets are $\widetilde{\mathcal{S}}_j$ and $\widetilde{\mathcal{W}}_j$, the random inputs are $\tilde\xi_{js}$, and $E_{jh}$ is the resulting run-6 BA, averaged over $K_h$ training seeds that are separate from those of the selection stage. The policies therefore differ only in the architecture whose run-6 score they use. Run 6 was excluded from every fit, validation set and selection, which was verified for every fitting unit.

The participant bootstrap repeats both selections in every resample, so its interval includes the uncertainty of the choice itself (Section 3.8). A resample is described by multiplicities $\omega=(\omega_1,\dots,\omega_n)$, where $\omega_j$ is the number of times participant $j$ is drawn and $\sum_j\omega_j=n$; the original sample is $\omega^{(0)}=(1,\dots,1)$. In Algorithm 2, $\bar V^{\pi}_{ih}(\omega)$ is the mean of $V^{\pi}_{jh}$ over the participants $j\neq i$, each counted $\omega_j$ times. Every occurrence of participant $i$ is therefore excluded from the selection made for $i$. The vector of these means over $\mathcal{H}$ is $\bar V^{\pi}_{i}(\omega)$, the resulting choice is $h^{\pi}_i(\omega)$, and $E^{\pi}_i(\omega)$ is participant $i$'s run-6 BA for the chosen architecture. The function $\textsc{Regret}(\omega)$ returns the pair $(R(\omega),\mathbf{h}(\omega))$. The scalar $R(\omega)$ averages $E^{\mathrm{clean}}_i(\omega)-E^{\mathrm{contaminated}}_i(\omega)$ over the drawn participants, each counted $\omega_i$ times, and $\mathbf{h}(\omega)$ contains their choices $h^{\pi}_i(\omega)$ under both policies. The means are undefined only if one participant fills the whole resample ($\max_i\omega_i=n$), which leaves no others for the selection. As in the analysis code, $\textsc{Regret}$ then makes no selection and returns $(0,\emptyset)$, that is, zero regret and no choices. This is an implementation convention, not a general statistical rule, and it affected no result: no such resample occurred in any stored analysis. The original sample is valid, since $\max_i\omega^{(0)}_i=1<n$.

For the original sample, both outputs are used: $(R,\mathbf{h})=\textsc{Regret}(\omega^{(0)})$, where $R$ is the held-out-run selection regret and $\mathbf{h}$ contains the choice $h^{\pi}_i$ for every participant $i$ and policy $\pi$. For each bootstrap resample $\beta=1,\dots,20{,}000$, $\omega^{(\beta)}$ is drawn from a multinomial distribution with $n$ draws and equal probabilities $1/n$, and only the scalar output is used: $R^{(\beta)}=R(\omega^{(\beta)})$. These calculations use the stored values of $V$ and $E$, so no decoder is refitted. $\operatorname{Quantile}$ denotes an empirical quantile, with its probability level as a subscript and linear interpolation between ordered values. The 95 \% re-selection interval, CI, runs from the 0.025 to the 0.975 quantile of the $R^{(\beta)}$. Regret is classed as established if the two policies choose different architectures for at least one participant in the original sample and the 0.05 quantile of the $R^{(\beta)}$ exceeds zero. In Algorithm 2, the indicator $\mathrm{established}$ is 1 if both conditions hold and 0 otherwise.

\begin{pmisalgorithmcont}{\textbf{Algorithm 2 (continued).} \textbf{Part B. Held-out-run selection test} (Dreyer2023, $n=83$; applied separately to each window and read-out, with the cue window at the final epoch as the primary analysis; Section 3.7).}
\algio{Require:}{$\mathcal{H}$; for each $j$: $\mathcal{R}_{j1},\dots,\mathcal{R}_{j6},\,\mathcal{S}_j,\,\mathcal{W}_j,\,\mathcal{Z}_j,\,\widetilde{\mathcal{S}}_j,\,\widetilde{\mathcal{W}}_j$ and, for $s=1,\dots,K_h$, $\xi_{js},\,\tilde\xi_{js}$}
\algio{Ensure:}{choices $h^{\pi}_i$ for $\pi\in\{\mathrm{clean},\mathrm{contaminated}\}$; regret $R$ and its $\mathrm{CI}$, in BA points; $\mathrm{established}\in\{0,1\}$}
\algstep{\textbf{for} $j=1,\dots,n$ \textbf{do}}
\algstep[1]{\textbf{assert} $\mathcal{S}_j\uplus\mathcal{W}_j=\mathcal{R}_{j1}\uplus\cdots\uplus\mathcal{R}_{j4},\;\; |\mathcal{S}_j|=128,\;\; |\mathcal{W}_j|=32,\;\; |\mathcal{Z}_j|=40,\;\; \operatorname{supp}(\mathcal{Z}_j)\subseteq\mathcal{S}_j$}
\algstep[1]{\textbf{assert} $\widetilde{\mathcal{S}}_j\uplus\widetilde{\mathcal{W}}_j=\mathcal{R}_{j1}\uplus\cdots\uplus\mathcal{R}_{j5},\;\; |\widetilde{\mathcal{S}}_j|=160,\;\; |\widetilde{\mathcal{W}}_j|=40$}
\algstep[1]{$\mathcal{M}^{\mathrm{clean}}_j\leftarrow\mathcal{S}_j\uplus\mathcal{Z}_j,\qquad \mathcal{M}^{\mathrm{contaminated}}_j\leftarrow\mathcal{S}_j\uplus\{x':x\in\mathcal{R}_{j5}\}$ \algnote{$128+40$ rows each; $\delta=1.0$}}
\algstep[1]{\textbf{assert} $\mathcal{R}_{j6}\cap\operatorname{supp}\big(\mathcal{M}^{\mathrm{clean}}_j\uplus\mathcal{M}^{\mathrm{contaminated}}_j\uplus\mathcal{W}_j\uplus\widetilde{\mathcal{S}}_j\uplus\widetilde{\mathcal{W}}_j\big)=\emptyset$}
\algstep[1]{\textbf{for each} $h\in\mathcal{H}$ \textbf{do}}
\algstep[2]{\textbf{for each} $\pi\in\{\mathrm{clean},\mathrm{contaminated}\}$ \textbf{do}}
\algstep[3]{$\theta_s\leftarrow\operatorname{Fit}_h(\mathcal{M}^{\pi}_j;\,\mathcal{W}_j,\,\xi_{js})$ for $s=1,\dots,K_h$}
\algstep[3]{$V^{\pi}_{jh}\leftarrow\frac{100}{K_h}\sum_{s=1}^{K_h}\operatorname{CB}_{x\in\mathcal{R}_{j5}}\mathbf{1}[\hat y_{\theta_s}(x)=y_x]$ \algnote{run 5: selection}}
\algstep[2]{$\theta_s\leftarrow\operatorname{Fit}_h(\widetilde{\mathcal{S}}_j;\,\widetilde{\mathcal{W}}_j,\,\tilde\xi_{js})$ for $s=1,\dots,K_h$ \algnote{clean refit}}
\algstep[2]{$E_{jh}\leftarrow\frac{100}{K_h}\sum_{s=1}^{K_h}\operatorname{CB}_{x\in\mathcal{R}_{j6}}\mathbf{1}[\hat y_{\theta_s}(x)=y_x]$ \algnote{run 6: evaluation}}
\algstep{\textbf{function} $\textsc{Regret}(\omega)$ \algnote{uses stored $V$ and $E$; no refits}}
\algstep[1]{\textbf{if} $\max_i\omega_i=n$ \textbf{then return} $(0,\emptyset)$ \algnote{no selection is possible}}
\algstep[1]{\textbf{for each} $i$ with $\omega_i>0$ and each $\pi\in\{\mathrm{clean},\mathrm{contaminated}\}$ \textbf{do}}
\algstep[2]{$\bar V^{\pi}_{ih}(\omega)\leftarrow\frac{1}{n-\omega_i}\sum_{j\neq i}\omega_j V^{\pi}_{jh}$ for each $h\in\mathcal{H}$ \algnote{all occurrences of $i$ excluded}}
\algstep[2]{$g\leftarrow\operatorname{Sel}_{0.01}\big(\bar V^{\pi}_{i}(\omega)\big),\qquad h^{\pi}_i(\omega)\leftarrow g,\qquad E^{\pi}_i(\omega)\leftarrow E_{ig}$}
\algstep[1]{$R(\omega)\leftarrow\frac{1}{n}\sum_{i:\,\omega_i>0}\omega_i\big[E^{\mathrm{clean}}_i(\omega)-E^{\mathrm{contaminated}}_i(\omega)\big],\qquad \mathbf{h}(\omega)\leftarrow\big(h^{\pi}_i(\omega)\big)_{\pi;\,i:\,\omega_i>0}$}
\algstep[1]{\textbf{return} $(R(\omega),\mathbf{h}(\omega))$}
\algstep{$(R,\mathbf{h})\leftarrow\textsc{Regret}(\omega^{(0)}),\qquad (h^{\pi}_i)_{\pi;\,i=1,\dots,n}\leftarrow\mathbf{h}$ \algnote{Q4b: regret; Q3: choices}}
\algstep{\textbf{for} $\beta=1,\dots,20{,}000$ \textbf{do}}
\algstep[1]{$\omega^{(\beta)}\sim\operatorname{Multinomial}(n;\,\tfrac{1}{n},\dots,\tfrac{1}{n}),\qquad (R^{(\beta)},\,\cdot\,)\leftarrow\textsc{Regret}(\omega^{(\beta)})$ \algnote{scalar only}}
\algstep{$\mathrm{CI}\leftarrow\big[\operatorname{Quantile}_{0.025}(\{R^{(\beta)}\}),\;\operatorname{Quantile}_{0.975}(\{R^{(\beta)}\})\big]$}
\algstep{$\mathrm{established}\leftarrow\mathbf{1}\big[\,(\exists\,i:\,h^{\mathrm{clean}}_i\neq h^{\mathrm{contaminated}}_i)\wedge\operatorname{Quantile}_{0.05}(\{R^{(\beta)}\})>0\,\big]$}
\algstep{\textbf{return} $(h^{\mathrm{clean}}_i,h^{\mathrm{contaminated}}_i)_{i=1}^{n},\; R,\; \mathrm{CI},\; \mathrm{established}$}
\end{pmisalgorithmcont}

Descriptive confound controls used TS+LR decoders trained on the pre-cue interval [−1.25, 0) s or on the EOG channels alone, the latter in the cue and in the cue-and-feedback windows.

Run 6 is a physically separate run of the same session, not another session and not independent participants, so the regret is an analogue of a deployment decision within one session, not an observation of a deployed system. The test does not cover personalised selection, in which each participant's own run 5 would choose that participant's architecture; that policy was not pre-specified or analysed.

\subsection{Statistical inference, decision rules and pre-specification}

The participant is the unit of analysis: pair- and trial-level values are averaged within participant first, with equal weight for the two classes ($\operatorname{CB}$, Section 3.3). We report participant means with 95 \% t intervals and the number of participants with a positive effect ($k/n$; $\operatorname{Summary}$, Section 3.3), and use exact or Monte Carlo sign-flip tests over participants \parencite{Nichols2002}, Holm-adjusted within families declared before each experiment (Supplementary Table S12); no correction is made across experiments. Bootstrap intervals are labelled as such.

Rankings and selections are judged against a pre-declared relevance threshold of 2 BA points; no equivalence region was declared for any analysis other than the low-response gate of Section 3.9, so a non-significant difference is never read as equivalence. A ranking change is a \textit{supported reversal} only if the distortion is significant after Holm adjustment and both gaps' 95 \% intervals exclude zero with opposite signs; a change of the selected architecture is \textit{supported} only if it rests on a supported reversal. A forecast is \textit{strongly supported} if all its criteria are met, \textit{partially supported} if some are, \textit{not supported} if it fails them, and \textit{contradicted} if a competitor predicts significantly better. In the held-out-run test, a participant bootstrap \parencite{Efron1979} repeats the selection in each resample, and regret is \textit{established} only if the two policies choose different architectures for at least one participant and the 5th percentile exceeds zero (Section 3.7). This rule was calibrated on synthetic data before any outcome (Supplementary Table S13 and Figure S1): over the five simulated null regimes (2,000 data sets each, 86 simulated participants) its false-regret rate was at most 0.044 (87 of 2,000; Monte Carlo SE 0.005), and its power, given a change of selection, was 0.50 for a 2-BA regret and 0.90 for a 3-BA regret; an alternative leave-one-out sign-flip rule was rejected before any outcome. The three secondary held-out-run analyses form one Holm family, whose adjusted bootstrap tail probabilities are approximate p-values calibrated at the 5 \% level only.

Hypotheses, experimental designs and statistical decision rules for prospective analyses were specified before examining their respective outcomes. Protocol deviations and methodological corrections are described in Supplementary Table S16. An additional simulation study examined the operating characteristics of the selection rule using synthetic data (Supplementary Section S7).

\subsection{Validation of the trial-level measurement}

After the analyses above, we validated the identity-swap measurement in two steps (Supplementary S9). First, synthetic learners were passed through the estimator and aggregation code used for EEG. Their effects were either zero by construction (twin pairs: distinct trials with identical input to the learner) or known in closed form from an independently written oracle; the TS+LR code path was also compared with an independent implementation, and seven deliberate implementation defects were injected. These checks test the estimator and its software, not how EEG decoders respond. Second, TS+LR, EEGNet and ShallowConvNet were refitted on one matched Lee2019 base under a pre-specified protocol: 54 participants and 1,080 pairs, with the same 240 base training trials (plus each arm's one copied row) and the same 60 clean validation trials per fold for every pipeline, whereas the historical TS+LR fits of Table 3b used a 300-trial base. With their standard recipes, the network refits reproduced bit for bit the fits of the 1,080-pair experiment in the note to Table 3b (a reproduction of the same fits, not a replication). Apart from the network d values, which repeat that note, the validation endpoints are new endpoints on known participants, not a further cohort or an external replication.

Besides d, each pair and its placebo swap were read on three further scales. The calibrated effect, $d_{\mathrm{cal}}$, is d after an arm-specific temperature fitted on the arm's clean validation trials \parencite{Guo2017}, with the inverse temperature searched in $[10^{-3}, 10^{3}]$; a cell's calibration is labelled \textit{not identified} when more than 5~\% of its pairs have a fitted inverse temperature at a bound of this interval, and the cell's calibrated values are then descriptive. The standardised margin, $d_{\mathrm{std}}$, expresses logit margins in units of the arm's validation standard deviation. Decisions give the signed BA contrast, gain $-$ loss, and the disagreement, gain $+$ loss, where gain (loss) is the percentage of scored trials that are correct (incorrect) only with their own copy; disagreement therefore counts changes of correctness (a tie counts as incorrect), which for binary decisions without ties are changes of the predicted class. Absolute readings, such as the calibrated absolute response, average the size of the own-versus-partner change, so opposite changes do not cancel. Clean BA on the other scored trials guarded accuracy as recipes varied. The candidate recipes were stronger TS+LR penalties (C = $10^{-2}$ and $10^{-4}$) and, for each network, the early-stopped read-out without weight decay and the final and early-stopped read-outs with weight decay 1, 10 or 100. A gate locked before any new outcome chose at most one candidate recipe per pipeline on 18 development participants (among candidates with mean clean BA at most 3 points below the standard recipe, calibration identified and, for TS+LR, a converged solver, the one with the smallest mean disagreement) and required, on the other 36, one-sided bounds at $\alpha' = 0.05/3$ within pre-declared margins for all criteria jointly (intersection--union; \cite{Schuirmann1987,Berger1982}). One amendment made the computation of the calibration rule match its written form; it followed the development fits and the linear development diagnostics, preceded any network development summary and any confirmation outcome, and later made the one evaluated candidate eligible; it also changed the label of descriptive TS+LR cells with exactly 5~\% of pairs at a bound (Supplementary Table S16 and §S9.6).

\section{Results}

\subsection{One exact copy raises the prediction for its own trial}

At the final-epoch or deterministic linear read-out, one copy raised the predicted probability of the trial it copied in every participant: for TS+LR and EEGNet in all three cohorts, and for all five architectures on Lee2019 (Table 3; Figure 2a, b).
With early stopping, TCFormer's effect was positive in 52 of 54 participants and every other network's in all participants.

\begin{table}[!htbp]
{\small\RaggedRight \textbf{Table 3.} Identity-swap effect d (probability points): participant mean [95 \% t interval], participants with d > 0 / participants.
(a) The two decoders tested in all three cohorts, at the final-epoch or deterministic linear read-out; each cohort and decoder is its own pair sample (last row).
These rows have no early-stopped read-out: TS+LR has a single deterministic read-out (solvers: Section 3.2), and these EEGNet experiments had no validation split.
The HS-Stroke TS+LR estimate is exploratory (cohort outcomes partly known); all other entries are prospective (for Shin2022, the first trial-level test on a release whose benchmark contrasts had been analysed earlier).\par}\vspace{3pt}
\noindent{\small\setlength{\tabcolsep}{3pt}%
\begin{tabular}{@{}>{\RaggedRight\arraybackslash}p{0.2606\linewidth}>{\RaggedRight\arraybackslash}p{0.2761\linewidth}>{\RaggedRight\arraybackslash}p{0.2062\linewidth}>{\RaggedRight\arraybackslash}p{0.2175\linewidth}@{}}
\toprule
{}decoder & HS-Stroke (14 participants) & Shin2022 (9) & Lee2019 (54) \\
\midrule
{}TS+LR & +1.18 [1.03, 1.32], 14/14 (exploratory) & +14.77 [13.05, 16.49], 9/9 & +9.16 [8.29, 10.03], 54/54 \\
{}EEGNet-8,2 & +6.94 [6.05, 7.83], 14/14 & +16.49 [13.00, 19.97], 9/9 & +13.29 [11.59, 14.99], 54/54 \\
{}EEGNet − TS+LR (on the EEGNet pairs) & +5.76 [4.95, 6.58], 14/14 & +1.72 [−1.51, 4.94], 6/9 & +4.12 [3.15, 5.08], 47/54 \\
{}trial pairs (TS+LR / EEGNet) & 8,080 / 2,714 & 1,052 / 1,052 & 8,640 / 2,160 \\
\bottomrule
\end{tabular}}%
\end{table}

\begin{table}[!htbp]
{\small\RaggedRight \textbf{Table 3 (continued).} (b) All five decoder architectures on the same 216 scored pairs of Lee2019 (54 participants; one pair per participant and run), at both read-outs.
The scored pairs are identical across rows, but training is not: TS+LR is fitted on 300 trials per fold and the networks on 240 trials with a 60-trial validation set, each with its own recipe, so differences between rows are descriptive, not effects of architecture alone; part c compares three pipelines on matched training sets and on several scales.
TCFormer is a transformer trained from scratch; CBraMod is the one foundation-model architecture, fine-tuned from its released weights or from random initialisation.\par}\vspace{3pt}
\noindent{\small\setlength{\tabcolsep}{3pt}%
\begin{tabular}{@{}>{\RaggedRight\arraybackslash}p{0.2560\linewidth}>{\RaggedRight\arraybackslash}p{0.2047\linewidth}>{\RaggedRight\arraybackslash}p{0.2436\linewidth}>{\RaggedRight\arraybackslash}p{0.2560\linewidth}@{}}
\toprule
{}decoder & training base per fold & final epoch or exact optimum & early-stopped \\
\midrule
{}TS+LR & 300 trials & +8.97 [7.86, 10.09], 54/54 & not applicable (exact optimum) \\
{}EEGNet-8,2 & 240 + 60 validation & +13.14 [11.32, 14.95], 54/54 & +8.49 [7.16, 9.82], 54/54 \\
{}TCFormer & 240 + 60 validation & +21.35 [17.59, 25.10], 54/54 & +13.15 [10.73, 15.57], 52/54 \\
{}ShallowConvNet & 240 + 60 validation & +28.67 [23.75, 33.59], 54/54 & +16.66 [14.13, 19.20], 54/54 \\
{}CBraMod, pretrained & 240 + 60 validation & +32.57 [28.05, 37.09], 54/54 & +13.33 [10.48, 16.19], 54/54 \\
{}CBraMod, random initialisation & 240 + 60 validation & +34.20 [29.43, 38.98], 54/54 & +15.69 [12.91, 18.46], 54/54 \\
\bottomrule
\end{tabular}}%
\par\vspace{3pt}{\footnotesize \textit{Note.} The 216 pairs of part b are a subset of the 1,080 pairs of the Lee2019 validation-split experiment, and the EEGNet and ShallowConvNet values are that experiment's fits scored on this subset.
Over all 1,080 pairs, the same fits gave EEGNet +14.04 [12.32, 15.76] and ShallowConvNet +30.84 [26.60, 35.08] at the final epoch and +8.65 [7.50, 9.80] and +17.59 [15.34, 19.84] early-stopped (all 54/54): a different target, not an independent replication, and not interchangeable with part a (different pair samples and training sets) or with part b (the same fits scored on a different pair sample) (Supplementary Tables S18 and S19).\par}
\end{table}

The size of the effect depended on decoder and data. The linear decoder's effect ranged from +1.18 probability points on HS-Stroke to +14.77 on Shin2022. EEGNet exhibited a significantly larger effect than TS+LR on HS-Stroke and Lee2019, whereas the difference on Shin2022 was inconclusive (+1.72 [−1.51, 4.94], 6/9). On the 216 Lee2019 pairs scored by all five decoders, every network's probability-point effect exceeded the linear decoder's at the final epoch and was smaller, but never removed, when early-stopped (Table 3b; Figure 2b). Because the decoders differ in training base and recipe, and the linear and convolutional results on these pairs were known before the transformer and foundation-model fits, this ordering is descriptive; it also depends on the scale (Table 3c).

For TS+LR, the effect is classical self-influence: a one-step approximation from the base model predicted d without any refit. The prediction-to-refit ratio of participant means was 1.057 on Lee2019 and 1.08 on Shin2022, with pair-level correlations of 0.977 and 0.971, meeting the pre-specified criterion in both cohorts. On HS-Stroke, an exploratory post hoc comparison against the original L-BFGS refits gave a ratio of 1.014 and a correlation of 0.971 (Supplementary Table S20; Figure S4). Holding the Riemannian reference fixed at its base value left d essentially unchanged in the same comparison (ratio 0.9997; pair-level correlation 0.9996), suggesting that the effect in this cohort is predominantly classifier self-influence rather than a shift of the reference.

We also examined whether pretraining changes the size of the effect. For the one foundation-model architecture tested, on one cohort, we detected no reduction attributable to pretraining: pretrained minus random initialisation was −1.64 [−5.20, 1.93], 20/54 at the final epoch and −2.35 [−5.94, 1.23], 19/54 early-stopped (Holm p 0.59 for both, over the four fine-tuning contrasts; not an equivalence test). Both point estimates are small reductions, and reductions of approximately 5--6 probability points remain compatible with the confidence intervals. With a frozen encoder and a linear probe, the effect was present with randomly initialised features, and pretraining increased it: +1.81 [1.17, 2.45], 41/54 (Holm p 2.0 × 10⁻⁶, over two probe contrasts) (Figure 2c; Supplementary Table S9).

The interpretation of these contrasts is limited by a failed validity check.
The released weights were engaged on our inputs, but a pre-declared input-format check failed: masked-patch reconstruction error was 0.683 on the 20-channel study input against 0.523 in the pretraining format, beyond the 0.10 tolerance, and the two inputs differ in band and signal statistics as well as in channels (permuting the channels changed the error by less than 0.01, so the check does not isolate a montage effect).
The pretraining-format input minus the study input gave a final-epoch difference in d of −0.16 [−3.81, 3.49], 26/54, which is inconclusive and does not show that the input format is irrelevant (Supplementary Tables S8 and S9).
Under the evaluated conditions, pretraining did not significantly reduce the identity-swap effect in the fine-tuned CBraMod models.

Among the controls, placebo swaps were null or small for the linear and convolutional decoders: all estimates lay between −0.14 and +0.16 probability points, and the only interval excluding 0 was HS-Stroke EEGNet (−0.14; unadjusted p 0.046, Holm p 0.09) (Figure 2a; Supplementary Table S14 and Figure S2a). TCFormer's placebos were −0.18 [−1.21, 0.86] and −0.40 [−1.56, 0.75], with intervals including 0. One placebo excluded 0 and was larger: for CBraMod fine-tuned from random initialisation the final-epoch placebo was −1.57 [−2.87, −0.26] (23/54 positive; unadjusted Monte Carlo p 0.017). It is small beside that decoder's +34.20, of opposite sign and absent at the early-stopped read-out (−0.19 [−1.53, 1.15]); because each placebo's sign was drawn at random, its expected mean is zero, and two intervals excluding zero among the 19 placebo rows of Supplementary Table S14 (unadjusted p 0.046 and 0.017) are compatible with chance; this does not show the effect to be null, so it is reported rather than treated as zero. Repeated fits with identical inputs and seeds were bit-identical in every experiment for which this control was pre-specified, which shows computational determinism, not statistical validity.

The validation supported the measurement within its tested scope. On synthetic data, the estimator returned exactly zero where the effect was zero by construction, and in the seven linear cases with a closed-form effect it matched the independently written oracle to within $2.5\times10^{-13}$ probability points (calibrated readings: $2.1\times10^{-12}$), with identical decisions in every pair; known non-zero effects exposed all seven injected defects, whereas the zero cases exposed only one (Supplementary Tables S44 and S45; Figure S8a). These are checks of the estimator and its software, not of EEG decoders. On the matched Lee2019 base, the refitted networks reproduced the archived fits bit for bit (the same fits on the same participants, not a replication). Every pipeline responded to its own copy in $d$, $d_{\mathrm{std}}$ and decisions, with every interval excluding zero (Table 3c): one copy switched 17.15--29.59~\% of scored-trial decisions between correct and incorrect, against 1.14--5.51~\% in placebo swaps (Figure S8b).

\begin{table}[!htbp]
{\small\RaggedRight \textbf{Table 3 (continued).} (c) Three pipelines refitted on one matched Lee2019 base (Section 3.9; 54 participants and 1,080 pairs; for every pipeline, the same 240 base training trials plus each arm's one copied row, and the same 60 clean validation trials per fold). Participant mean [95~\% t interval]; for d, participants with d > 0 / participants. d, probability points on each pipeline's own scale; $d_{\mathrm{std}}$, validation-logit SD units; signed BA contrast (gain − loss), BA points; disagreement (gain + loss), \% of scored trials that are correct in one arm and incorrect in the other (ties count as incorrect), for the own copy and for the placebo swap, whose separate refits expose no scored trial.\par}\vspace{3pt}
\noindent{\footnotesize\setlength{\tabcolsep}{3pt}%
\begin{tabular}{@{}>{\RaggedRight\arraybackslash}p{0.1902\linewidth}>{\RaggedRight\arraybackslash}p{0.1617\linewidth}>{\RaggedRight\arraybackslash}p{0.1522\linewidth}>{\RaggedRight\arraybackslash}p{0.1522\linewidth}>{\RaggedRight\arraybackslash}p{0.1474\linewidth}>{\RaggedRight\arraybackslash}p{0.1284\linewidth}@{}}
\toprule
{}pipeline and read-out & d (probability points) & $d_{\mathrm{std}}$ (SD units) & signed BA contrast (BA points) & disagreement, own copy (\%) & disagreement, placebo (\%) \\
\midrule
{}TS+LR, C = 1 (deterministic) & +9.66 [8.66, 10.66], 54/54 & +0.347 [0.292, 0.401] & +17.93 [15.18, 20.68] & 17.93 [15.18, 20.68] & 1.14 [0.74, 1.55] \\
{}EEGNet-8,2, final epoch & +14.04 [12.32, 15.76], 54/54 & +0.552 [0.461, 0.644] & +22.18 [18.23, 26.12] & 22.18 [18.23, 26.12] & 4.03 [2.99, 5.06] \\
{}EEGNet-8,2, early-stopped & +8.65 [7.50, 9.80], 54/54 & +0.421 [0.359, 0.484] & +16.70 [13.99, 19.41] & 17.15 [14.35, 19.95] & 4.59 [3.27, 5.92] \\
{}ShallowConvNet, final epoch & +30.84 [26.60, 35.08], 54/54 & +1.105 [0.951, 1.259] & +29.59 [25.18, 34.00] & 29.59 [25.18, 34.00] & 3.91 [2.98, 4.84] \\
{}ShallowConvNet, early-stopped & +17.59 [15.34, 19.84], 54/54 & +0.736 [0.651, 0.820] & +23.70 [20.63, 26.76] & 24.04 [20.92, 27.15] & 5.51 [4.14, 6.88] \\
\bottomrule
\end{tabular}}%
\par\vspace{3pt}{\footnotesize \textit{Note.} New endpoints on known participants. The network rows reproduce the 1,080-pair validation-split fits (note to part b; the same fits, not a replication); the TS+LR row is a new fit on the 240-trial base, not the historical 300-trial base of parts a and b. Calibrated values (descriptive for the networks, whose calibration was not identified under the protocol's rule), the gate and the other cells are in Supplementary Tables S46--S51.\par}
\end{table}

Comparisons between pipelines depended on the scale. On matched training sets, EEGNet minus TS+LR at the final epoch was +4.38 [3.33, 5.44] probability points in $d$, +0.206 [0.151, 0.260] in $d_{\mathrm{std}}$ and +4.24 [1.45, 7.04] BA points in decisions. In $d_{\mathrm{cal}}$ it was −0.21 [−1.29, 0.88], a descriptive value: under the protocol's rule EEGNet's calibration was not identified (12.78~\% of pairs at a temperature bound, against a limit of 5~\%; TS+LR 4.72~\%), and an interval that includes zero does not show equal responses. At the final epoch, ShallowConvNet exceeded both other pipelines in $d$, $d_{\mathrm{std}}$ and decisions; its calibrated values were also larger but are descriptive. Changing a recipe is not a pure rescaling. A positive rescaling of fixed logits leaves decisions and each arm's standardised margins unchanged, and calibrated values too while both temperatures stay interior. Weakening the TS+LR penalty from C = 1 to 100 raised $d$ from 9.66 to 24.58 points with $d_{\mathrm{cal}}$ nearly unchanged (8.68 to 8.80; at C = 100, exactly 5~\% of pairs were at a bound, the limit of the rule), as a rescaling would, but the decision effect also rose, from 17.93 to 25.46 BA points, which a rescaling cannot produce because it leaves decisions unchanged. Strengthening the penalty to C = $10^{-2}$ cut $d$ to 0.56 and $d_{\mathrm{cal}}$ to 2.20 (descriptive; calibration not identified) but still switched 5.46~\% of decisions, with 4.03 points less clean BA (Figure S8c). Early stopping reduced EEGNet's decision effect (−5.47 [−7.86, −3.09] BA points); its calibrated effect changed by −0.02 [−0.31, 0.28], a descriptive value because the calibration of neither read-out was identified.

No useful low-response recipe was established among those tested under the pre-specified joint criteria. TS+LR and EEGNet had no eligible development candidate, so their gates were not evaluable (every candidate either lost more than 3 points of clean BA or had calibration not identified). The one eligible candidate, ShallowConvNet with weight decay 1 at the final epoch, was rejected on the 36 confirmation participants by its decision endpoints: its signed BA contrast was +28.70 BA points (one-sided bounds [22.54, 34.86]; margin ±1) and its disagreement 28.70~\% (margin 2~\%), with non-inferior clean BA (+0.46; one-sided bounds [0.10, 0.83]). Its calibrated d, +16.44 points (one-sided bounds [13.48, 19.41]) against a margin of ±0.25, is descriptive, because its calibration was not identified at confirmation (5.97~\% of pairs at a bound; Supplementary Tables S50 and S51). For the standard and early-stopped network recipes, the placebo swaps already exceeded the absolute margins: their disagreement was 3.91--5.51~\% against 2~\% (their calibrated absolute response, 1.99--2.53 against 1 point, is descriptive, because the identification of the placebo arms' calibration was not assessed). These no-exposure flip rates also exceed the flip rate of about 2.5~\% below which the ±1 bound on the signed BA contrast was attainable with 36 participants (Supplementary S9.6). These placebo values are empirical references for the recipes tested, not lower bounds for other recipes, but they limit how the gate's criteria, especially the absolute ones, can be interpreted for these networks. The result does not show that no low-response recipe exists.

\begin{figure}[!tbp]
\centering
\includegraphics{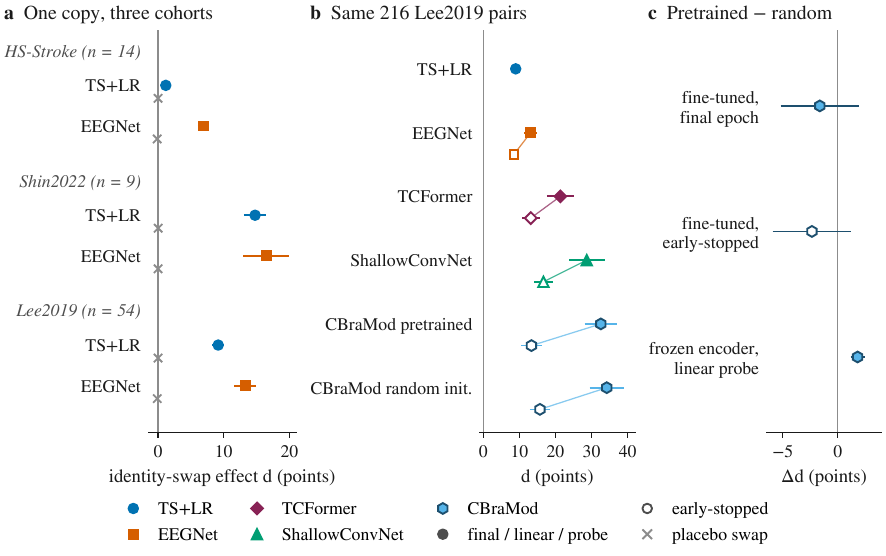}
\par\vspace{4pt}\begin{minipage}{\linewidth}\footnotesize \textbf{Figure 2.} Trial-level effect of one exact copy.
(a) Identity-swap effect d (filled markers) and placebo swap (grey crosses, with their intervals) for the two decoders tested in all three cohorts, at the final-epoch or deterministic linear read-out, with 95 \% t intervals over participants (participant numbers in the row headers).
The HS-Stroke TS+LR estimate is exploratory; all others are prospective.
(b) Lee2019: all five decoder architectures on the same 216 scored pairs (54 participants), a subset of the validation-split experiment's 1,080 pairs; filled, final-epoch or deterministic linear read-out; open, early-stopped, linked by a thin line to the same decoder's final-epoch value.
The pairs are matched but the training bases and recipes are not, so differences between decoders are descriptive (Table 3b).
(c) CBraMod pretrained minus architecture-matched random initialisation (Δd), fine-tuned at both read-outs (both intervals include 0) and as a frozen encoder with a linear probe (an increase whose interval excludes 0); no equivalence margin was declared.
Colour and marker identify the decoder in every figure.
Values: Table 3; Supplementary Tables S9, S14, S17 and S18.\end{minipage}
\end{figure}

\subsection{On a release with natural duplicates, exposure carries most of the inflation}

HS-Stroke is contaminated by its own release: its cumulative files place copies of 61--69 \% of the scored trials in training, depending on the fold seed.
Relative to the placebo set, the leaked set inflated EEGNet by +9.40 [7.63, 11.16] BA points (14/14), almost entirely on exposed trials (+14.15 on exposed against +0.46 [−0.07, 0.99] on unexposed trials).
For TS+LR the inflation was +2.25 [1.84, 2.67] (14/14; retrospective), again concentrated on exposed trials (+3.48 against −0.09 [−0.38, 0.19]).
Benchmark inflation therefore reflects an effect on exposed trials, diluted by the unexposed trials.

The split-half arms (Section 3.4) decompose the exposed-trial contrast into three path terms (Table 4; Figure 3a).
For EEGNet, the trial's own copy, at an equal number of extra distinct trials, contributed +12.18 [9.51, 14.85] of the +14.15; the support of half the same-run test copies contributed +1.27 [0.83, 1.70]; and the other half's copies, added with the trial's own copy present, a further +0.70 [0.33, 1.08].
For TS+LR the terms were +2.25 [1.70, 2.81], +0.72 [0.38, 1.06] and +0.50 [0.16, 0.84] of +3.48.
Exposure exceeded half support for both decoders (EEGNet +10.92 [8.17, 13.67], 14/14; TS+LR +1.53 [0.74, 2.33], 13/14).

\begin{table}[!htbp]
{\small\RaggedRight \textbf{Table 4.} Randomised split-half decomposition of the leaked − placebo contrast on exposed trials (HS-Stroke, 14 participants, 210 folds; BA points, mean [95 \% t interval], positive/n; Holm over 3 per decoder).
The first three columns are path terms that sum to the full contrast; the exposure − support column is a tested difference, not a fourth term.
Support shares are ratios of cohort means of the two support terms to the full contrast (in parentheses: half support relative to the half-density contrast, exposure + half support).
The decomposition is identified at half exposure density and along one path; another order of adding copies could divide the total differently.\par}\vspace{3pt}
\noindent{\scriptsize\setlength{\tabcolsep}{3pt}%
\begin{tabular}{@{}>{\RaggedRight\arraybackslash}p{0.0641\linewidth}>{\RaggedRight\arraybackslash}p{0.1375\linewidth}>{\RaggedRight\arraybackslash}p{0.1248\linewidth}>{\RaggedRight\arraybackslash}p{0.1621\linewidth}>{\RaggedRight\arraybackslash}p{0.1044\linewidth}>{\RaggedRight\arraybackslash}p{0.1416\linewidth}>{\RaggedRight\arraybackslash}p{0.0901\linewidth}>{\RaggedRight\arraybackslash}p{0.0828\linewidth}@{}}
\toprule
{}decoder & own-copy exposure, support fixed (A − B) & half same-run support (B − placebo) & other half's support, own copy present (leaked − A) & exposure − half support & full contrast on exposed trials (path sum) & support along the path & unexposed trials \\
\midrule
{}EEGNet & +12.18 [9.51, 14.85], 14/14 & +1.27 [0.83, 1.70], 14/14 & +0.70 [0.33, 1.08] & +10.92 [8.17, 13.67], 14/14 & +14.15 & 14 \% (9 \%) & +0.46 [−0.07, 0.99] \\
{}TS+LR & +2.25 [1.70, 2.81], 14/14 & +0.72 [0.38, 1.06], 13/14 & +0.50 [0.16, 0.84] & +1.53 [0.74, 2.33], 13/14 & +3.48 & 35 \% (24 \%) & −0.09 [−0.38, 0.19] \\
\bottomrule
\end{tabular}}%
\par\vspace{3pt}{\footnotesize \textit{Note.} The TS+LR all-trial inflation (+2.25 [1.84, 2.67]) and its own-copy exposure term (+2.25 [1.70, 2.81]) are different quantities with the same point value.
Full arm-level results: Supplementary Tables S22 and S23.\par}
\end{table}

Support was not negligible for the linear decoder: the two support terms together were 35 \% of its exposed-trial inflation, against 14 \% for EEGNet.
On the probability scale the linear decoder's support term was small (+0.10 [−0.01, 0.21] probability points, 10/14, against own-copy exposure +1.02 [0.89, 1.15], 14/14), so its BA contribution comes mostly from decisions near the class boundary.

\subsection{Unequal inflation reverses a decoder comparison and changes benchmark choices}

On HS-Stroke the release's natural duplicates inflated TS+LR by +2.25, EEGNet by +9.40 and ShallowConvNet by +19.25 BA points (Supplementary Table S22). This unequal inflation reversed the closest pair. The ShallowConvNet − EEGNet gap went from −1.97 [−3.13, −0.82] on the placebo arm to +7.88 [5.95, 9.82] on the leaked arm, a distortion D = +9.85 [8.28, 11.43], 14/14, that met the supported-reversal rule; the second training-seed replicate gave −1.69 → +8.21 and D = +9.89 [7.76, 12.03], 14/14, also a supported reversal (Table 5a; Figure 3b). Selecting on the leaked arm would have chosen ShallowConvNet, which was 1.97 BA points worse than EEGNet on the placebo arm (second replicate 1.69). The apparent choice gap was positive in 12 of 14 participants (sign-flip p = 0.003), reflecting the difference between the two selected decoders on the placebo benchmark. Its point estimate lies just below the 2-point relevance threshold, so the pre-specified rule does not classify it as relevant, and its interval [0.82, 3.13] includes values on both sides of 2. ShallowConvNet was included with knowledge of its Lee2019 sensitivity, and the TS+LR and first EEGNet fits are reused from Section 4.2; the result therefore demonstrates that a reversal can occur and is not a prospective prediction.

The controlled doses on Lee2019 also changed the selected architecture at the final epoch. TS+LR led on the placebo arm; from δ = 0.4 the leaked benchmark chose ShallowConvNet instead, a change that met the supported-reversal rule at δ ≥ 0.6 (Table 5b; Figure 3c). The apparent choice gaps were 2.15 (first replicate) and 2.36 (second replicate) BA points. The pre-specified relevance rule is applied to the point estimate, and by that rule both replicates are relevant; a gap of at least 2 BA is nevertheless not established, because the bootstrap intervals, [0.72, 3.81] and [0.72, 4.18], exclude 0 but include values below 2. With early stopping the selected architecture did not change at any dose (Figure 3d). These fits also served the ranking forecast of Section 4.4, so this selection endpoint is not independent of that test.

\begin{table}[!htbp]
{\small\RaggedRight \textbf{Table 5.} Ranking and selection measured on the contaminated benchmarks (BA points).
(a) HS-Stroke natural duplicates: ShallowConvNet − EEGNet gap on each arm, distortion D (Holm over 3 pairs), reversal class and the apparent choice gap of selecting on the leaked arm (participant 95 \% t interval; bootstrap percentile interval).
(b) Lee2019 controlled doses at the final epoch: architecture chosen on the leaked arm and best on the placebo arm, apparent choice gap (participant bootstrap 95 \%) and status of the change.
The apparent choice gap is measured on the same placebo-arm scores that define the clean winner; it is non-negative by construction and is not an independent estimate of a cost on new data.\par}\vspace{3pt}
\noindent{\footnotesize\setlength{\tabcolsep}{3pt}%
\begin{tabular}{@{}>{\RaggedRight\arraybackslash}p{0.1548\linewidth}>{\RaggedRight\arraybackslash}p{0.1400\linewidth}>{\RaggedRight\arraybackslash}p{0.1349\linewidth}>{\RaggedRight\arraybackslash}p{0.1691\linewidth}>{\RaggedRight\arraybackslash}p{0.1298\linewidth}>{\RaggedRight\arraybackslash}p{0.2051\linewidth}@{}}
\toprule
{}(a) HS-Stroke replicate & gap, placebo arm & gap, leaked arm & D, positive/n & reversal class & apparent choice gap [t]; bootstrap \\
\midrule
{}first & −1.97 [−3.13, −0.82] & +7.88 [5.95, 9.82] & +9.85 [8.28, 11.43], 14/14 & supported reversal & 1.97 [0.82, 3.13]; [1.00, 3.00] \\
{}second & −1.69 [−3.06, −0.32] & +8.21 [6.21, 10.20] & +9.89 [7.76, 12.03], 14/14 & supported reversal & 1.69 [0.32, 3.06]; [0.53, 2.89] \\
\bottomrule
\end{tabular}}%
\par\vspace{6pt}
\noindent{\footnotesize\setlength{\tabcolsep}{3pt}%
\begin{tabular}{@{}>{\RaggedRight\arraybackslash}p{0.1784\linewidth}>{\RaggedRight\arraybackslash}p{0.1784\linewidth}>{\RaggedRight\arraybackslash}p{0.1942\linewidth}>{\RaggedRight\arraybackslash}p{0.1980\linewidth}>{\RaggedRight\arraybackslash}p{0.1980\linewidth}@{}}
\toprule
{}(b) Lee2019 dose δ (final epoch) & chosen (leaked) / best (placebo) & apparent choice gap, first replicate & apparent choice gap, second replicate & change of the top-ranked architecture \\
\midrule
{}0.2 & TS+LR / TS+LR & 0.00 [0.00, 1.57] & 0.00 [0.00, 0.73] & no change \\
{}0.4 & ShallowConvNet / TS+LR & 2.15 [0.00, 3.56] & 2.36 [0.00, 3.69] & descriptive change \\
{}0.6 & ShallowConvNet / TS+LR & 2.15 [0.72, 3.81] & 2.36 [0.72, 4.18] & supported change \\
{}1.0 & ShallowConvNet / TS+LR & 2.15 [0.72, 3.81] & 2.36 [0.72, 4.18] & supported change \\
\bottomrule
\end{tabular}}%
\par\vspace{3pt}{\footnotesize \textit{Note.} With early stopping, TS+LR was chosen at every dose in both replicates (no change).
Complete results: Supplementary Tables S24--S27.\par}
\end{table}

\begin{figure}[!tbp]
\centering
\includegraphics{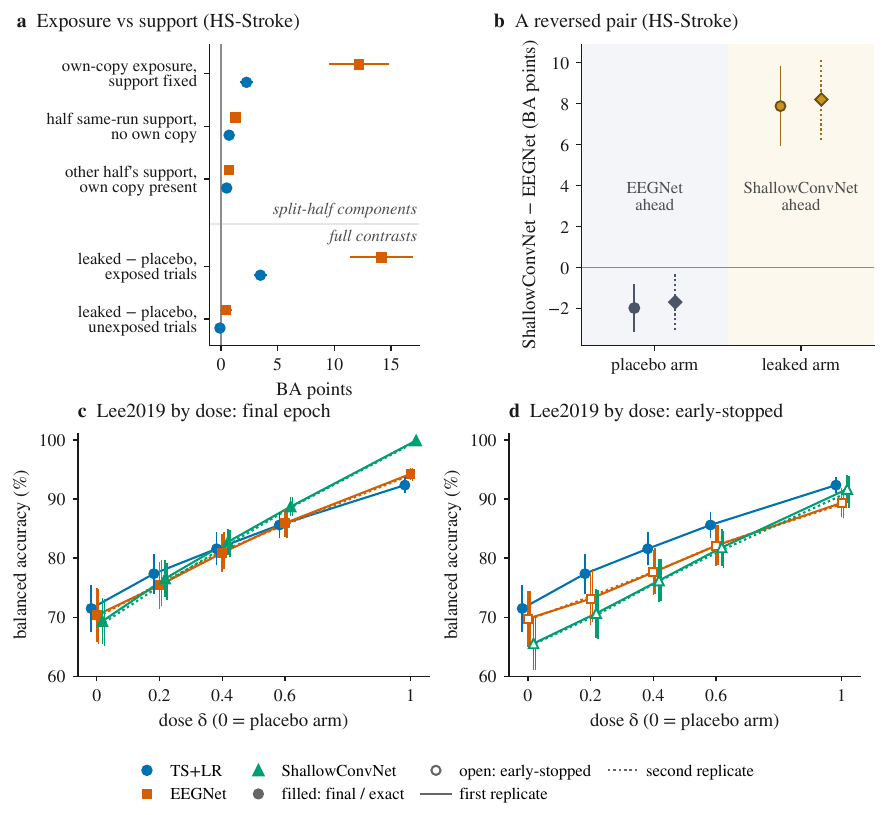}
\par\vspace{4pt}\begin{minipage}{\linewidth}\footnotesize \textbf{Figure 3.} Distortion on contaminated benchmarks.
(a) HS-Stroke, exposed trials: the randomised split-half path terms (own-copy exposure at fixed support; support of half the same-run test copies; the other half's support with the own copy present) and the full leaked − placebo contrasts on exposed and unexposed trials, for EEGNet and TS+LR, with 95 \% t intervals over 14 participants (Table 4).
The three path terms sum to the exposed-trial contrast; the decomposition is identified at half exposure density and along one path.
(b) HS-Stroke: the ShallowConvNet − EEGNet gap on the placebo arm (slate) and on the leaked arm (ochre), first (circle, solid interval) and second (diamond, dotted interval) training-seed replicate, with 95 \% t intervals over 14 participants: a supported reversal in both replicates (Table 5a). (c, d) Lee2019 controlled doses: balanced accuracy of each decoder against dose δ (0 = placebo arm) at the final epoch or exact optimum (c) and early-stopped (d), with 95 \% t intervals over 54 participants for both training-seed replicates (first: markers and solid lines; second: dotted lines, with its intervals offset slightly to the right).
TS+LR is deterministic, so its replicates coincide and it is drawn once, filled, in both panels.
At the final epoch ShallowConvNet overtakes TS+LR from δ = 0.4; early-stopped, TS+LR stays first.
Values: Tables 4 and 5; Supplementary Tables S23--S27.\end{minipage}
\end{figure}

\subsection{Single-copy effects did not reliably forecast benchmark consequences}

Because benchmark inflation was mostly exposure (Section 4.2), single-copy effects measured once might have forecast how a benchmark responds to realistic contamination and to other doses.
Neither pre-specified forecast of this kind met its criteria in full: the sliding-window forecast transferred only partially, and the ranking forecast was not supported (Table 6; Figure 4).

The temporal specificity of a single copy differed between the two decoders tested, TS+LR and EEGNet (Figure 4a; Supplementary Table S28). In the fine-shift experiment (1,080 pairs), TS+LR retained 75 \% of its exact-copy effect at a 250-ms shift and EEGNet only 38 \% (participant-mean retention; EEGNet below one half, Holm p 0.006). At a 1,000-ms shift the effects were +5.59 [4.96, 6.22] and +1.17 [0.74, 1.60] probability points. In the earlier coarse-shift experiments (8,640 and 2,160 pairs; not pooled with the fine-shift experiment), a copy that shared no sample with the scored window (2-s shift) still had a small effect, +1.21 [1.03, 1.39] (TS+LR) and +0.50 [0.33, 0.68] (EEGNet), which we could not distinguish from that of a pre-cue window of the same trial (no equivalence margin was declared).

In Forecast 1, on sliding windows, the shift curve transferred at fixed density for both decoders: it predicted retention better than the overlap fraction (loss difference +0.633 [0.466, 0.799], 44/54 for EEGNet; +0.061 [0.041, 0.081], 45/54 for TS+LR), although EEGNet's accuracy criterion failed at the 250-ms lag. Under realistic sliding-window training, however, the forecast was contradicted for EEGNet: overlapping windows realised much more of the exact-copy effect than its steep shift curve implied (observed q 0.306, 0.547 and 0.733 at strides of 1,000, 500 and 250 ms, against forecasts of 0.124, 0.338 and 0.552), an under-prediction of 0.18--0.21, and the plain fraction of overlapping samples predicted better (loss difference −0.104 [−0.132, −0.076], 7/54; Figure 4b). For TS+LR the realistic forecast was accurate, in a comparison declared non-discriminating in advance. The pre-specified overall classification was therefore \textit{partial transfer}: the fixed-density agreement is one component of a forecast that was contradicted for EEGNet under realistic training, and it does not on its own make the forecast successful. Nor did the curves rank the decoders by vulnerability: EEGNet, whose single-copy effect decayed faster, was inflated more than TS+LR by realistic windows (+12.2 vs +8.9 BA points at a 500-ms stride; +14.9 vs +11.0 at 250 ms).

Forecast 2, the prediction D = δ·dc of ranking distortion, was \textit{not supported}. Only the final-epoch prediction for the primary pair in the first training-seed replicate met all its criteria; the first replicate was therefore classified as partially supported and the second as not supported, and the rule fixed in advance assigns the lower of the two. The prediction did not reliably beat the ceiling baseline (Holm p 0.005 in the first replicate and 0.332 in the second, for the primary final-epoch pair), and the sign change of the early-stopped ShallowConvNet − EEGNet gap came at δ = 0.648 and 0.714, outside the predicted interval [0.297, 0.644] (narrowly in the first replicate; Figure 4c). For the pairs involving TS+LR, the EEGNet − TS+LR final-epoch prediction was contradicted in both replicates, and the others were partially supported or not supported (Supplementary Table S31).

The forecast failures can be explained only in part. The decomposition at δ = 0.4 explains the failure of the predictions involving TS+LR (Figure 4d; Supplementary Table S33). The own-copy exposure contrast stayed within 1.28 BA of each decoder's single-copy estimate in all ten decoder, read-out and replicate cells (below it in all eight network cells; no equivalence test was declared). Same-run support, which the single-copy effect leaves out, differed between decoders: it was +3.43 [2.55, 4.31] BA for TS+LR (46/54) but +1.20 to +2.18 for the networks, and every network − TS+LR support difference (−2.23 to −1.25 BA over read-outs and replicates) had an interval excluding zero. For the primary pair, whose two networks received similar support, the ShallowConvNet − EEGNet distortion stayed within 0.90 BA of its prediction at every dose, read-out and replicate (descriptive only), yet the prediction failed its pre-declared criteria: it did not beat the ceiling baseline in the second replicate at the final epoch or in either replicate when early-stopped, and the early-stopped sign change fell outside an interval that had been computed beforehand from an earlier clean-run gap. For Forecast 1, the failure lay in the transfer from one copy to many overlapping windows, which for EEGNet the plain overlap fraction tracked better than the decoder-specific shift curve.

\Needspace{10\baselineskip}

\nolinenumbers
{\footnotesize\setlength{\tabcolsep}{3pt}
\begin{longtable}{@{}>{\RaggedRight\arraybackslash}p{0.1766\linewidth}>{\RaggedRight\arraybackslash}p{0.2089\linewidth}>{\RaggedRight\arraybackslash}p{0.1919\linewidth}>{\RaggedRight\arraybackslash}p{0.2089\linewidth}>{\RaggedRight\arraybackslash}p{0.1607\linewidth}@{}}
\multicolumn{5}{@{}p{\linewidth}@{}}{\small\RaggedRight \textbf{Table 6.} The two pre-specified forecasts from single-copy effects (Lee2019, 54 participants; new endpoints on known participants): criteria, outcomes and classifications under the pre-specified rules. Loss differences are the competitor's squared-error loss minus the forecast's (positive favours the forecast), mean [95 \% t interval], positive/n. q is the share of the exact-copy effect realised in realistic sliding-window training without an exact copy, at strides of 1,000 / 500 / 250 ms.}\\[3pt]
\toprule
{}forecast and track & what was predicted & decisive criterion & outcome & classification \\
\midrule
\endfirsthead
\multicolumn{5}{l}{\footnotesize\itshape (continued)}\\
\toprule
{}forecast and track & what was predicted & decisive criterion & outcome & classification \\
\midrule
\endhead
\bottomrule
\endlastfoot
{}1, fixed density & retention of a copied window's effect at each lag, from the single-copy shift curve & beat the overlap-fraction predictor; accurate within ±0.10 & EEGNet +0.633 [0.466, 0.799], 44/54 (accuracy failed at 250 ms: upper 90 \% bound +0.115); TS+LR +0.061 [0.041, 0.081], 45/54 & transfer supported (EEGNet relative; TS+LR strong) \\
{}1, realistic windows, EEGNet & q from the same curve & beat the overlap-fraction predictor & observed q 0.306 / 0.547 / 0.733 vs forecast 0.124 / 0.338 / 0.552; loss difference −0.104 [−0.132, −0.076], 7/54 & contradicted \\
{}1, realistic windows, TS+LR & q from the same curve & comparison declared non-discriminating in advance & observed q 0.314 / 0.538 / 0.706 vs forecast 0.345 / 0.587 / 0.764; +0.003 [0.002, 0.004], 42/54 & accurate; not discriminating \\
{}1, overall & --- & --- & --- & \textbf{partial transfer} \\
{}2, ShallowConvNet − EEGNet, final epoch (primary) & D = δ·dc, dc = +7.42 & beat no-distortion and ceiling baselines; accurate at every dose & Holm p vs ceiling baseline 0.005 / 0.332 (first / second replicate) & strongly / partially supported \\
{}2, ShallowConvNet − EEGNet, early-stopped (primary) & dc = +7.00; sign change at δ = 0.442 [0.297, 0.644] & observed sign change inside the predicted interval & δ = 0.648 [0.38, 0.85] and 0.714 [0.44, 0.93]; ceiling baseline better in point estimate & partially / not supported \\
{}2, pairs with TS+LR (four pair and read-out combinations) & δ·dc & as above & EEGNet − TS+LR final contradicted in both replicates; others partially or not supported & --- \\
{}2, overall & --- & lower of the two replicates & --- & \textbf{not supported} \\
\end{longtable}}

{\footnotesize \textit{Note.} Full results: Supplementary Tables S29 (sliding windows), S30 (pre-specified slopes), S31 (classification of every pair), S32 (sign-change doses) and S33 (decomposition at δ = 0.4); Supplementary Figure S5 shows both sliding-window tracks.\par}

\begin{figure}[!tbp]
\centering
\includegraphics{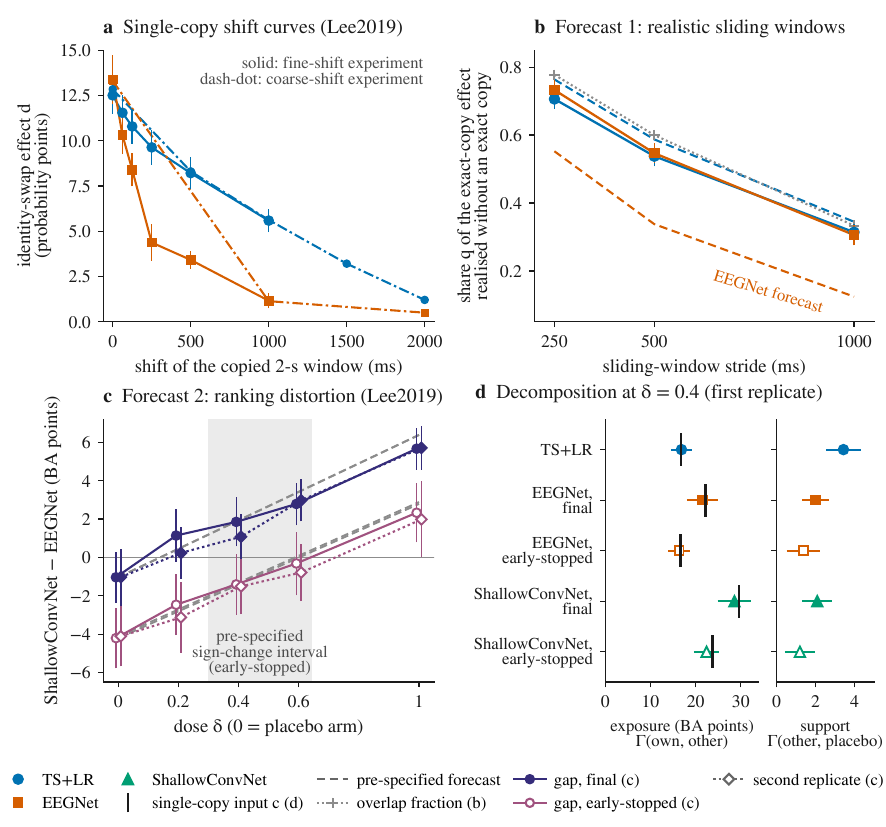}
\par\vspace{4pt}\begin{minipage}{\linewidth}\footnotesize \textbf{Figure 4.} Tests of whether single-copy effects forecast benchmark consequences (Lee2019, 54 participants).
(a) Identity-swap effect d of a copy of the same trial shifted in time (probability points); overlap with the scored 2-s window falls from complete at 0 ms to none at 2,000 ms.
Solid, the fine-shift experiment, with 95 \% t intervals; dash-dot, the earlier coarse-shift experiment, a different pair sample that is not pooled with it (EEGNet was not run at 500 and 1,500 ms there).
These curves are the input of Forecast 1.
(b) Forecast 1, realistic sliding-window training: the share q of the exact-copy effect realised without an exact copy, observed (markers, 95 \% t intervals) and forecast from the shift curve (dashed, decoder colour), with the plain overlap fraction (grey crosses), the competitor that predicted EEGNet better.
(c) Forecast 2: the ShallowConvNet − EEGNet gap against dose δ for both read-outs (indigo filled, final epoch; plum open, early-stopped) and both training-seed replicates (circle and solid line, first; diamond and dotted line, second), with 95 \% t intervals.
Grey dashed: the pre-specified prediction, the distortion δ·dc added to each replicate's observed placebo-arm gap.
Shaded: the pre-specified 95 \% interval for the dose at which the early-stopped gap changes sign; it was computed before the outcome from an earlier clean-run gap, so it need not contain the dashed lines' zero crossing.
(d) Decomposition at δ = 0.4, first replicate (the second is in Supplementary Table S33): own-copy exposure with support fixed ($\Gamma(\mathrm{own},\mathrm{other})$, left; the black tick is the single-copy accuracy effect c used as the prediction's input) and same-run support ($\Gamma(\mathrm{other},\mathrm{placebo})$, right), in BA points with 95 \% t intervals; filled, final epoch or exact; open, early-stopped.
The exposure term stays within 1.28 BA of c (below it for every network), while the support term is largest for TS+LR.
Values: Table 6 and Supplementary Tables S24, S25 and S28--S33.\end{minipage}
\end{figure}

\subsection{On a separate clean run, contamination did not change the final-epoch choice; the early-stopped change had an inconclusive cost}

The held-out-run test (Section 3.7) chose architectures on run 5 of the other participants and scored each choice once on run 6, for the 83 Dreyer2023 participants and three established decoders: the linear TS+LR and the convolutional EEGNet and ShallowConvNet.

The cue window contains the arrow cue, so its decoding concerns the motor-imagery task, not necessarily motor imagery alone; we therefore examined confound controls (Supplementary Table S15; Figure S2b). On the evaluation run, a TS+LR decoder trained on the pre-cue interval reached 51.14 \% BA (95 \% t interval 49.74--52.55 over 83 participants): no above-chance pre-cue decoding was observed with this control, but residual sequence-related confounding cannot be excluded. An EOG-only cue-window decoder reached 59.67, against 63.64 for 20-channel EEG. Ocular channels therefore carry class-predictive information, and a visual or ocular contribution to cue-window decoding is plausible; these data do not establish what fraction of the EEG decoder's performance is ocular.

In the primary analysis (cue window, final epoch), strong contamination did not change the selected architecture. It raised selection-run accuracy by +33.04 (TS+LR), +28.25 (EEGNet) and +26.82 (ShallowConvNet) BA points, to near ceiling (Table 7b; Figure 5a). ShallowConvNet was nevertheless selected on the clean and on the contaminated selection run in all 83 cross-fitted folds, so the held-out-run selection regret was 0.00 BA, 95 \% bootstrap interval [0.00, 0.00] (Table 7a; Figure 5b). The pre-declared sensitivity cohort (n = 70) and each network's 5 training seeds agreed. The interval is a point mass, not a statement of precision: the two policies chose the same architecture in every fold and in all 20,000 resamples, which are drawn from the same 83 participants, so the regret is zero by construction for this set of decoders, read-out and cohort and provides no bound for other settings. The folds, which share almost all selection participants, are not replications.

The margins on the selection run are descriptive. On the clean selection run ShallowConvNet led TS+LR by 8.75 BA. Contamination drove all three decoders close to ceiling; TS+LR's inflation exceeded ShallowConvNet's by 6.22 BA, less than the clean margin, so ShallowConvNet stayed first by 2.52 BA, and it was also the most accurate decoder on the evaluation run. Lower ranks did change: EEGNet and TS+LR exchanged places on the contaminated run. These margins are linked by an accounting identity on the same selection-run scores (Section 5.2), not by independent evidence of a mechanism; near-ceiling accuracy limits further inflation but does not make overtaking impossible.

\begin{table}[!htbp]
{\small\RaggedRight \textbf{Table 7.} The held-out-run selection test (Dreyer2023, 83 participants).
(a) Every selection: architecture chosen on the clean → contaminated selection run, cross-fitted folds whose choice changed, regret on the evaluation run with its participant bootstrap interval that repeats the selection in every resample, and the Holm-adjusted bootstrap tail for the secondary family.
A 0.00 estimate with a wider interval means the choice was identical in the observed data but changed in some resamples.
(b) The primary cell: mean balanced accuracy (\%, SD) on the clean and contaminated selection run and on the clean evaluation run.\par}\vspace{3pt}
\noindent{\footnotesize\setlength{\tabcolsep}{3pt}%
\begin{tabular}{@{}>{\RaggedRight\arraybackslash}p{0.1478\linewidth}>{\RaggedRight\arraybackslash}p{0.1342\linewidth}>{\RaggedRight\arraybackslash}p{0.1529\linewidth}>{\RaggedRight\arraybackslash}p{0.0764\linewidth}>{\RaggedRight\arraybackslash}p{0.1569\linewidth}>{\RaggedRight\arraybackslash}p{0.0916\linewidth}>{\RaggedRight\arraybackslash}p{0.1607\linewidth}@{}}
\toprule
{}(a) window / read-out & status & chosen: clean → contaminated & folds changed & regret, BA [95 \% re-selection bootstrap] & Holm-adjusted tail & outcome \\
\midrule
{}cue / final epoch & primary & ShallowConvNet → ShallowConvNet & 0/83 & 0.00 [0.00, 0.00] & --- & no change \\
{}cue / early-stopped & secondary & ShallowConvNet → TS+LR & 83/83 & 9.01 [0.00, 11.16] & 0.191 & changed selection, regret not established \\
{}cue and feedback, 0--4 s / final epoch & secondary & ShallowConvNet → ShallowConvNet & 0/83 & 0.00 [−2.96, 0.83] & 1.000 & no change \\
{}cue and feedback / early-stopped & reported, not in the Holm family & TS+LR → TS+LR & 0/83 & 0.00 [−1.83, 3.12] & --- & no change \\
\bottomrule
\end{tabular}}%
\par\vspace{6pt}
\noindent{\footnotesize\setlength{\tabcolsep}{3pt}%
\begin{tabular}{@{}>{\RaggedRight\arraybackslash}p{0.2157\linewidth}>{\RaggedRight\arraybackslash}p{0.1770\linewidth}>{\RaggedRight\arraybackslash}p{0.2219\linewidth}>{\RaggedRight\arraybackslash}p{0.1903\linewidth}>{\RaggedRight\arraybackslash}p{0.1421\linewidth}@{}}
\toprule
{}(b) primary cell, decoder & clean selection run & contaminated selection run & inflation (BA points) & evaluation run \\
\midrule
{}TS+LR & 64.43 (9.79) & 97.47 (4.23) & +33.04 & 63.64 (11.52) \\
{}EEGNet & 67.52 (11.89) & 95.77 (2.79) & +28.25 & 70.21 (11.96) \\
{}ShallowConvNet & 73.17 (12.59) & 99.99 (0.05) & +26.82 & 75.75 (12.09) \\
\bottomrule
\end{tabular}}%
\par\vspace{3pt}{\footnotesize \textit{Note.} The third secondary analysis, the in-sample estimator of the primary cell, also showed no change (Holm-adjusted tail 1.000).
Every estimator, seed and cell: Supplementary Tables S34--S38.\par}
\end{table}

In the secondary analysis with early stopping, the selected architecture changed, but the cost of the change was inconclusive. The contaminated run favoured TS+LR in all 83 cross-fitted folds of the seed-averaged analysis, a change with a point regret of 9.01 BA on the evaluation run; analysed seed by seed, the choice changed in 83, 82, 79, 83 and 83 of the 83 folds (Supplementary Table S38; Figure S6). However, on the contaminated run TS+LR led ShallowConvNet by only 0.59 BA, and in 6.0 \% of resamples the change disappeared (probability of any change 0.940). The bootstrap tail probability was 0.064 against the pre-declared 0.05, and its Holm adjustment over the three secondary analyses is 0.191. The regret was therefore not established.

The uncertainty of this policy regret differs from that of a gap between two fixed architectures. The fixed ShallowConvNet − TS+LR gap on the evaluation run, +9.01 [6.35, 11.68], 63/83 (Supplementary Table S37), has the same mean as the policy regret, because the two policies choose exactly these two architectures in every fold. Its interval, however, treats the two architectures as fixed in advance and does not repeat the selection, so it does not establish policy regret: the uncertainty that matters for a selection policy includes the uncertainty of the choice itself. The two cells with the cue-and-feedback window (0--4 s) left the choice unchanged. No analysis established a change of selection with regret in either direction, and the inconclusive early-stopped result is not evidence that this cost is absent.

\begin{figure}[!tbp]
\centering
\includegraphics{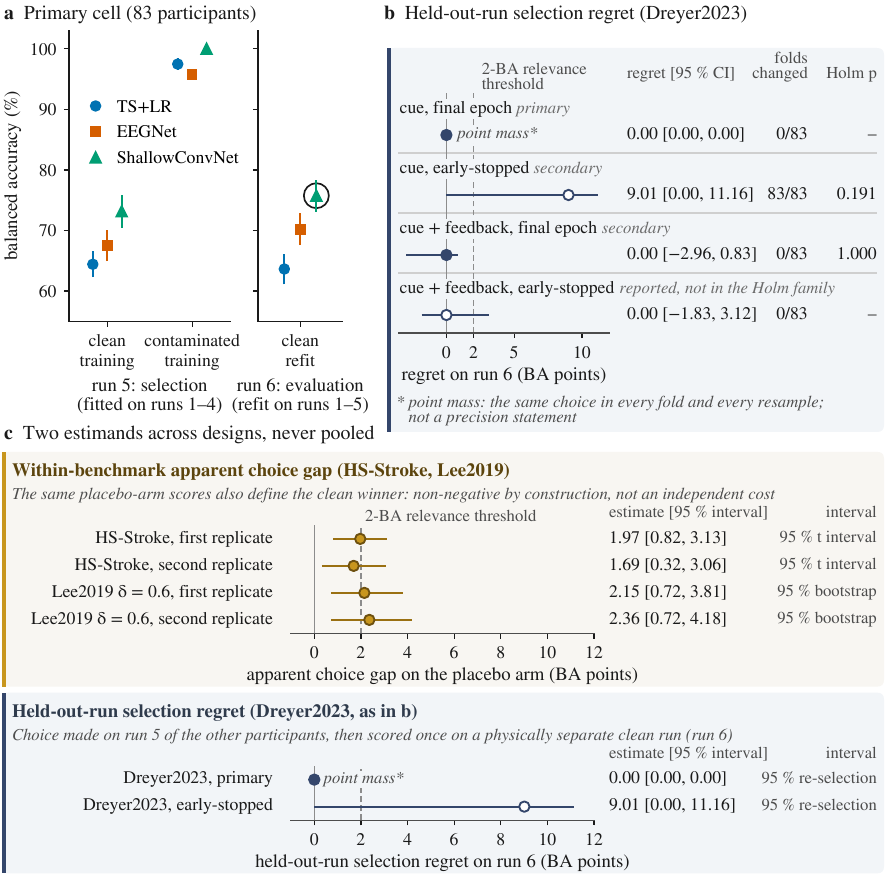}
\par\vspace{4pt}\begin{minipage}{\linewidth}\footnotesize \textbf{Figure 5.} Model selection and regret on a separate clean run.
(a) Dreyer2023 held-out-run test, primary cell (cue window, final epoch), with 95 \% t intervals over 83 participants computed from the standard deviations in Table 7b.
Left: run 5, the selection run, scored after two alternative trainings on runs 1--4 (clean: with placebo copies of training trials; contaminated: with a copy of every run-5 trial).
Right: run 6, the evaluation run, scored after each architecture was refitted on clean runs 1--5.
These are separate fits, so no line joins them.
ShallowConvNet has the highest mean on both run-5 arms and was selected under both policies (ring).
(b) Held-out-run selection regret in every cell, with the participant bootstrap interval that repeats the selection in each resample, the number of the 83 cross-fitted folds (which are not independent) whose choice changed and, for the secondary cells, the Holm-adjusted tail probability.
The primary interval is a point mass (the same choice in every fold and resample), drawn without an interval line; it is not a precision statement.
The regret of the early-stopped change is not established.
(c) Two estimands across designs, in separate facets on one scale and never pooled: above (ochre), the within-benchmark apparent choice gap on the placebo arm, whose scores also define the clean winner, so it is non-negative by construction and not an independent cost (HS-Stroke, 95 \% t interval; Lee2019 at the lowest dose with a supported reversal, participant bootstrap; the Lee2019 point estimates meet the pre-specified 2-BA rule and the HS-Stroke ones do not); below (dark slate, as in b), the held-out-run selection regret on a physically separate clean run (Dreyer2023).
Filled, final epoch; open, early-stopped.
Dashed line: the 2-BA relevance threshold (no test or equivalence is implied).
Values: Tables 5 and 7; Supplementary Tables S26, S27, S34 and S35.\end{minipage}
\end{figure}

\section{Discussion}

\subsection{Consequences of contamination for EEG benchmarking}

Contamination inflated the overall benchmark scores, with direct exposure accounting for most of the exposed-trial inflation in the HS-Stroke decomposition. Such inflation compromises performance estimation on unseen trials, irrespective of whether model selection changes. Unequal inflation reversed a closely matched decoder pair on HS-Stroke and changed the architecture selected on HS-Stroke and Lee2019. The pre-specified forecasts from single-copy effects transferred only partially to sliding-window inflation and were not supported for ranking distortion.

The apparent choice gaps on HS-Stroke and Lee2019 quantify the separation of the selected decoders on the same placebo-arm trials used to define the clean winner. The separate-run evaluation addresses the cost of selection on new data: the final-epoch choice remained unchanged, whereas the early-stopped choice changed with an inconclusive regret. These results motivate assessing performance inflation, decoder rankings and model selection separately, with the cost of selection evaluated on data excluded from fitting and selection and uncertainty estimation that repeats the selection.

\subsection{Why large inflation need not change the selected model}

The held-out-run test copied every selection trial and inflated every decoder by 26.8--33.0 BA points, yet its final-epoch choice did not change. A strict ranking reversal depends on the difference in inflation relative to the original score margin (Section 3.5); the selection rule also accounts for other candidates and ties. Inflation is limited by the remaining accuracy headroom and may differ because of spill-over from other copied trials, own-copy effects and initial error rates.

For one decoder, let $p$, $q$ and $c$ denote the probabilities of correct classification after clean training, after exposure to copies of other scored trials without the trial's own copy, and with its own copy, respectively. For $q$ and $c$, the other copies are held fixed. Let $Z$ indicate whether the trial's own copy is included in training. Using class-balanced expectations, define $P=E[p]$, $Q=E[q]$ and $\delta=E[Z]$. On the 0--1 scale, the contaminated balanced accuracy is

\begin{linenomath*}\[S=P+(Q-P)+E[Z(c-q)].\]\end{linenomath*}

Here, $Q-P$ is spill-over from other copies and $E[Z(c-q)]$ is the own-copy contribution. Under the correction-rate model $c=q+(1-q)r$, the identity becomes

\begin{linenomath*}\[S=P+(Q-P)+E[Z(1-q)r].\]\end{linenomath*}

For $q<1$, $r=(c-q)/(1-q)$ is the net correction per remaining error; at $q=1$, the correction-rate model assumes $c=1$, while the general identity remains valid even when $c<1$. If exposure is independent of $(1-q)r$ under the averaging distribution, the final term factorises as $\delta E[(1-q)r]$ (also exact at full exposure). Without spill-over and with constant $r$, under this factorisation condition, $S=P+\delta(1-P)r$. For two decoders at the same dose with equal mean spill-over and a common constant $r\in[0,1]$, under the same condition, the clean margin is multiplied by $1-\delta r$. Thus, scores can converge without a strict reversal; near a tie, the specified selection rule can determine the choice. Supplementary Section S7 illustrates these consequences through synthetic simulations.

In the primary held-out-run analysis, the gain in mean selection-run BA divided by the remaining clean accuracy headroom was 92.9 \% for TS+LR, 87.0 \% for EEGNet and 99.98 \% for ShallowConvNet (computed from run-5 cohort means before rounding; Table 7b). These descriptive gains combine own-copy and spill-over effects and are not identified own-copy correction rates. TS+LR's larger inflation did not overcome ShallowConvNet's clean lead. Under early stopping, the contaminated selection run favoured TS+LR over ShallowConvNet by only 0.59 BA points; the resulting held-out-run selection regret was statistically inconclusive. The score margins are consistent with the accounting relation but do not establish that the ceiling caused the unchanged choice.

The retrospective synthetic simulations (Supplementary S7) illustrate a further design consideration. At a correction rate of 0.99, copying every scored trial made the contaminated choice depend on the tie rule in up to 26 \% of simulated data sets, and in all of them at complete memorisation; copying half did so in at most 1.3 \% across the evaluated settings. Testing several contamination doses and considering tie sensitivity may therefore help distinguish decoders in near-ceiling selection experiments.

\subsection{Decoder dependence and the limits of single-copy diagnostics}

Three observations help explain why trial-level sensitivity does not reliably predict benchmark-level contamination effects.

First, the identity effect is well characterised at the level of a single trial.
For the linear decoder it is classical self-influence, predicted without refitting by a one-step approximation (and, in an exploratory HS-Stroke analysis, carried by the classifier rather than by the Riemannian reference; Section 4.1).
For the networks, early stopping reduced every probability-point effect and removed none (Table 3b); for EEGNet on matched training sets, it reduced the decision effect, whereas its calibrated effect changed by −0.02 [−0.31, 0.28], a descriptive value because calibration was not identified (Section 4.1).
When many copies were added in the dose experiment, each decoder's exposure contrast stayed within 1.28 BA of its single-copy estimate (Section 4.4), so a single-copy effect tracked the exposure component of benchmark inflation.

Second, a contaminated benchmark adds many copies at once, and the copies of other same-run trials also act as training data.
A single-copy effect contains none of this support, and the support was not equal across decoders.
On Lee2019 at δ = 0.4, where the ranking forecast was tested, the linear decoder's same-run support (+3.43 BA) exceeded every network's (+1.20 to +2.18 BA; Section 4.4).
On HS-Stroke, support was a larger share of the linear decoder's exposed-trial inflation than of EEGNet's (35 \% against 14 \%; Table 4), although in absolute terms it was smaller for the linear decoder.
The two cohorts used different designs and different measures, so these comparisons are descriptive.
The single-copy slope therefore captured exposure but missed a support component that it does not contain and that differed between decoders.

Third, an ordering of decoders by single-copy sensitivity need not be an ordering by vulnerability.
EEGNet's effect decayed much faster than TS+LR's when the copy was misaligned (38 \% against 75 \% retained at 250 ms), which would suggest that EEGNet is less exposed to overlapping windows; yet under realistic sliding-window training the two decoders realised similar shares of their exact-copy effects (q 0.547 and 0.538 at a 500-ms stride), and EEGNet was inflated more (+12.2 against +8.9 BA).
For EEGNet, overlapping windows realised far more of the effect than its single-copy curve implied, so its steep curve did not translate into lower vulnerability.
Conversely, on the matched Lee2019 pairs every network had a larger probability-point effect than TS+LR at the final epoch (Table 3b; on matched training sets, EEGNet's excess was not detected on the calibrated scale, whose calibration was not identified; Section 4.1), yet at δ = 0.4 TS+LR gained the most from same-run support.

Together these observations account for part of why both forecasts failed (for the primary ranking pair, the prediction failed its criteria even though its two networks received similar support; Section 4.4) and why a correction based on single-copy sensitivity would have failed here.
The consequences of contamination for rankings have to be measured in the configuration that is actually benchmarked, with its own training sets, overlap and read-out.

\section{Limitations}

This study focused on within-participant motor-imagery decoding, and its findings may not generalise to cross-participant evaluation protocols or other EEG paradigms. The natural-duplicate cohorts were relatively small (14 and 9 participants), and the HS-Stroke results concern the first public release, from which duplicates have since been removed. The controlled experiments quantify the consequences of contamination rather than its prevalence in EEG datasets. Potential visual and ocular contributions in Shin2022 and Dreyer2023, as well as sequence-related confounding in Dreyer2023, may also have influenced decoding performance.

The decoders were evaluated using published training recipes, and their training bases differed in some experiments. Consequently, the observed differences reflect both architectural and training-related factors. The complete three-term exposure--support decomposition was limited to two decoders on HS-Stroke, at half exposure density and along a single allocation path, restricting the generalisability of the estimated contributions.

The separate-run evaluation was limited to one cohort, one recording session, one contamination level and three decoders. It examined cohort-level rather than personalised model selection and had limited statistical power to detect small selection costs.

The comparison between pretrained and randomly initialised models was limited to one architecture and one dataset. The influence of pretraining on susceptibility to contamination therefore warrants further investigation across EEG foundation models, particularly when potential overlap between pretraining and evaluation datasets is considered.

\section{Conclusion}

This study investigated the consequences of exact test-trial duplication for performance estimation, decoder ranking and model selection in motor-imagery EEG benchmarks. Across four public datasets, controlled comparisons demonstrated that exposure to duplicated test trials can inflate decoding performance and alter comparative conclusions. At the trial level, exposure to a single exact copy increased the participant-averaged probability of the correct class across all evaluated decoders under the final-epoch or deterministic linear read-outs.

The magnitude of performance inflation varied substantially between decoders. In HS-Stroke, natural duplicates increased balanced accuracy by 2.25, 9.40 and 19.25 percentage points for TS+LR, EEGNet and ShallowConvNet, respectively, reversing the ranking of the two convolutional decoders. Contamination also altered model selection in HS-Stroke and Lee2019. The decomposition of performance inflation identified direct exposure as the predominant contributor on exposed HS-Stroke trials for TS+LR and EEGNet, with additional contributions from training support. Single-copy effects partially predicted inflation under overlapping-window conditions but did not reliably predict changes in decoder rankings.

The separate-run evaluation involving 83 participants further demonstrated that substantial performance inflation does not necessarily alter model selection. Although the selected decoder remained unchanged at the final-epoch read-out, selection based on the early-stopped read-out changed, with an estimated performance loss of 9.01 percentage points in balanced accuracy on the uncontaminated evaluation run. The corresponding confidence interval included zero, leaving the performance cost of this selection change uncertain.

These findings highlight the importance of data integrity not only for estimating decoding performance but also for drawing reliable conclusions about the relative merits of competing models. Duplicate-aware data partitioning, direct assessment of decoder rankings and independent evaluation of model selection are therefore essential for reliable EEG benchmarking.

\section{Declarations}

\textbf{Data availability.} The analysed releases are public: HS-Stroke, figshare version 1 \parencite{Luo2026} (CC BY 4.0; the dataset article \parencite{Lu2026} has its own CC BY-NC-ND 4.0 licence); Shin2022 \parencite{Shin2022} (figshare, CC BY 4.0); Lee2019 \parencite{Lee2019} (GigaDB, CC0); Dreyer2023 \parencite{Dreyer2023} (Zenodo 8089820, CC BY 4.0).
No raw EEG, trial identifiers or participant-level outputs are redistributed with this article.

\textbf{Code availability.} The scientific code supporting this study, including data preparation, experimental configurations, decoder training, statistical analyses and simulations, is publicly available at \url{https://github.com/AliAmini93/PMIS-EEG}.

\textbf{Ethics.} This study involved secondary analysis of publicly available, de-identified EEG datasets. No new participant recruitment or data collection was conducted. Ethical approval and informed consent for the original studies are described in the respective dataset publications.

\textbf{Declaration of generative AI use.} Generative AI tools were used to assist with manuscript preparation, scientific code development, data analysis, preparation of analytical reports and computational review. The authors take full responsibility for the manuscript content, code, analyses and data handling.

\textbf{Funding.} This research received no specific funding.

\textbf{Competing interests.} The authors declare no competing interests.

\FloatBarrier
\section*{Supplementary Information}

\addcontentsline{toc}{section}{Supplementary Information}

The Supplementary Information provides additional methodological details, experimental configurations and results supporting the main article. It is organised into eleven sections: S1, datasets, provenance and eligibility; S2, signals, scored windows and data splits; S3, experimental designs and estimands; S4, models, pretraining and adaptation; S5, statistical inference, calibration, controls and protocol deviations; S6, detailed experimental results; S7, the accounting identity and simulation study; S8, baseline dependence of the identity-swap effect; S9, validation of the trial-level measurement; S10, scope of the supplementary analyses; and S11, references.

Its figures show the calibration of the regret rule before any outcome (Figure S1), the placebo swaps and confound controls (Figure S2), every identity-swap estimate (Figure S3), the linear dose response and one-step predictions (Figure S4), both tracks of the sliding-window forecast (Figure S5), seed-level selection changes in the held-out-run test (Figure S6), baseline dependence (Figure S7, exploratory) and the validation of the trial-level measurement (Figure S8).

\FloatBarrier
\nocite{Aggul2026,Altaheri2025,Barachant2012,Barz2020,BCIReport2026,Brookshire2024,Cui2026,DelPup2025,Dreyer2023,Efron1979,Feldman2020,Ilyas2022,Jiang2024,Kilgallen2025,Koh2017,Lawhern2018,Lee2019,Lei2025,Li2021,Lin2026,Lu2026,Luo2026,Magar2022,Nichols2002,Pregibon1981,Rad2020,Rangaiah2026,Roth2026,Schirrmeister2017,Shin2022,Wang2025,Xiao2026,Yang2026,Zare2026,Zhang2023,Guo2017,Schuirmann1987,Berger1982}
\printbibliography[heading=bibintoc,title={References}]
\end{refsection}
\pmisendarticle
\ifdefined\PMISMAINONLY\expandafter\pmisendmainview\fi

\clearpage
\begin{refsection}
\fancyhead[L]{\footnotesize Supplementary Information}
\fancyhead[R]{\footnotesize Preprint}
\pdfbookmark[0]{Supplementary Information}{pmis-supplement}

\begin{center}{\LARGE\bfseries Supplementary Information\par}\vspace{6pt}{\large Exact test-trial copies in motor-imagery EEG benchmarks: controlled effects on scores and decoder rankings, and a separate-run test of model selection\par}\vspace{6pt}{\normalsize Ali Amini, Ali Beikmohammadi, Ali Motie Nasrabadi, Robertas Damaševičius\par}\vspace{4pt}\end{center}

\FloatBarrier
\section*{Guide to the article}

\addcontentsline{toc}{section}{Guide to the article}

Where the supplementary material for each section of the article is found:

\begin{table}[!htbp]
\noindent{\footnotesize\setlength{\tabcolsep}{3pt}%
\begin{tabular}{@{}>{\RaggedRight\arraybackslash}p{0.4687\linewidth}>{\RaggedRight\arraybackslash}p{0.2559\linewidth}>{\RaggedRight\arraybackslash}p{0.1235\linewidth}>{\RaggedRight\arraybackslash}p{0.1122\linewidth}@{}}
\toprule
{}article section & supplementary sections & tables & figures \\
\midrule
{}3.1 Data, exact-identity audit and cohort roles & §S1, §S2 & S1--S4 & --- \\
{}3.2 Decoders, training and read-outs & §S4 & S7--S11 & --- \\
{}3.3--3.7 Designs and estimands & §S3 & S5, S6 & --- \\
{}3.8 Inference, decision rules and pre-specification & §S5 & S12--S16 & S1, S2 \\
{}3.9 and 4.1 Validation of the trial-level measurement & §S9 & S44--S51 & S8 \\
{}4.1 Trial-level effect of one copy & §S6.1 & S17--S21 & S3, S4 \\
{}4.2 Exposure and support & §S6.2 & S22, S23 & --- \\
{}4.3 Reversal and changed choices & §S6.3 & S24--S27 & --- \\
{}4.4 Forecasts from single-copy effects & §S6.4 & S28--S33 & S5 \\
{}4.5 Held-out-run selection test & §S6.5 & S34--S39 & S6 \\
{}5.2 Accounting identity; simulation study & §S7 & S40--S42 & --- \\
{}exploratory: baseline dependence & §S8 & S43 & S7 \\
{}6 Limitations & §S10 & --- & --- \\
\bottomrule
\end{tabular}}%
\end{table}

\FloatBarrier
\section*{Contents}

\addcontentsline{toc}{section}{Contents}

\begin{itemize}
\item \textbf{S1} Datasets, provenance and eligibility
\item \textbf{S2} Signals, scored windows and data splits
\item \textbf{S3} Designs and estimands
\item \textbf{S4} Models, pretraining and adaptation
\item \textbf{S5} Statistical inference, calibration, controls and protocol deviations
\item \textbf{S6} Complete results (positive, negative and inconclusive), in the order of the article's Results
\item \textbf{S7} The accounting identity and a post hoc simulation study of operating characteristics (synthetic data)
\item \textbf{S8} Baseline dependence of the identity-swap effect (exploratory)
\item \textbf{S9} Validation of the trial-level measurement (known truth and matched Lee2019 base)
\item \textbf{S10} Scope of the supplementary analyses
\item \textbf{S11} References
\end{itemize}

\FloatBarrier
\section*{Conventions used throughout}

\addcontentsline{toc}{section}{Conventions used throughout}

\begin{itemize}
\item \textbf{Effect sizes.}
\begin{itemize}
\item The identity-swap effect \textit{d} is in \textbf{probability points}: the change in the predicted probability of the correct class, ×100.
\item Benchmark contrasts, gaps between decoders and selection regret are in \textbf{balanced-accuracy (BA) points}, the mean per-class recall ×100.
\item The validation (§S9) also reports calibrated probability points, standardised margins in validation-SD units, and decisions as signed BA contrasts (BA points) and disagreement (\% of scored trials).
\end{itemize}
\item \textbf{Uncertainty.}
\begin{itemize}
\item Unless stated otherwise, an estimate is a participant-level mean with a 95 \% t interval, followed by the number of participants with a positive effect (\textit{k}/\textit{n}).
\item Bootstrap intervals are labelled as such.
\end{itemize}
\item \textbf{Tests and multiplicity.}
\begin{itemize}
\item Tests are exact (all 2ⁿ sign patterns) or Monte Carlo sign-flip tests over participants.
\item The low-response gate of the validation (§S9) uses one-sided t bounds against pre-declared margins at $\alpha' = 0.05/3$ (Bonferroni over three pipelines), combined by an intersection--union rule; it is the only analysis with declared equivalence margins.
\item Holm adjustment is applied within the families declared before each experiment (Table S12).
Across experiments, nothing is adjusted.
\end{itemize}
\item \textbf{Read-outs.}
\begin{itemize}
\item \textit{Final epoch} is the network after its fixed training schedule. TS+LR and the CBraMod linear probe have no epochs; each has one \textit{deterministic linear read-out}.
\item \textit{Exact optimum}, for TS+LR, refers only to a damped-Newton fit, never to the HS-Stroke swap effects and benchmark accuracies, which use L-BFGS (§S4.1).
\textit{Exact refit} means a full refit, as opposed to a one-step approximation; it does not by itself imply an exact optimum.
\item \textit{Early-stopped} is the epoch of minimum validation loss within the same training run.
It is epoch selection, not patience-based stopping.
\end{itemize}
\item \textbf{Status of a cell.}
\begin{itemize}
\item \textit{not run (design)}: the analysis was never executed.
\item \textit{not applicable}: the quantity is undefined.
\item \textit{excluded before outcomes}: removed by a rule fixed in advance.
\item \textit{failed validity criterion}: a pre-declared check failed.
\item \textit{inconclusive}: the declared rule did not decide.
\item \textit{valid negative result}: a pre-declared prediction was not supported, or no effect was established.
\item \textit{descriptive}: not inferential.
\item \textit{calibration not identified} (\textsuperscript{\dag}; validation only): more than 5 \% of a cell's pairs had a temperature at a bound; the cell's calibrated values are descriptive.
\item \textit{rejected}, \textit{not evaluable}, \textit{no eligible candidate} (validation gate only): a criterion failed; a criterion could not be evaluated; no candidate met the development eligibility rule.
\end{itemize}
\end{itemize}

Cells marked \textit{not run (design)} contain no result.

\begin{itemize}
\item Experiments are named by cohort and design (Table S1).
Analyses of the same participants are not counted as independent evidence.
\item The within-benchmark quantity (placebo-arm accuracy of the clean winner minus that of the contaminated choice, on the trials that define the clean winner) is called the apparent choice gap, as in the article; it is distinguished from, and never pooled with, the held-out-run selection regret.
\item A reference such as §S6.2 is to this supplement; Section 4.2 is to the article.
\end{itemize}

\Needspace{10\baselineskip}

{\footnotesize\setlength{\tabcolsep}{3pt}
\begin{longtable}{@{}>{\RaggedRight\arraybackslash}p{0.1905\linewidth}>{\RaggedRight\arraybackslash}p{0.1092\linewidth}>{\RaggedRight\arraybackslash}p{0.1769\linewidth}>{\RaggedRight\arraybackslash}p{0.1310\linewidth}>{\RaggedRight\arraybackslash}p{0.2279\linewidth}>{\RaggedRight\arraybackslash}p{0.0983\linewidth}@{}}
\multicolumn{6}{@{}p{\linewidth}@{}}{\small\RaggedRight \textbf{Table S1.} Register of experiments. Every analysis of the same participants is listed; none is counted as an independent replication of another.}\\[3pt]
\toprule
{}experiment & cohort & decoders & size & evidence status & results (section) \\
\midrule
\endfirsthead
\multicolumn{6}{l}{\footnotesize\itshape (continued)}\\
\toprule
{}experiment & cohort & decoders & size & evidence status & results (section) \\
\midrule
\endhead
\bottomrule
\endlastfoot
{}HS-Stroke identity swap (linear) & HS-Stroke & TS+LR & 8,080 pairs & pre-specified; cohort outcomes partly known beforehand (exploratory) & §S6.1 \\
{}HS-Stroke identity swap (EEGNet) & HS-Stroke & EEGNet & 2,714 pairs & pre-specified, first test for this decoder & §S6.1 \\
{}Shin2022 identity swap & Shin2022 & TS+LR, EEGNet & 1,052 pairs & pre-specified, first trial-level test on this release & §S6.1 \\
{}Lee2019 identity swap & Lee2019 & TS+LR; EEGNet & 8,640; 2,160 pairs & pre-specified (first analysis of this cohort) & §S6.1 \\
{}Lee2019 validation-split experiment & Lee2019 & EEGNet, ShallowConvNet & 1,080 pairs & pre-specified; same participants & §S6.1 \\
{}known-truth validation & synthetic & linear learners; TS+LR, EEGNet and ShallowConvNet code paths & 12 synthetic participants (linear cases) & construction and software check, not EEG evidence & §S9 \\
{}matched-base validation & Lee2019 & TS+LR, EEGNet, ShallowConvNet & 1,080 pairs; 18 development, 36 confirmation participants & pre-specified (locked split; one amendment before confirmation); same participants; network standard fits reproduce the validation-split experiment & §S9 \\
{}Lee2019 transformer and foundation-model experiment & Lee2019 & TCFormer, CBraMod & 216 pairs; 8,640 (probe) & pre-specified; same participants & §S6.1 \\
{}CBraMod validity experiment & Lee2019 & CBraMod (pretrained, random, two inputs) & 216; 8,640 pairs & pre-specified; same participants & §S4.2, §S6.1 \\
{}linear-decoder mechanism analysis & HS-Stroke & TS+LR & 8,080 pairs & exploratory & §S6.1 \\
{}temporal-shift experiments & Lee2019 & TS+LR, EEGNet & 8,640; 2,160; 1,080 pairs & pre-specified; same participants & §S6.4 \\
{}benchmark contrasts, HS-Stroke & HS-Stroke & TS+LR (retrospective), EEGNet & 210 folds & TS+LR retrospective; EEGNet pre-specified & §S6.2 \\
{}split-half decomposition & HS-Stroke & EEGNet, TS+LR & 210 folds & pre-specified for the split arms & §S6.2 \\
{}sliding-window forecast & Lee2019 & EEGNet, TS+LR & 54 participants & pre-specified; new endpoints on known participants & §S6.4 \\
{}controlled-dose comparison & Lee2019 & TS+LR, EEGNet, ShallowConvNet & 216 folds & pre-specified; new endpoints on known participants & §S6.3--§S6.4 \\
{}natural-duplicate model comparison & HS-Stroke & TS+LR, EEGNet, ShallowConvNet & 210 folds & pre-specified for ShallowConvNet and the second replicate & §S6.3 \\
{}held-out-run selection test & Dreyer2023 & TS+LR, EEGNet, ShallowConvNet & 83 participants & pre-specified; new cohort & §S6.5 \\
{}baseline-dependence analysis & all & all & 15 sources & exploratory & §S8 \\
\end{longtable}}

\FloatBarrier
\Needspace{12\baselineskip}
\section*{S1 Datasets, provenance and eligibility}

\addcontentsline{toc}{section}{S1 Datasets, provenance and eligibility}

\Needspace{6\baselineskip}

\subsection*{S1.1 Cohorts}

\needspace{4\baselineskip}The data sources and ethical basis of the analysis are as follows:\nopagebreak[4]

\begin{itemize}
\item All four cohorts are published, de-identified motor-imagery releases, used under their licences (Table S2).
No new data were recorded.
\item This is a secondary analysis; ethical approval and informed consent for the original studies are described in the respective dataset publications \parencite{Lu2026,Shin2022,Lee2019,Dreyer2023}.
\item Participants are identified only by release codes.
\end{itemize}

\begin{table}[!htbp]
{\small\RaggedRight \textbf{Table S2.} Cohorts, their roles and their independence.\par}\vspace{3pt}
\noindent{\footnotesize\setlength{\tabcolsep}{3pt}%
\begin{tabular}{@{}>{\RaggedRight\arraybackslash}p{0.1255\linewidth}>{\RaggedRight\arraybackslash}p{0.1310\linewidth}>{\RaggedRight\arraybackslash}p{0.1275\linewidth}>{\RaggedRight\arraybackslash}p{0.1178\linewidth}>{\RaggedRight\arraybackslash}p{0.1652\linewidth}>{\RaggedRight\arraybackslash}p{0.1552\linewidth}>{\RaggedRight\arraybackslash}p{0.0983\linewidth}@{}}
\toprule
{}cohort & participants & paradigm & copies & used for & independence & licence \\
\midrule
{}HS-Stroke, figshare version 1 \parencite{Lu2026,Luo2026} & 14 chronic-stroke patients & upper-limb motor imagery; sessions of cumulative run files & natural: cumulative files repeat earlier runs & identity swap; benchmark inflation and its decomposition; natural-duplicate model comparison & cohort analysed first (outcomes partly known before later analyses) & figshare, CC BY 4.0 \\
{}Shin2022 \parencite{Shin2022} & 9 of 10 (one has no byte-identical run pair) & closed-loop motor-imagery cursor control & natural: byte-identical run pairs & identity swap & release analysed earlier at benchmark level & figshare, CC BY 4.0 \\
{}Lee2019 \parencite{Lee2019} & 54 healthy & left/right-hand motor imagery, 4 runs × 100 trials & injected copies only & identity swap; decoder sensitivity; temporal shifts; sliding windows; controlled-dose comparison & the same participants in every Lee2019 analysis (later analyses are new endpoints on known participants) & GigaDB, CC0 \\
{}Dreyer2023 \parencite{Dreyer2023} & 83 of 87 (86 with all six runs; 3 excluded) & left/right-hand motor imagery with feedback, 6 runs & injected copies (selection run only) & held-out-run selection test & new cohort: never analysed before this test & Zenodo 8089820, CC BY 4.0 \\
\bottomrule
\end{tabular}}%
\end{table}

\Needspace{6\baselineskip}

\subsection*{S1.2 Exact duplicates and the definition of exposure}

Two trials are \textit{identical} when the SHA-256 digests of their scored sample blocks are equal.
The scored sample block is the multichannel time window the decoder classifies, after channel selection and before any filtering.
Identical blocks remain detectable if the files containing them are renamed or repackaged, but different scored-window boundaries or non-identical sample values are not detected as exact copies.

A scored test trial is \textit{exposed} when its digest occurs in the training data.

\needspace{4\baselineskip}Two types of exact copies were examined:\nopagebreak[4]

\begin{itemize}
\item In HS-Stroke and Shin2022 the natural copies were created by the releases themselves.
Duplicated runs were reported in both releases by others (Shin2022: \cite{BCIReport2026}; HS-Stroke: credited by its producers to Zhiwei Deng \parencite{Luo2026}), and the duplicate structure was audited before any model was fitted.
The HS-Stroke analyses use the release's first public version (figshare version 1); the producers removed the within-session duplicates from version 2 onwards (July 2026), so the natural-duplicate results describe version 1 only.
\item In Lee2019 and Dreyer2023 the copies were added by design.
\end{itemize}

\Needspace{6\baselineskip}

\subsection*{S1.3 Dreyer2023: eligibility and data quality, assessed before any model was fitted}

The release's own GDF files were used.
Each was downloaded as a single archive member and verified by checksum.
A converted mirror of the release was rejected because it failed a reader-equivalence criterion fixed in advance: it was a lossy conversion, with sample differences of up to 1.07 least-significant bits.
The criterion was not relaxed.

\needspace{4\baselineskip}Two amendments to the data-handling plan were made before any model was fitted:\nopagebreak[4]

\begin{itemize}
\item The study's own reader was corrected for files with extreme calibration headers.
It then matched the reference reader exactly, and the agreement criterion was unchanged.
\item The originally declared screen excluded correctly scaled participants because of slow drifts.
It was replaced by a scaling test, and the original-screen cohort was kept as a pre-declared sensitivity analysis.
\end{itemize}

\begin{table}[!htbp]
{\small\RaggedRight \textbf{Table S3.} Outcome-blind audit of the Dreyer2023 release.\par}\vspace{3pt}
\noindent{\footnotesize\setlength{\tabcolsep}{3pt}%
\begin{tabular}{@{}>{\RaggedRight\arraybackslash}p{0.4934\linewidth}>{\RaggedRight\arraybackslash}p{0.4934\linewidth}@{}}
\toprule
{}check (all file-eligible participants) & result \\
\midrule
{}runs checked & 516 \\
{}agreement of the study's reader with an independent reference reader (MNE) & maximum relative difference 0.0; event tables identical \\
{}minimum spacing between cues & 9.0 s \\
{}whole-file duplicates & 0 \\
{}cross-participant duplicate cue windows & 40: one run of one participant equals a run of another participant sample for sample (file headers differ) \\
{}run geometry & one run truncated (32 cues, no end-of-run event) \\
{}eligible after excluding both duplicate-holders and the truncated participant & 83 of 86 (by acquisition group: A 56, B 21, C 6) \\
{}sensitivity cohort: participants passing the amplitude screen as originally declared & 70 \\
\bottomrule
\end{tabular}}%
\end{table}

The cross-participant duplicate is a single observation within this audit.
We do not know which participant the recording belongs to, and we did not establish whether it has been reported before.
Excluding both participants ensures that the evaluation run of no eligible participant appears in another participant's training data.
No prevalence claim is made.

\FloatBarrier
\Needspace{14\baselineskip}
\section*{S2 Signals, scored windows and data splits}

\addcontentsline{toc}{section}{S2 Signals, scored windows and data splits}

{\footnotesize\setlength{\tabcolsep}{3pt}
\begin{longtable}{@{}>{\RaggedRight\arraybackslash}p{0.1092\linewidth}>{\RaggedRight\arraybackslash}p{0.1721\linewidth}>{\RaggedRight\arraybackslash}p{0.1751\linewidth}>{\RaggedRight\arraybackslash}p{0.1362\linewidth}>{\RaggedRight\arraybackslash}p{0.1721\linewidth}>{\RaggedRight\arraybackslash}p{0.1690\linewidth}@{}}
\multicolumn{6}{@{}p{\linewidth}@{}}{\small\RaggedRight \textbf{Table S4.} Scored windows, preprocessing, channels and splits. All filtering is applied within each trial or window, so no sample outside the scored window enters it except the declared warm-up.}\\[3pt]
\toprule
{}cohort & scored window & preprocessing & channels & split & training base \\
\midrule
\endfirsthead
\multicolumn{6}{l}{\footnotesize\itshape (continued)}\\
\toprule
{}cohort & scored window & preprocessing & channels & split & training base \\
\midrule
\endhead
\bottomrule
\endlastfoot
{}HS-Stroke & 4-s motor-imagery window & linear: 8--30 Hz, shrinkage covariance; networks: 4--40 Hz, 128 Hz, per-trial channel z-score & 11 & 5 folds per participant from the release's run files, under fold seeds 42--46 (identity swap) or 42--44 (benchmarks) & all non-test trials of the participant (one row per distinct trial) \\
{}Shin2022 & first 0.96 s of feedback & linear: 8--30 Hz shrinkage covariance; EEGNet: 4--40 Hz, 250 Hz, per-trial z-score & 16 & within participant: the test trials of one recording against all other distinct recordings & eligible trials of all other distinct recordings \\
{}Lee2019 & 4-s motor-imagery window (identity swap); 2-s windows (temporal shifts, sliding windows) & linear: 8--30 Hz shrinkage covariance; networks: 4--40 Hz trial-local causal filter, 128 Hz, per-trial (or per-window) channel z-score & 20 sensorimotor (FC5--CP6) & leave one run out (4 runs × 100 trials) & the other 300 trials; 240 training + 60 validation trials when an early-stopped read-out is needed \\
{}Dreyer2023 & cue window [0, 1.25) s before feedback (primary); cue and feedback [0, 4) s (secondary); pre-cue [−1.25, 0) s (control) & trial-local causal Butterworth filter with a 3-s warm-up; linear: 8--30 Hz shrinkage covariance; networks: 4--40 Hz, 128 Hz, per-trial z-score; EOG control 1--30 Hz & 20 sensorimotor (FC5--CP6); EOG for the control & runs 1--4 fit, run 5 selects, run 6 evaluates (§S3.5) & selection: the same 128 training trials of runs 1--4 for every decoder, plus 40 added rows (placebo or run-5 copies), with 32 validation trials; final refit: 160 training + 40 validation trials of runs 1--5, the same rows for every decoder (TS+LR ignores the validation trials) \\
\end{longtable}}

Validation sets exist only where an early-stopped read-out is reported.
They are drawn from the training base, are identical in every arm of a task, and never contain a scored test trial or its copy.

In the Dreyer2023 held-out-run test the evaluation run is never used in any fit, any validation set or any selection.
This was verified for every fitting unit.

\FloatBarrier
\Needspace{14\baselineskip}
\section*{S3 Designs and estimands}

\addcontentsline{toc}{section}{S3 Designs and estimands}

\Needspace{6\baselineskip}

\subsection*{S3.1 The fixed-support identity swap}

Two scored test trials \textit{a} and \textit{b} form a pair when they share participant, session, run and class.
Pairs were drawn outcome-blind, from metadata only.

Let \ensuremath{\mathcal{S}} be the clean training base: one row per distinct non-test trial.
The two arms are \ensuremath{\mathcal{S}} + a′ and \ensuremath{\mathcal{S}} + b′, where x′ is a bit-identical copy of x.

The two training sets have the same number of rows and the same number of distinct trials ($|\mathcal{S}|+1$ of each), and matched class and run counts; their only designed difference is which of the two matched trials is duplicated.

Both fits score both trials, and the effect \textit{d} averages the two directions (Table S6).

Paired network fits share initialisation, row order and dropout masks, so the arms differ only in data.

\needspace{4\baselineskip}Two controls were used, with different acceptance standards:\nopagebreak[4]

\begin{itemize}
\item A placebo swap exchanges copies of two matched \textit{non-test} training trials, \textit{c} and \textit{e}, with a random sign, while \textit{a} and \textit{b} are still scored.
It involves no exposure. Its sign is drawn at random before any outcome, so its expected mean is zero by construction for any pipeline, conditional on the fitted predictions; it shows the variability of refitting and cannot show that the estimator is unbiased, which requires known non-zero effects (§S9).
Both trials have the pair's class and, on HS-Stroke and Lee2019, its session. They are not matched on the acquisition run: on HS-Stroke, their copies come from the run file that supplies a′ and b′; on Lee2019, they come from the session's other run. On Shin2022, only the class is matched.
Because \textit{c} and \textit{e} are already in \ensuremath{\mathcal{S}}, each placebo fit has $|\mathcal{S}|$ distinct trials, one fewer than each identity-swap fit, although every fit has $|\mathcal{S}|+1$ rows: support is matched within each swap, not between the two. This trial-level control differs from the benchmark placebo arm (§S3.2).
\item An A/A control repeats a fit with identical inputs and seeds, and the repeated fit must reproduce the predictions bit for bit.
In the identity swaps and the shifted-copy experiments (§S3.3), it was pre-specified only for the trained networks, not for TS+LR or the CBraMod linear probe: one repeated fit per participant and fold (70 on HS-Stroke; 216 for each network and experiment on Lee2019) and, on Shin2022, one per participant for each of the 20 training seeds.
Every repeated fit was bit-identical, which does not guarantee that the other fits are reproducible.
\end{itemize}

\Needspace{6\baselineskip}

\subsection*{S3.2 Benchmark arms and the support confound}

Three training sets were compared for the same test trials:\nopagebreak[4]

\begin{itemize}
\item \textbf{Clean:} the base \ensuremath{\mathcal{S}}, with one row per distinct non-test trial.
\item \textbf{Leaked:} on HS-Stroke, $\mathcal{S}\uplus\mathcal{E}\uplus\mathcal{X}$, which is all of the release's training rows. $\mathcal{E}$ contains the rows that repeat non-test trials already in \ensuremath{\mathcal{S}}, and $\mathcal{X}$ contains the rows that copy scored test trials.
\item \textbf{Placebo:} on HS-Stroke, $\mathcal{S}\uplus\mathcal{E}\uplus\mathcal{Z}$, where each row of $\mathcal{Z}$ replaces one row of $\mathcal{X}$ with a copy of a non-test trial from \ensuremath{\mathcal{S}}.
\end{itemize}

Here $\uplus$ joins multisets and keeps every row (article Section 3.3). The Lee2019 arms (§S3.4) have no rows corresponding to $\mathcal{E}$.

On HS-Stroke, the leaked, placebo and both half arms contain the same rows $\mathcal{E}$, and the clean arm does not.
The leaked − placebo contrast therefore compares $\mathcal{X}$ with $\mathcal{Z}$, whereas a comparison with the clean arm also includes the effect of $\mathcal{E}$ and does not isolate $\mathcal{X}$.

In the HS-Stroke benchmark, for each row of $\mathcal{X}$, a replacement is drawn with replacement from the distinct trials in \ensuremath{\mathcal{S}}, at the first of three levels that has a candidate: session, acquisition run and class; session and class; participant and class. Class is always matched. (The identity-swap placebo has its own rule, §S3.1.)
In the run-file split, the first level never has a candidate: the first appearances of all trials from a scored trial's acquisition run are in one run file, which is in the test fold. Every replacement row was matched on session and class, and none used the third level: 27,780, 27,320 and 27,260 rows for fold seeds 42, 43 and 44 (the 210 folds of the main analyses), and 29,580 and 27,660 rows for fold seeds 45 and 46, which Table S22, row 1, also uses.
In the session split (Table S22, row 2; the same five fold seeds), every replacement row was matched at the first level, that is, also on the acquisition run.

Leaked and placebo have the same number of rows, but the leaked set holds the exposed test trials as extra distinct trials (median 220 on HS-Stroke).
The leaked − placebo difference therefore removes the effect of extra rows, but it combines exposure with the support added by these extra distinct trials.

A learning-curve bound on the support component (clean minus a base reduced by the same number of trials), computed in the pre-specified HS-Stroke benchmark analysis, was withdrawn, because its premises fail:

\begin{itemize}
\item the reduced base has 17.2 \% fewer rows than the clean base (1,060 vs 1,280), and so fewer optimisation steps;
\item its removed trials never come from a scored run, whereas all extra trials of the leaked set do.
\end{itemize}

\needspace{4\baselineskip}The randomised split-half design was implemented as follows:\nopagebreak[4]

\begin{itemize}
\item The exposed test trials of each fold are split into two halves, stratified by session, run, class and copy multiplicity.
\item Each half arm keeps only its own half's copies of test trials, together with all of $\mathcal{E}$: $\mathcal{M}^{\mathrm{A}}=\mathcal{S}\uplus\mathcal{E}\uplus\mathcal{X}_{\mathrm{A}}\uplus\mathcal{Z}_{\mathrm{B}}$ and $\mathcal{M}^{\mathrm{B}}=\mathcal{S}\uplus\mathcal{E}\uplus\mathcal{Z}_{\mathrm{A}}\uplus\mathcal{X}_{\mathrm{B}}$.
\item A copied trial in its own half arm, compared with itself in the other half arm, measures exposure at an equal number of extra distinct trials.
\item The other-half arm compared with the placebo arm measures the support of half the same-run test copies.
\item In each half arm, the omitted half's test copies are replaced, at their positions, by the placebo arm's session- and class-matched copies of non-test training trials.
The leaked, placebo and both half arms therefore have the same number of rows; the two half arms also have the same number of distinct trials, and the placebo arm has fewer.
\item These contrasts are identified at half exposure density and along one path.
The leaked − placebo contrast on exposed trials is the sum of three path terms (Table S23): own-copy exposure at fixed support, the support of half the same-run test copies, and the further increment from the other half's copies with the trial's own copy present.
The last term is measured with exposure present and may include interactions, so the support shares are allocations along this path, not uniquely identified causal shares.
\item A full-density decomposition in the reverse order would need, for each scored trial, an arm that holds every other test copy but not that trial's own copy.
Such target-specific arms were not fitted in this study, because they would require a separate refit for each scored trial or group of trials; such arms are nonetheless feasible in principle.
\end{itemize}

\Needspace{6\baselineskip}

\subsection*{S3.3 Shifted copies and sliding windows (Lee2019)}

A copy of the same trial's window was shifted in time by 62.5 ms to 2 s, so its sample overlap with the scored window ran from 96.9 \% to 0 \%.
A pre-cue window of the same trial (no task content) served as a further reference.

\needspace{4\baselineskip}The sliding-window test comprised two tracks:\nopagebreak[4]

\begin{itemize}
\item \textbf{Fixed density.} 300 offset-0 base windows plus one window of each exposed anchor trial at a given lag.
\item \textbf{Realistic.} Sliding-window training sets at strides of 1,000, 500 and 250 ms, i.e. 50 \%, 75 \% and 87.5 \% overlap of 2-s windows.
\end{itemize}

The pre-specified prediction was that the single-copy shift curve, mapped through a fixed functional, would predict retention in each track.
Its competitors were the plain overlap fraction, an any-overlap indicator, a count predictor and an exact-copy-only predictor.

\Needspace{6\baselineskip}

\subsection*{S3.4 Controlled doses and the pre-specified ranking prediction (Lee2019)}

A dose δ ∈ \{0.2, 0.4, 0.6, 1.0\} places copies of that fraction of the 100 scored held-out-run trials in training.
The copies are nested and class-stratified.

Every non-clean arm holds 240 base rows plus 100 extra rows (50 per class).
At dose δ, the extra rows are 100δ copies of scored trials plus 100(1 − δ) copies of base trials, so the placebo arm is the δ = 0 point.

The pre-specified prediction was that the distortion of a decoder gap would equal δ times the difference between the two decoders' single-copy accuracy effects, with the effects measured beforehand on the same participants.

The prediction was supported only if it met all of the following:

\begin{itemize}
\item it beat a no-distortion baseline in squared error;
\item it beat a ceiling baseline in squared error (every exposed trial counted as correct, given each participant's observed placebo-arm predictions);
\item it was accurate at every dose;
\item for the primary pair, the observed sign change of the early-stopped gap fell inside its predicted 95 \% interval.
\end{itemize}

Two training-seed replicates were fitted.
The overall classification is the lower of the two replicates' classifications, by a rule fixed in advance.

\Needspace{6\baselineskip}

\subsection*{S3.5 The held-out-run selection test (Dreyer2023)}

Runs 1--4 fit, run 5 selects and run 6 evaluates.
Each architecture is fitted on runs 1--4 and scored on run 5 twice:

\begin{itemize}
\item \textbf{clean:} with a placebo set of class-matched training copies;
\item \textbf{contaminated:} with one exact copy of every run-5 trial, i.e. δ = 1.0, a deliberate stress test;
\item In both arms every decoder is fitted on the same 168 rows (the same 128 training trials of runs 1--4 plus 40 added rows), and the other 32 trials of runs 1--4 form the validation set of the early-stopped read-out; TS+LR, fitted exactly, ignores it.
\end{itemize}

\needspace{4\baselineskip}The selection policies were implemented as follows:\nopagebreak[4]

\begin{itemize}
\item For participant \textit{i}, the architecture is the one with the highest run-5 balanced accuracy averaged over the \textit{other} participants and over training seeds (leave-one-participant-out cross-fitting).
Ties within 0.01 BA between cohort-mean scores are resolved by a fixed, predefined order of the candidate architectures (an implementation error affecting this rule in the in-sample bootstrap is documented in Tables S16 and S36).
\item The chosen architecture is refitted on runs 1--5 (160 training and 40 validation trials, the same rows for every decoder) and scored once on participant \textit{i}'s run 6.
\item This mirrors the use of a benchmark: one architecture is chosen from other participants' results for a new participant.
No participant's own selection-run or evaluation-run data inform the architecture scored on that participant.
\item Personalised selection, in which each participant's own run 5 would choose that participant's architecture, was not pre-specified and was not analysed.
\item An in-sample estimator (selection from all participants) and a two-block estimator are reported as secondary and descriptive.
\end{itemize}

\needspace{4\baselineskip}The decision rule and its calibration were as follows:\nopagebreak[4]

\begin{itemize}
\item Regret is established only if the two policies choose different architectures for at least one participant in the original sample and the 5th percentile of a participant bootstrap that repeats the selection in every resample exceeds zero.
\item The rule was calibrated on synthetic data before any outcome (§S5.3).
\item Early-stopped, cue + feedback and in-sample cells form a Holm family of three.
\end{itemize}

\Needspace{6\baselineskip}

\subsection*{S3.6 Overview of the model-comparison experiments}

There are three model-comparison experiments, one per cohort.
Endpoints within an experiment share fits and are correlated; they are not counted as replications.

\begin{table}[!htbp]
{\small\RaggedRight \textbf{Table S5.} Model-comparison experiments: folds, arms, fits and endpoints (A/A repeat fits excluded).\par}\vspace{3pt}
\noindent{\footnotesize\setlength{\tabcolsep}{3pt}%
\begin{tabular}{@{}>{\RaggedRight\arraybackslash}p{0.1140\linewidth}>{\RaggedRight\arraybackslash}p{0.1310\linewidth}>{\RaggedRight\arraybackslash}p{0.1201\linewidth}>{\RaggedRight\arraybackslash}p{0.1391\linewidth}>{\RaggedRight\arraybackslash}p{0.1638\linewidth}>{\RaggedRight\arraybackslash}p{0.1144\linewidth}>{\RaggedRight\arraybackslash}p{0.1381\linewidth}@{}}
\toprule
{}experiment & participants & folds & arms & model replicates & model fits & endpoints (sharing these fits) \\
\midrule
{}HS-Stroke natural-duplicate comparison & 14 & 210 & 5 (leaked, two split halves, placebo, clean) & 5 (TS+LR; EEGNet and ShallowConvNet, two training seeds each) & 5,250 (2,100 shared with the benchmark analyses of §S6.2) & ranking reversal (primary); apparent choice gap (within-benchmark) \\
{}Lee2019 controlled-dose comparison & 54 & 216 & 7 (clean, placebo, four doses, one control arm) & 5 (TS+LR; EEGNet and ShallowConvNet, two training seeds each) & 7,560 & ranking-distortion prediction (primary); apparent choice gap (within-benchmark) (secondary) \\
{}Dreyer2023 held-out-run selection test & 83 & 83 leave-one-participant-out folds & clean selection fit, contaminated selection fit, clean refit & 3 architectures (5 training seeds per network) & 4,150 fitting units = 6,225 fits & held-out-run selection regret (primary); three secondary cells \\
\bottomrule
\end{tabular}}%
\end{table}

\FloatBarrier
\Needspace{30\baselineskip}

\subsection*{S3.7 Definitions}

\begin{table}[!htbp]
{\small\RaggedRight \textbf{Table S6.} Estimands used in the main text and in this supplement.\par}\vspace{3pt}
\noindent{\footnotesize\setlength{\tabcolsep}{3pt}%
\begin{tabular}{@{}>{\RaggedRight\arraybackslash}p{0.3073\linewidth}>{\RaggedRight\arraybackslash}p{0.4868\linewidth}>{\RaggedRight\arraybackslash}p{0.1794\linewidth}@{}}
\toprule
{}quantity & definition & unit \\
\midrule
{}identity-swap effect \textit{d} & average of (i) p(a \textbar{} \ensuremath{\mathcal{S}} + a′) − p(a \textbar{} \ensuremath{\mathcal{S}} + b′) and (ii) p(b \textbar{} \ensuremath{\mathcal{S}} + b′) − p(b \textbar{} \ensuremath{\mathcal{S}} + a′); p is the predicted probability of the correct class after a full refit & probability points \\
{}BA contrast on paired trials & balanced accuracy of the paired test trials when their own copy is in training minus when the partner's copy is & BA points \\
{}score inflation & BA on the leaked (or contaminated) training set minus BA on the placebo (or clean) set, per decoder & BA points \\
{}gap $G_{j,hg}(\alpha)$ & $\mathrm{BA}_{jh}(\alpha)-\mathrm{BA}_{jg}(\alpha)$, decoders $h$ and $g$ on arm $\alpha$ & BA points \\
{}ranking distortion $D_{j,hg}$ & $G_{j,hg}(\mathrm{leaked})-G_{j,hg}(\mathrm{placebo})$ & BA points \\
{}path contrast $\Gamma_{jh}(\alpha,\alpha')$ & class-balanced mean, over the trials copied in arm A or B, of correctness in $\alpha$ minus $\alpha'$: (own, other), exposure; (other, placebo), support; HS-Stroke only: (leaked, own), increment; (leaked, placebo), total & BA points \\
{}dose δ & fraction of the scored test trials whose exact copy is in training & fraction \\
{}apparent choice gap (within-benchmark) & placebo-arm BA of the clean winner minus placebo-arm BA of the contaminated choice, on the same test trials whose placebo-arm scores define the clean winner (an apparent choice gap; its cohort mean is non-negative by construction) & BA points \\
{}held-out-run model-selection regret & BA on a separate clean run of the architecture chosen on the clean selection run minus that of the architecture chosen on the contaminated selection run & BA points \\
{}clean-run accuracy & BA on the separate clean evaluation run (an outcome, not a further question) & BA \% \\
{}retention ρ & d of a shifted copy divided by d of the exact copy (per participant unless stated) & ratio \\
{}validation readings (§S9) & calibrated d, $d_{\mathrm{cal}}$ (d after an arm-specific temperature fitted on the arm's clean validation trials); standardised margin, $d_{\mathrm{std}}$ (margin contrast, each margin divided by the SD of its arm's validation logits); signed BA contrast = gain − loss (equal to the BA contrast on paired trials above); disagreement = gain + loss; no-exposure reference = the same absolute reading of the placebo swap (an empirical reference, not a lower bound) & probability points; SD units; BA points; \% \\
\bottomrule
\end{tabular}}%
\par\vspace{3pt}{\footnotesize \textit{Note.} Without subscripts, $G$ and $D$ refer to a given pair of decoders and $\Gamma$ to a given decoder.
The exposure and support terms are denoted by $\Gamma(\mathrm{own},\mathrm{other})$ and $\Gamma(\mathrm{other},\mathrm{placebo})$, respectively.\par}
\end{table}

\FloatBarrier
\Needspace{24\baselineskip}
\section*{S4 Models, pretraining and adaptation}

\addcontentsline{toc}{section}{S4 Models, pretraining and adaptation}

\Needspace{6\baselineskip}

\subsection*{S4.1 Decoders and training recipes}

\needspace{4\baselineskip}The decoder recipes and linear solvers were specified as follows:\nopagebreak[4]

\begin{itemize}
\item Standard decoder configurations followed published or official recipes and were fixed in advance. Alternative training configurations were evaluated separately in the validation experiment described in Section S9.
\item TS+LR and the linear probe are deterministic: they use no random initialisation, mini-batches, dropout or training seed.
Deterministic does not mean exact, because each solver stops at a numerical tolerance.
\begin{itemize}
\item On HS-Stroke, the swap effects and benchmark accuracies use scikit-learn 1.6.1 (logistic regression, $C=1$, at most 2,000 iterations) with its default L-BFGS solver and tolerance ($10^{-4}$).
No swap fit reached the iteration limit or gave a convergence warning, but this does not guarantee an exact optimum.
\item On Lee2019, Shin2022 and Dreyer2023, a damped-Newton solver minimises the same objective, with a nominal tolerance of $10^{-10}$ on the largest gradient component and at most 100 iterations. A few fits stopped at this limit, at the floating-point floor.
\item For the CBraMod linear probe, the same solver is applied to the frozen features, standardised on the rows of each arm. A fit that reached the iteration limit was accepted only if its largest gradient component was at most $10^{-6}$.
\item For the HS-Stroke one-step analyses, the base models of the one-step predictions, the fixed-reference refits, the refits with $k\geq2$ copies (Table S21) and the placebo model of §S6.2 also use the damped-Newton solver.
\end{itemize}
\item A separate-code-path re-implementation, with its own reference mean and a damped-Newton solver, reproduced every reported probability-scale number of this swap to within 0.0003 points, and its balanced-accuracy contrast to within 0.07 BA points, although it failed two of its own numerical criteria (§S5.5, Table S16).
The balanced accuracies of the HS-Stroke benchmark were not compared between the two solvers, so no equivalence is claimed for them.
\end{itemize}

\begin{table}[!htbp]
{\small\RaggedRight \textbf{Table S7.} Decoders and recipes.\par}\vspace{3pt}
\noindent{\footnotesize\setlength{\tabcolsep}{3pt}%
\begin{tabular}{@{}>{\RaggedRight\arraybackslash}p{0.1541\linewidth}>{\RaggedRight\arraybackslash}p{0.2272\linewidth}>{\RaggedRight\arraybackslash}p{0.1488\linewidth}>{\RaggedRight\arraybackslash}p{0.1896\linewidth}>{\RaggedRight\arraybackslash}p{0.2272\linewidth}@{}}
\toprule
{}decoder & architecture and adaptation & training & read-outs & seeds \\
\midrule
{}TS+LR & covariance matrices (8--30 Hz, OAS shrinkage), a tangent space at the multiplicity-weighted Karcher mean recomputed for every arm, and ℓ2-penalised logistic regression (C = 1) & deterministic: L-BFGS on HS-Stroke, damped Newton on the other cohorts (tolerances above) & one (no epochs) & none \\
{}EEGNet-8,2 \parencite{Lawhern2018} & temporal kernel 64 at 128 Hz, F1 = 8, D = 2, F2 = 16, dropout 0.25, max-norm constraints & Adam 10⁻³, batch 64, 100 epochs, untuned & final epoch; early-stopped where a validation set exists & shared within pairs: one per pair, 20 on Shin2022; 2 replicates (HS-Stroke model comparison, Lee2019 doses); 5 (held-out-run test) \\
{}ShallowConvNet \parencite{Schirrmeister2017} & temporal convolution 40 × 13, spatial convolution, batch normalisation, squaring, average pooling 37 / 7, log, dropout 0.5 & as EEGNet & as EEGNet & as EEGNet (its only swap is on Lee2019) \\
{}TCFormer \parencite{Altaheri2025} & temporal convolutional transformer, official implementation (training wrapper removed) & official downstream recipe & final; early-stopped & one per pair \\
{}CBraMod \parencite{Wang2025} & criss-cross transformer; released checkpoint (verified digest; all parameters loaded) or random initialisation; fine-tuned, or frozen encoder with a linear probe (ℓ2-penalised logistic regression, C = 1) & official downstream recipe; probe: damped Newton, deterministic & final; early-stopped; probe & one per pair; probe: none \\
\bottomrule
\end{tabular}}%
\par\vspace{3pt}{\footnotesize \textit{Note.} In the identity swaps, the A/A control was pre-specified for the trained networks only, not for TS+LR or the linear probe (§S3.1). The randomly initialised frozen encoder was built once, with a fixed seed.\par}
\end{table}

\Needspace{6\baselineskip}

\subsection*{S4.2 CBraMod: provenance, engagement and the pretraining contrast}

The model code equals the official implementation apart from one import line.
The checkpoint matches the official released digest and loads without missing or unexpected parameters.
Preprocessing, head, optimiser, schedule and pooling follow the official downstream recipe.
CBraMod has no learned channel-identity embedding: its spatial prior is a depthwise convolution over input rows.

Masked-patch reconstruction tested two things:

\begin{itemize}
\item whether the released weights are engaged on our inputs (compared with random initialisations);
\item whether the 20-channel study input is reconstructed as well as the pretraining format (pre-declared tolerance 0.10).
\end{itemize}

\begin{table}[!htbp]
{\small\RaggedRight \textbf{Table S8.} Masked-patch reconstruction error (normalised mean squared error; a zero predictor scores 1).\par}\vspace{3pt}
\noindent{\footnotesize\setlength{\tabcolsep}{3pt}%
\begin{tabular}{@{}>{\RaggedRight\arraybackslash}p{0.4575\linewidth}>{\RaggedRight\arraybackslash}p{0.2382\linewidth}>{\RaggedRight\arraybackslash}p{0.2778\linewidth}@{}}
\toprule
{}input & pretrained checkpoint & random initialisations (3) \\
\midrule
{}pretraining format (19 standard channels, 0.3--75 Hz) & 0.523 & 877--1,389 \\
{}study input (20 sensorimotor channels) & 0.683 & 18,895--29,625 \\
{}study input, channels permuted & 0.679 & 18,997--29,765 \\
\bottomrule
\end{tabular}}%
\end{table}

\needspace{4\baselineskip}The input-format (montage) check failed under its pre-declared tolerance (classification: \textit{degraded}):\nopagebreak[4]

\begin{itemize}
\item The released weights are engaged, but the study input was reconstructed 0.16 worse than the pretraining format, beyond the 0.10 tolerance.
\item The failed check triggered the input-format tests in Table S9.
\item Two qualifications apply to the interpretation:
\begin{itemize}
\item The two inputs differ in channel set \textit{and} in band and signal statistics.
Permuting the channels changed the error by less than 0.01, so the test does not isolate a montage effect.
\item The random initialisations score far worse than a zero predictor, so beating them is a weak test of engagement.
\end{itemize}
\item The check is reported as failed under its pre-declared tolerance.
\end{itemize}

\begin{table}[!htbp]
{\small\RaggedRight \textbf{Table S9.} Pretraining and input-format contrasts for CBraMod (Lee2019, identical 216 pairs for fine-tuning; 8,640 pairs for the probe).\par}\vspace{3pt}
\noindent{\footnotesize\setlength{\tabcolsep}{3pt}%
\begin{tabular}{@{}>{\RaggedRight\arraybackslash}p{0.2410\linewidth}>{\RaggedRight\arraybackslash}p{0.3584\linewidth}>{\RaggedRight\arraybackslash}p{0.2611\linewidth}>{\RaggedRight\arraybackslash}p{0.0998\linewidth}@{}}
\toprule
{}family & contrast (54 participants) & estimate [95 \% t interval], positive/n & Holm p \\
\midrule
{}fine-tuning (Holm over 4) & random initialisation, final-epoch d & +34.20 [29.43, 38.98], 54/54 & 4.0 × 10⁻⁶ \\
{} & pretrained − random, final-epoch d & −1.64 [−5.20, 1.93], 20/54 & 0.59 \\
{} & pretrained − random, early-stopped d & −2.35 [−5.94, 1.23], 19/54 & 0.59 \\
{} & pretrained − random, partner-arm probability (decodability) & +2.03 [−1.46, 5.51], 34/54 & 0.59 \\
{}frozen-encoder probe (Holm over 2) & pretrained − random encoder, probe d & +1.81 [1.17, 2.45], 41/54 & 2.0 × 10⁻⁶ \\
{} & pretrained − random encoder, probe partner-arm probability & +3.33 [2.13, 4.54], 44/54 & 2.0 × 10⁻⁶ \\
{}input format (Holm over 3) & pretraining-format input, final-epoch d & +32.41 [27.44, 37.38], 54/54 & 3.0 × 10⁻⁶ \\
{} & pretraining format − study input, final-epoch d & −0.16 [−3.81, 3.49], 26/54 & 0.93 \\
{} & pretraining format − study input, probe d & −0.26 [−0.91, 0.38], 24/54 & 0.84 \\
\bottomrule
\end{tabular}}%
\end{table}

Repeated fits with identical inputs and seeds were bit-identical in both further fine-tuning variants (random initialisation and pretraining-format input; maximum absolute difference 0.0 and 0.0).

The random-initialisation final-epoch placebo was −1.57 [−2.87, −0.26]: small beside that decoder's effect, of opposite sign, and absent at the early-stopped read-out (−0.19 [−1.53, 1.15]).
Its expected value is zero by construction; among the 19 placebo rows of Table S14 an interval of this kind is compatible with chance, but it is not shown to be null and is reported as an exception (§S5.4).

\needspace{4\baselineskip}The pretraining contrasts yielded the following observations:\nopagebreak[4]

\begin{itemize}
\item We detected no difference between pretrained and randomly initialised fine-tuning.
Both point estimates are small reductions (final epoch and early-stopped).
The final-epoch interval excludes only reductions larger than about 5 points against an effect of about 34, and no equivalence margin was declared, so an absence of reduction is not shown.
\item The probe's effect is present with random frozen features, and pretraining increased it: +1.81 [1.17, 2.45], 41/54 (Holm p 2.0 × 10⁻⁶, over the two probe contrasts).
\item The comparison covers one foundation-model architecture on one cohort.
\end{itemize}

\Needspace{6\baselineskip}

\subsection*{S4.3 Models considered but not evaluated}

\begin{table}[!htbp]
{\small\RaggedRight \textbf{Table S10.} Foundation models and architectures considered but not evaluated.
No contamination result is available for these models.\par}\vspace{3pt}
\noindent{\footnotesize\setlength{\tabcolsep}{3pt}%
\begin{tabular}{@{}>{\RaggedRight\arraybackslash}p{0.1694\linewidth}>{\RaggedRight\arraybackslash}p{0.3781\linewidth}>{\RaggedRight\arraybackslash}p{0.4260\linewidth}@{}}
\toprule
{}candidate & decision & reason \\
\midrule
{}REVE & excluded before any fit & its documented pretraining corpus contains Lee2019 (and Dreyer2023), so it has no clean arm on these cohorts \\
{}BIOT & not used & requires a bipolar whole-head montage, not the sensorimotor channels used here; part of its pretraining corpus is not documented as public \\
{}EEGPT & not used & native input is 58 channels, 4 s, 256 Hz; its intended use is a frozen-encoder probe, which does not discriminate (§S6.1) \\
{}LaBraM & assessed as a candidate for the sliding-window test; not evaluated & eligible on licence and pretraining-data grounds (MIT licence; documented pretraining corpus of 2,534.78 h without Lee2019); not evaluated because its native 1-s patches and 0.1--75 Hz preprocessing conflict with the 2-s window-local design of that test, and because the study's procedures at that stage did not permit the execution of third-party model code; no fit was made \\
{}EEG-Conformer, CTNet & not selected & licence terms that would have restricted redistribution of the study's code; one transformer (TCFormer) was judged sufficient \\
\bottomrule
\end{tabular}}%
\end{table}

\needspace{4\baselineskip}A feasibility screen of three released pretrained models was conducted after the held-out-run test and was restricted to the fitting runs:\nopagebreak[4]

\begin{itemize}
\item Three released pretrained models were screened for technical feasibility on the fitting runs (runs 1--4) of all 83 participants of the held-out-run cohort.
The selection and evaluation runs were not read.
\item Each released checkpoint was verified against its published digest and loaded by its official procedure.
A label-free test asked whether the pretraining objective is engaged by the study input.
Fits on runs 1--3, checked on run 4, tested decodability and bit-identical repetition.
\item No copy of any trial was added to training, and no ranking, selection or regret was computed.
The screen was not part of any pre-specified analysis and provides no result about contamination.
\end{itemize}

\begin{table}[!htbp]
{\small\RaggedRight \textbf{Table S11.} Label-free engagement of three released pretrained models on the held-out-run cohort's fitting runs (means over 83 participants).\par}\vspace{3pt}
\noindent{\footnotesize\setlength{\tabcolsep}{3pt}%
\begin{tabular}{@{}>{\RaggedRight\arraybackslash}p{0.1386\linewidth}>{\RaggedRight\arraybackslash}p{0.1682\linewidth}>{\RaggedRight\arraybackslash}p{0.2091\linewidth}>{\RaggedRight\arraybackslash}p{0.2156\linewidth}>{\RaggedRight\arraybackslash}p{0.2156\linewidth}@{}}
\toprule
{}model & input window & test & result & status for a contamination test \\
\midrule
{}ST-EEGFormer (small) \parencite{Yang2026} & 1.25 s (the analysis window) & masked-patch reconstruction error (a zero predictor scores 1) & 0.28 pretrained; 3.00--4.23 for 3 random initialisations & engaged; technically feasible, conditionally (see below) \\
{}LaBraM (base) \parencite{Jiang2024} & 1 s (one patch per channel; 1.25 s is incompatible) & masked-code prediction against the released tokenizer (cross-entropy) & 14.60 nats pretrained; 8.89--9.24 for 3 random initialisations; 9.01 for a uniform guess & inconclusive: the released tokenizer may not be the one that produced the encoder's training targets; not evidence of a defect \\
{}CBraMod \parencite{Wang2025} & 1 s (one patch; 1.25 s is incompatible) & masked-patch reconstruction error & 0.92 pretrained (close to a zero predictor) & engagement on 1-s inputs not established \\
\bottomrule
\end{tabular}}%
\end{table}

\needspace{4\baselineskip}The following constraints apply to the interpretation of the feasibility screen:\nopagebreak[4]

\begin{itemize}
\item \textbf{ST-EEGFormer.}
\begin{itemize}
\item Its released licence covers the source code; terms for redistributing the weights or fine-tuned derivatives are not stated.
\item Its pretraining corpus includes an unreleased in-house data set, so disjointness from this cohort cannot be established.
\item Its randomly initialised version decodes 1--1.25-s inputs only weakly, so a pretrained-versus-random contrast would pair a decoder with a near-chance model.
\end{itemize}
\item LaBraM's pretraining corpus includes unreleased self-collected recordings.
\item CBraMod's corpus (a clinical archive) is documented.
\item None of these models was entered in any contamination, ranking or selection analysis, and the screen supports no statement about how foundation models respond to contamination.
\end{itemize}

\FloatBarrier
\section*{S5 Statistical inference, calibration, controls and protocol deviations}

\addcontentsline{toc}{section}{S5 Statistical inference, calibration, controls and protocol deviations}

\Needspace{6\baselineskip}

\subsection*{S5.1 Inference and multiplicity}

\needspace{4\baselineskip}Statistical analyses used the following unit of analysis, tests and intervals:\nopagebreak[4]

\begin{itemize}
\item The participant was the unit of analysis.
Pair-level or trial-level values are averaged within participant first.
\item Two-sided sign-flip tests were performed over participants, exact when 2ⁿ patterns are few, otherwise Monte Carlo with 10⁶ draws.
\item The reported intervals are t intervals over participants.
\end{itemize}

\needspace{4\baselineskip}Multiplicity was addressed as follows:\nopagebreak[4]

\begin{itemize}
\item Holm adjustment is applied within the families declared before each experiment (Table S12).
\item No correction is made across experiments, so an isolated marginal result should be read accordingly.
\end{itemize}

\needspace{4\baselineskip}The following thresholds were used:\nopagebreak[4]

\begin{itemize}
\item A relevance threshold of 2 BA points was declared for rankings and selection in the model-comparison experiments.
\item No equivalence region was declared for any other analysis except the low-response gate of the validation (§S9), which used pre-declared margins and one-sided bounds; elsewhere a non-significant difference is never read as equivalence.
\end{itemize}

\Needspace{10\baselineskip}

{\footnotesize\setlength{\tabcolsep}{3pt}
\begin{longtable}{@{}>{\RaggedRight\arraybackslash}p{0.2563\linewidth}>{\RaggedRight\arraybackslash}p{0.3393\linewidth}>{\RaggedRight\arraybackslash}p{0.3779\linewidth}@{}}
\multicolumn{3}{@{}p{\linewidth}@{}}{\small\RaggedRight \textbf{Table S12.} Pre-declared test families.}\\[3pt]
\toprule
{}experiment & family (Holm within) & members \\
\midrule
\endfirsthead
\multicolumn{3}{l}{\footnotesize\itshape (continued)}\\
\toprule
{}experiment & family (Holm within) & members \\
\midrule
\endhead
\bottomrule
\endlastfoot
{}identity swap, HS-Stroke linear & secondary family of 5 & BA contrast; same-run vs different-run neighbour; identity vs neighbour; placebo swap; position strata \\
{}identity swap, HS-Stroke EEGNet & secondary family of 5 & BA contrast; neighbour contrasts; placebo swap; EEGNet − linear \\
{}identity swap, Lee2019 linear / EEGNet & secondary families of 5 / 3 & BA contrast; placebo swap; estimator check / EEGNet − linear \\
{}identity swap, Shin2022 & family of 3 & linear d; EEGNet d; EEGNet − linear \\
{}validation-split experiment (Lee2019) & family of 6 & EEGNet and ShallowConvNet d at both read-outs; early-stopped − final for each \\
{}transformer and foundation model (Lee2019) & families of 3 (TCFormer), 3 (CBraMod fine-tuned) and 1 (probe) & d at both read-outs; early-stopped − final \\
{}CBraMod validity & families of 4, 2 and 3 & Table S9 \\
{}temporal shifts (fine) & family of 6 & EEGNet − linear retained fraction at four shifts; EEGNet fraction above / below one half \\
{}split-half decomposition & family of 3 per decoder & exposure at fixed support; half same-run support; their difference \\
{}HS-Stroke model comparison & families of 3 (distortion) and 6 (attribution) & three decoder pairs \\
{}sliding windows & families per track and decoder & pre-specified curve vs each competitor \\
{}controlled doses & families per replicate & prediction vs zero and ceiling baselines for each pair and read-out (Holm over 4 within each pair class) \\
{}held-out-run test & secondary family of 3 & early-stopped cue; cue + feedback final; in-sample cue final \\
{}validation low-response gate (Lee2019) & one gate per pipeline: one-sided $\alpha' = 0.05/3$ per criterion (Bonferroni over three pipelines); intersection--union within a pipeline & calibrated signed d; signed BA contrast; disagreement; calibrated absolute response; clean-BA non-inferiority; calibration identified (§S9.6) \\
\end{longtable}}

\Needspace{6\baselineskip}

\subsection*{S5.2 Decision criteria}

A reversal of a decoder pair is supported when the distortion is significant after Holm adjustment, and the two gaps' 95 \% intervals exclude zero with opposite signs.

A supported change of the selected architecture requires a supported reversal of the pair concerned.

The criteria, margins and decision rule for the low-response gate of the validation are given in §S9.6.

\needspace{4\baselineskip}Predictions were classified as follows:\nopagebreak[4]

\begin{itemize}
\item \textit{Strongly supported:} all criteria met.
\item \textit{Partially supported:} some criteria met.
\item \textit{Not supported:} the prediction failed its criteria.
\item \textit{Contradicted:} a competitor predicted significantly better.
\end{itemize}

\needspace{4\baselineskip}The held-out-run test distinguished three selection outcomes:\nopagebreak[4]

\begin{itemize}
\item no change of the selected architecture;
\item a changed selection without established regret;
\item a changed selection with established positive or negative regret.
\end{itemize}

\Needspace{6\baselineskip}

\subsection*{S5.3 Calibration of the selection-regret rule before any outcome}

\begin{table}[!htbp]
{\small\RaggedRight \textbf{Table S13.} Rejection rates of the rule used (re-selection bootstrap) and of a rejected alternative (leave-one-out sign flip) over synthetic regimes.\par}\vspace{3pt}
\noindent{\footnotesize\setlength{\tabcolsep}{3pt}%
\begin{tabular}{@{}>{\RaggedRight\arraybackslash}p{0.2443\linewidth}>{\RaggedRight\arraybackslash}p{0.2071\linewidth}>{\RaggedRight\arraybackslash}p{0.1774\linewidth}>{\RaggedRight\arraybackslash}p{0.1565\linewidth}>{\RaggedRight\arraybackslash}p{0.1618\linewidth}@{}}
\toprule
{}synthetic regime (2,000 data sets each) & rule used: false or true regret & rule used: reverse regret & rejected rule: regret & rejected rule: reverse \\
\midrule
{}no contamination effect & 0.000 & 0.000 & 0.104 & 0.077 \\
{}near tie, equal clean-run accuracy & 0.012 & 0.000 & 0.048 & 0.099 \\
{}same best model on the clean run & 0.034 & 0.005 & 0.036 & 0.037 \\
{}skewed, heterogeneous clean-run gap & 0.044 & 0.007 & 0.049 & 0.026 \\
{}partial flips across folds & 0.002 & 0.000 & 0.154 & 0.062 \\
{}adverse choice, regret ≈ 2 BA & 0.500 & 0.000 & 0.693 & 0.006 \\
{}adverse choice, regret ≈ 3 BA & 0.896 & 0.000 & 0.948 & 0.000 \\
{}contamination improves the choice & 0.000 & 0.415 & 0.000 & 0.574 \\
{}equal inflation, no change & 0.000 & 0.000 & 0.019 & 0.006 \\
\bottomrule
\end{tabular}}%
\end{table}

The false-regret rate of the selected rule was at most 0.044 over the null regimes, and its power was 0.50 at a 2-BA regret and 0.90 at 3 BA, given a change of selection.

The alternative rule was not calibrated and was rejected before any outcome.

These error rates hold only within the simulated regimes.

\begin{figure}[!tbp]
\centering
\includegraphics{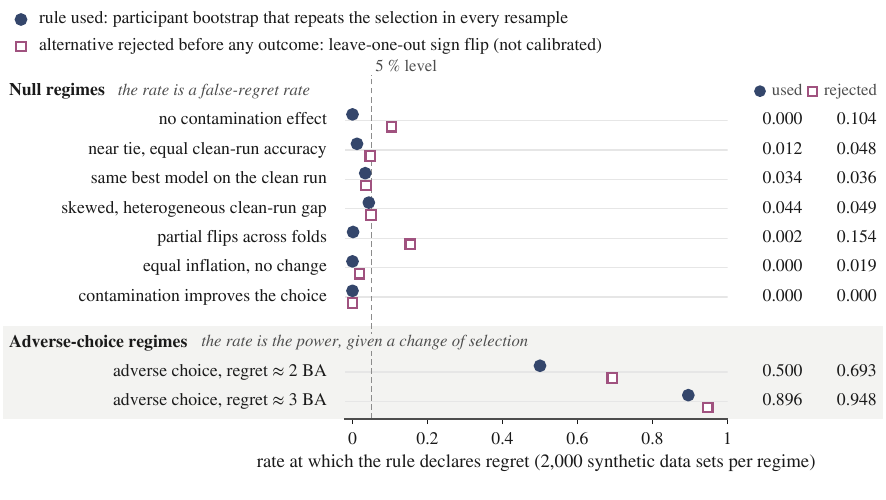}
\par\vspace{4pt}\begin{minipage}{\linewidth}\footnotesize \textbf{Figure S1.} Calibration of the selection-regret rule before any outcome (Table S13).
For each synthetic regime (rows; 2,000 data sets each), the rate at which each rule declares regret: filled dark-slate circles, the rule used (a participant bootstrap that repeats the selection in every resample); open plum squares, an alternative (leave-one-out sign flip) rejected before any outcome.
The two marks of a regime are offset vertically, and the rates are printed at the right as in Table S13.
Dashed line: the 5 \% level.
Under the null regimes the rate is a false-regret rate; under the two adverse-choice regimes it is the power, given a change of selection.\end{minipage}
\end{figure}

\Needspace{6\baselineskip}

\Needspace{14\baselineskip}

\subsection*{S5.4 Negative and reproducibility controls}

{\footnotesize\setlength{\tabcolsep}{3pt}
\begin{longtable}{@{}>{\RaggedRight\arraybackslash}p{0.1285\linewidth}>{\RaggedRight\arraybackslash}p{0.4160\linewidth}>{\RaggedRight\arraybackslash}p{0.4290\linewidth}@{}}
\multicolumn{3}{@{}p{\linewidth}@{}}{\small\RaggedRight \textbf{Table S14.} Placebo swaps: copies of two matched non-test training trials exchanged while the test pair is scored. Because each pair's sign was drawn at random, the expected mean is zero by construction for any pipeline, conditional on the fitted predictions; these rows show refitting variability and cannot show that the estimator is unbiased (§S9). Probability points.}\\[3pt]
\toprule
{}cohort & decoder and read-out & placebo swap, mean [95 \% t interval], positive/n \\
\midrule
\endfirsthead
\multicolumn{3}{l}{\footnotesize\itshape (continued)}\\
\toprule
{}cohort & decoder and read-out & placebo swap, mean [95 \% t interval], positive/n \\
\midrule
\endhead
\bottomrule
\endlastfoot
{}HS-Stroke & TS+LR & 0.00 [−0.01, 0.00], 6/14 \\
{}HS-Stroke & EEGNet & −0.14 [−0.27, 0.00], 4/14 \\
{}Lee2019 & TS+LR & 0.00 [−0.01, 0.01], 29/54 \\
{}Lee2019 & EEGNet (2,160 pairs) & −0.12 [−0.30, 0.06], 22/54 \\
{}Shin2022 & TS+LR & +0.01 [−0.03, 0.05], 6/9 \\
{}Shin2022 & EEGNet & 0.00 [−0.07, 0.08], 7/9 \\
{}Lee2019 & EEGNet, final (1,080 pairs) & +0.06 [−0.13, 0.26], 30/54 \\
{}Lee2019 & EEGNet, early-stopped & +0.08 [−0.14, 0.30], 28/54 \\
{}Lee2019 & ShallowConvNet, final & +0.12 [−0.16, 0.40], 29/54 \\
{}Lee2019 & ShallowConvNet, early-stopped & +0.16 [−0.13, 0.46], 28/54 \\
{}Lee2019 & TCFormer, final & −0.18 [−1.21, 0.86], 30/54 \\
{}Lee2019 & TCFormer, early-stopped & −0.40 [−1.56, 0.75], 24/54 \\
{}Lee2019 & CBraMod pretrained, final & +0.09 [−0.05, 0.23], 30/54 \\
{}Lee2019 & CBraMod pretrained, early-stopped & −0.12 [−0.46, 0.21], 24/54 \\
{}Lee2019 & CBraMod random initialisation, final & −1.57 [−2.87, −0.26], 23/54 \\
{}Lee2019 & CBraMod random initialisation, early-stopped & −0.19 [−1.53, 1.15], 28/54 \\
{}Lee2019 & CBraMod frozen probe (pretrained) & 0.00 [−0.02, 0.01], 26/54 \\
{}Lee2019 & CBraMod frozen random encoder + probe & 0.00 [−0.02, 0.02], 25/54 \\
{}Lee2019 & CBraMod pretraining-format input, frozen probe & 0.00 [−0.02, 0.01], 24/54 \\
\end{longtable}}

\needspace{4\baselineskip}The placebo swaps yielded the following results:\nopagebreak[4]

\begin{itemize}
\item For the linear and convolutional decoders, all placebo estimates are null or small.
The only interval excluding zero is HS-Stroke EEGNet, whose Holm-adjusted p is 0.09.
\item The final-epoch placebo for CBraMod from random initialisation is the one larger exception (§S4.2). Among 19 rows, two intervals excluding zero are compatible with chance, but neither is shown to be null.
\end{itemize}

A/A duplicates were bit-identical (maximum absolute difference 0.0) in every experiment for which this control was pre-specified:

\begin{itemize}
\item 1,944 duplicates in the controlled-dose comparison;
\item 21,580 checks in the held-out-run test.
\end{itemize}

Both totals include recomputed TS+LR fits. In the identity swaps and the shifted-copy experiments, the control covered only the trained networks (§S3.1).

\needspace{4\baselineskip}Further controls on the identity swap yielded the following results:\nopagebreak[4]

\begin{itemize}
\item A same-run neighbour's copy helps only slightly more than a different-run neighbour's copy (HS-Stroke, probability points): TS+LR +0.31 [0.19, 0.43], 14/14 (Holm p 0.0009); EEGNet +0.20 [−0.07, 0.46], 10/14 (Holm p 0.14).
\item Unexposed scored trials move three to six times less than the two targeted trials.
\item The HS-Stroke linear effect is stable across fold seeds (§S6.1).
\end{itemize}

\begin{table}[!htbp]
{\small\RaggedRight \textbf{Table S15.} Confound controls in the held-out-run test: TS+LR balanced accuracy, mean (SD) over the 83 participants.\par}\vspace{3pt}
\noindent{\footnotesize\setlength{\tabcolsep}{3pt}%
\begin{tabular}{@{}>{\RaggedRight\arraybackslash}p{0.3536\linewidth}>{\RaggedRight\arraybackslash}p{0.3271\linewidth}>{\RaggedRight\arraybackslash}p{0.2928\linewidth}@{}}
\toprule
{}control (Dreyer2023) & clean selection run, BA \% mean (SD) & evaluation run, BA \% mean (SD) \\
\midrule
{}pre-cue EEG [−1.25, 0) s (TS+LR) & 48.52 (7.77) & 51.14 (6.45) \\
{}EOG only, cue window (TS+LR) & 58.92 (11.20) & 59.67 (10.81) \\
{}EOG only, cue + feedback window (TS+LR) & 59.01 (12.46) & 60.39 (11.48) \\
\bottomrule
\end{tabular}}%
\end{table}

The pre-cue decoder stayed at chance.
No above-chance pre-cue decoding was observed with this control, but residual sequence-related confounding cannot be excluded: the evaluation run's mean lag-1 same-class fraction was 0.414, from the stimulator's partial shuffle.

Ocular channels carry class-predictive information, so a visual or ocular contribution to cue-window decoding is plausible.
These data do not establish what fraction of the EEG decoder's performance is ocular.

\begin{figure}[!tbp]
\centering
\includegraphics{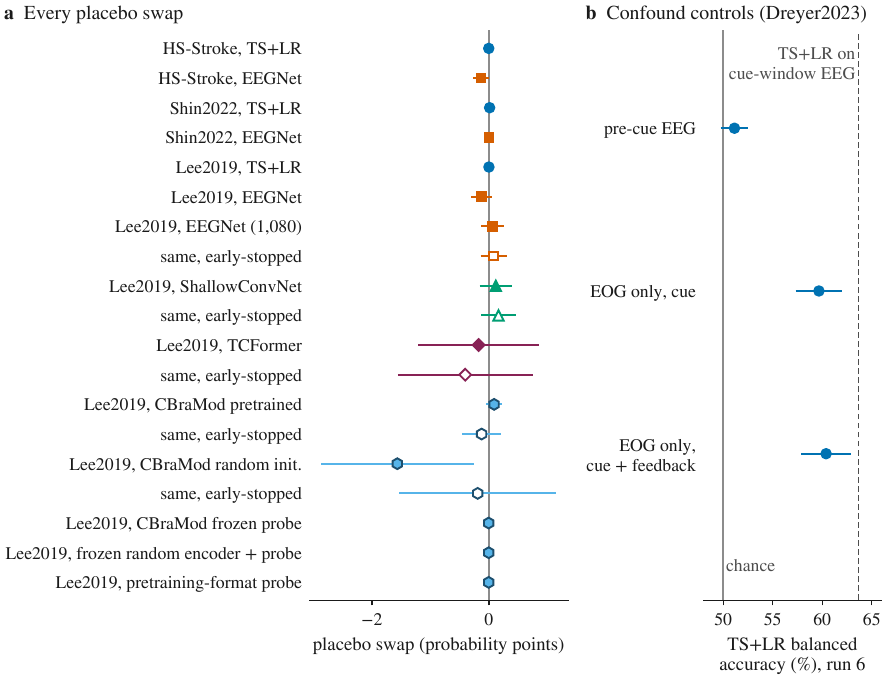}
\par\vspace{4pt}\begin{minipage}{\linewidth}\footnotesize \textbf{Figure S2.} Negative controls.
(a) Every placebo swap, with 95 \% t intervals over participants (Table S14); filled, final-epoch or deterministic linear read-out; open, early-stopped.
(b) Confound controls of the held-out-run test on the evaluation run (Table S15): TS+LR trained on pre-cue EEG or on EOG channels only, with 95 \% t intervals over 83 participants computed from the standard deviations in Table S15.
Solid line, chance; dashed line, TS+LR on cue-window EEG.\end{minipage}
\end{figure}

\Needspace{6\baselineskip}

\Needspace{14\baselineskip}

\subsection*{S5.5 Protocol deviations, failed checks and corrections}

{\footnotesize\setlength{\tabcolsep}{3pt}
\begin{longtable}{@{}>{\RaggedRight\arraybackslash}p{0.2171\linewidth}>{\RaggedRight\arraybackslash}p{0.2537\linewidth}>{\RaggedRight\arraybackslash}p{0.2537\linewidth}>{\RaggedRight\arraybackslash}p{0.2357\linewidth}@{}}
\multicolumn{4}{@{}p{\linewidth}@{}}{\small\RaggedRight \textbf{Table S16.} All protocol deviations, failed checks and corrections that affected data, eligibility, statistics or interpretation. Interrupted and restarted computing jobs, which affected none of these, are not listed.}\\[3pt]
\toprule
{}analysis & deviation or failed check & consequence & status \\
\midrule
\endfirsthead
\multicolumn{4}{l}{\footnotesize\itshape (continued)}\\
\toprule
{}analysis & deviation or failed check & consequence & status \\
\midrule
\endhead
\bottomrule
\endlastfoot
{}separate-code-path re-implementation of the linear decoder & two of its own numerical criteria failed: 1.8 \% of reference means above the 10⁻⁸ gradient bound, and 5 of 88,620 probabilities differing by more than 0.01 & every reported probability-scale number of the HS-Stroke identity swap was nevertheless reproduced to within 0.0003 points (its balanced-accuracy contrast to within 0.07 BA points); the failures are reported & failed validity criterion (verification code), results reproduced \\
{}first separate reference-mean audit & a unit-step iteration diverged for 5,130 of 8,080 pairs (63 \%) & replaced by a line-search version, which confirmed that the reference means used in the analysis had converged & failed validity criterion (superseded) \\
{}Lee2019 linear identity swap & a pre-declared descriptive quantity (the participant-level correlation of d with partner-arm balanced accuracy) was not computed, because of a defect in the analysis code & computed afterwards and confirmed prospectively in the EEGNet experiment & descriptive \\
{}HS-Stroke EEGNet identity swap & placebo −0.14 (unadjusted p 0.046) & Holm-adjusted p 0.09; no asymmetry between the two placebo arms was detected & descriptive \\
{}learning-curve support bound & premises fail (unequal optimisation; non-exchangeable removed trials) & withdrawn; replaced by the split-half design & failed validity criterion (withdrawn) \\
{}sliding-window test & the text of the pre-specified protocol labelled the 500-ms-stride benchmark as 50 \% overlap; it is 75 \% & label corrected; recomputing the outcomes from the saved model outputs changed them by 0.0 BA; no number changed & correction \\
{}sliding-window audit & the separate check, as first implemented, compared window onsets across recordings, and two geometry checks failed & check corrected; it found no window shared within a recording (0 cases); the output of the faulty version is retained & failed validity criterion (verification code) \\
{}CBraMod validity & montage tolerance failed (Table S8) & triggered the input-format tests (Table S9); the check is reported as failed & failed validity criterion \\
{}CBraMod random initialisation & final-epoch placebo interval excludes zero & reported as an exception; absent at the early-stopped read-out & descriptive \\
{}Dreyer2023 reader & the study's own reader lost precision through numerical cancellation on files with extreme calibration headers & calibration recomputed in the numerically stable form used by the file writer, after which the reader matched the reference reader (MNE) exactly; criterion unchanged; decided before any fit & correction (before outcomes) \\
{}Dreyer2023 amplitude screen & the declared screen failed correctly scaled participants because of slow drifts & replaced by a scaling test before any fit; the original-screen cohort kept as a sensitivity analysis & correction (before outcomes) \\
{}Dreyer2023 converted mirror & failed the reader-equivalence criterion & producer files used instead; criterion not relaxed & failed validity criterion (data source rejected) \\
\pagebreak
{}held-out-run in-sample bootstrap (secondary estimator) & identified after all outcomes in a later audit of the analysis code: inside each resample the 0.01-BA tie tolerance was applied to sums over the 83 participants rather than to cohort means (0.01/83 ≈ 0.00012 BA on the mean scale); point estimates and the cross-fitted estimator use means & original values retained in Table S35; a sensitivity analysis under the declared rule (Table S36) changes no outcome class, Holm-adjusted value or conclusion & implementation error (secondary; additive correction) \\*
{}validation of the trial-level measurement (§S9), amendment 1 & the calibration rule (at most 5 \% of pairs at a temperature bound) was computed as one minus a mean, which exceeds 0.05 by rounding at exactly 5 \%; corrected to count/size, the written rule. Found while the development TS+LR diagnostics were being read, before the network development summaries and before any confirmation outcome & it decided one development eligibility (ShallowConvNet, weight decay 1, final epoch: exactly 18 of 360 pairs); that candidate was rejected at confirmation, and the overall status is the same without the amendment; the amendment also labels the descriptive TS+LR C = 100 cell (exactly 54 of 1,080 pairs, all 54 participants) identified & correction (after the linear development diagnostics, before any confirmation outcome) \\
\end{longtable}}

\FloatBarrier
\section*{S6 Complete results, in the order of the article's Results}

\addcontentsline{toc}{section}{S6 Complete results, in the order of the article's Results}

This section reports the complete results, positive, negative and inconclusive.
Within each cohort, analyses share participants (Table S1).

Subsections §S6.1--§S6.5 correspond to Sections 4.1--4.5 of the article: the trial-level effect of one copy; benchmark inflation and its decomposition; ranking and selection on the contaminated benchmarks; the forecasts from single-copy effects; and the held-out-run selection test.

\Needspace{6\baselineskip}

\subsection*{S6.1 Trial-level effect of one exact copy (article Section 4.1)}

\begin{table}[!htbp]
{\small\RaggedRight \textbf{Table S17.} Identity-swap effect \textit{d} (probability points) and the balanced-accuracy contrast on the paired trials (own- minus partner-copy arm, BA points), at the final-epoch or deterministic linear read-out.
Placebo swaps for every row are in Table S14.\par}\vspace{3pt}
\noindent{\footnotesize\setlength{\tabcolsep}{3pt}%
\begin{tabular}{@{}>{\RaggedRight\arraybackslash}p{0.0874\linewidth}>{\RaggedRight\arraybackslash}p{0.1487\linewidth}>{\RaggedRight\arraybackslash}p{0.0546\linewidth}>{\RaggedRight\arraybackslash}p{0.1874\linewidth}>{\RaggedRight\arraybackslash}p{0.2271\linewidth}>{\RaggedRight\arraybackslash}p{0.2286\linewidth}@{}}
\toprule
{}cohort & decoder & pairs & d, mean [95 \% t interval], positive/n & BA contrast [95 \% t interval] & status \\
\midrule
{}HS-Stroke & TS+LR & 8,080 & +1.18 [1.03, 1.32], 14/14 & +3.26 [2.41, 4.10] & exploratory (cohort known) \\
{}HS-Stroke & EEGNet & 2,714 & +6.94 [6.05, 7.83], 14/14 & +12.36 [8.69, 16.02] & pre-specified \\
{}HS-Stroke & EEGNet − TS+LR (same pairs) & 2,714 & +5.76 [4.95, 6.58], 14/14 & --- & pre-specified \\
{}Shin2022 & TS+LR & 1,052 & +14.77 [13.05, 16.49], 9/9 & +26.52 (no interval in the pre-declared analysis) & pre-specified (trial level) \\
{}Shin2022 & EEGNet (20 seeds) & 1,052 & +16.49 [13.00, 19.97], 9/9 & +32.26 (no interval in the pre-declared analysis) & pre-specified (trial level) \\
{}Shin2022 & EEGNet − TS+LR (same pairs) & 1,052 & +1.72 [−1.51, 4.94], 6/9 & --- & pre-specified; the predicted direction was \textbf{not} confirmed \\
{}Lee2019 & TS+LR & 8,640 & +9.16 [8.29, 10.03], 54/54 & +16.79 [14.58, 19.00] & pre-specified \\
{}Lee2019 & EEGNet & 2,160 & +13.29 [11.59, 14.99], 54/54 & +22.20 [18.41, 25.99] & pre-specified \\
{}Lee2019 & EEGNet − TS+LR (same pairs) & 2,160 & +4.12 [3.15, 5.08], 47/54 & --- & pre-specified \\
\bottomrule
\end{tabular}}%
\end{table}

\needspace{4\baselineskip}The identity-swap results showed the following patterns:\nopagebreak[4]

\begin{itemize}
\item At the final-epoch or deterministic linear read-out, one exact copy raised the predicted probability of the trial it copied in every participant of every cohort, for both decoders.
\item The size of the effect depends on decoder, data and the scale on which it is read (§S9).
EEGNet's excess over the linear decoder was found on HS-Stroke and Lee2019 but was not observed on Shin2022, where the linear effect is already large and n = 9.
We therefore make no general claim that deep decoders are more exposed than linear ones.
\item The HS-Stroke linear effect ranged from +1.18 to +1.22 over fold seeds 42--46.
\item The Shin2022 outcome is the instructed cursor target of a closed-loop interface, so visual or ocular contributions cannot be excluded.
\end{itemize}

\Needspace{6\baselineskip}
\subsubsection*{Decoder sensitivity on Lee2019, and the two EEGNet estimates}

\begin{table}[!htbp]
{\small\RaggedRight \textbf{Table S18.} Identity-swap effect \textit{d} on Lee2019 by decoder and read-out (54 participants).
The pair samples differ between experiments, as listed.\par}\vspace{3pt}
\noindent{\footnotesize\setlength{\tabcolsep}{3pt}%
\begin{tabular}{@{}>{\RaggedRight\arraybackslash}p{0.3037\linewidth}>{\RaggedRight\arraybackslash}p{0.2336\linewidth}>{\RaggedRight\arraybackslash}p{0.0546\linewidth}>{\RaggedRight\arraybackslash}p{0.1774\linewidth}>{\RaggedRight\arraybackslash}p{0.1777\linewidth}@{}}
\toprule
{}decoder & experiment & pairs & final epoch / probe & early-stopped \\
\midrule
{}EEGNet & validation-split experiment & 1,080 & +14.04 [12.32, 15.76], 54/54 & +8.65 [7.50, 9.80], 54/54 \\
{}ShallowConvNet & validation-split experiment & 1,080 & +30.84 [26.60, 35.08], 54/54 & +17.59 [15.34, 19.84], 54/54 \\
{}TCFormer (from scratch) & transformer / foundation-model experiment & 216 & +21.35 [17.59, 25.10], 54/54 & +13.15 [10.73, 15.57], 52/54 \\
{}CBraMod, pretrained, fine-tuned (study input) & transformer / foundation-model experiment & 216 & +32.57 [28.05, 37.09], 54/54 & +13.33 [10.48, 16.19], 54/54 \\
{}CBraMod, random initialisation, fine-tuned & CBraMod validity experiment & 216 & +34.20 [29.43, 38.98], 54/54 & +15.69 [12.91, 18.46], 54/54 \\
{}CBraMod, pretrained, pretraining-format input & CBraMod validity experiment & 216 & +32.41 [27.44, 37.38], 54/54 & +12.19 [9.78, 14.60], 53/54 \\
{}frozen pretrained CBraMod encoder + exact linear probe & transformer / foundation-model experiment & 8,640 & +21.12 [20.56, 21.69], 54/54 & not applicable \\
{}frozen random-initialised encoder + probe & CBraMod validity experiment & 8,640 & +19.32 [18.80, 19.83], 54/54 & not applicable \\
{}frozen pretrained encoder, pretraining-format input + probe & CBraMod validity experiment & 8,640 & +20.86 [20.40, 21.32], 54/54 & not applicable \\
\bottomrule
\end{tabular}}%
\end{table}

On the same 216 pairs at the final epoch, the ordering is TS+LR 9.0 < EEGNet 13.1 < TCFormer 21.3 < ShallowConvNet 28.7 < CBraMod 32.6 (pretrained) and 34.2 (random initialisation); random initialisation − ShallowConvNet was +5.53 [−0.37, 11.44], 29/54 (descriptive).
Training bases differ (TS+LR 300 trials per fold; networks 240 + 60 validation), so the ordering is not an effect of architecture alone.
Epoch selection reduces every deep decoder's probability-point effect and removes none; on the matched base of §S9, how much it reduced an effect depended on the scale.

\begin{figure}[!tbp]
\centering
\includegraphics{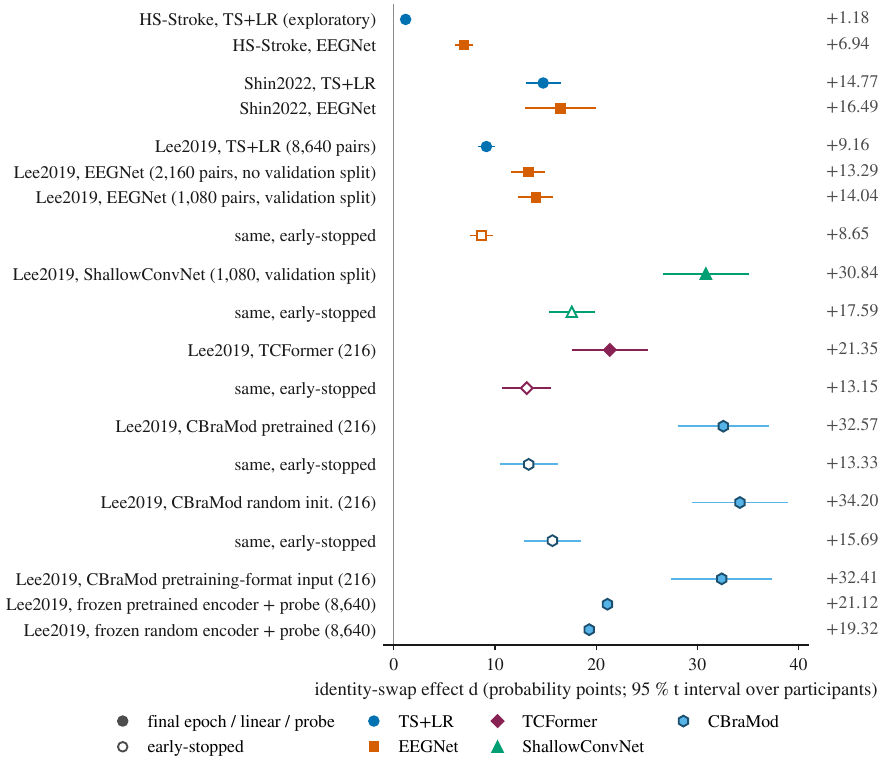}
\par\vspace{4pt}\begin{minipage}{\linewidth}\footnotesize \textbf{Figure S3.} Every identity-swap estimate in this study by cohort, decoder, experiment and read-out (Tables S9, S17 and S18), with 95 \% t intervals over participants; filled, final-epoch or deterministic linear read-out; open, early-stopped.
Pair samples differ between rows, as labelled.
The two Lee2019 EEGNet estimates come from different experiments and are not averaged.\end{minipage}
\end{figure}

The two estimates of the EEGNet effect on Lee2019 are not repeated measurements of one quantity.
They come from different experiments with different training sets and pair samples.
They are reported separately and never averaged.

\begin{table}[!htbp]
{\small\RaggedRight \textbf{Table S19.} Two estimates of the EEGNet effect on Lee2019 from different experiments, and the 216-pair subset of the second: training base, pair sample, read-out and identity-swap effect d (probability points).\par}\vspace{3pt}
\noindent{\footnotesize\setlength{\tabcolsep}{3pt}%
\begin{tabular}{@{}>{\RaggedRight\arraybackslash}p{0.0874\linewidth}>{\RaggedRight\arraybackslash}p{0.2178\linewidth}>{\RaggedRight\arraybackslash}p{0.1605\linewidth}>{\RaggedRight\arraybackslash}p{0.2029\linewidth}>{\RaggedRight\arraybackslash}p{0.1173\linewidth}>{\RaggedRight\arraybackslash}p{0.1479\linewidth}@{}}
\toprule
{}estimate & experiment & training base per fold & pairs & read-out & d [95 \% t interval], positive/n \\
\midrule
{}first & Lee2019 identity swap (EEGNet) & 300 trials, no validation split & 2,160 (random quarter of the identity-swap pairs) & final epoch (epoch 100) & +13.29 [11.59, 14.99], 54/54 \\
{}second & validation-split experiment & 240 training + 60 validation trials & 1,080 (5 of 40 pairs per task) & final epoch (epoch 100) & +14.04 [12.32, 15.76], 54/54 \\
{}subset & the second experiment's fits on 216 of its 1,080 pairs & 240 + 60 & 216 (one pair per participant and run) & final epoch & +13.14 [11.32, 14.95], 54/54 \\
\bottomrule
\end{tabular}}%
\end{table}

The article reports the first estimate in Table 3a, all five decoders on the 216-pair subset in Table 3b, and the second estimate in the note to Table 3, which identifies that experiment as the parent of the 216-pair subset.

\Needspace{6\baselineskip}
\subsubsection*{Mechanism: a one-step approximation for the linear decoder}

\begin{table}[!htbp]
{\small\RaggedRight \textbf{Table S20.} A parameter-free prediction of \textit{d} for the linear decoder: one Newton step from the base model with the copy's own curvature, without any refit.\par}\vspace{3pt}
\noindent{\footnotesize\setlength{\tabcolsep}{3pt}%
\begin{tabular}{@{}>{\RaggedRight\arraybackslash}p{0.1028\linewidth}>{\RaggedRight\arraybackslash}p{0.3981\linewidth}>{\RaggedRight\arraybackslash}p{0.3328\linewidth}>{\RaggedRight\arraybackslash}p{0.1265\linewidth}@{}}
\toprule
{}cohort & status & predicted / full refit (ratio of participant means) & pair-level r \\
\midrule
{}HS-Stroke & exploratory, post hoc comparator & 1.014 & 0.971 \\
{}Lee2019 & pre-specified (criterion: ratio in [0.8, 1.25] and r ≥ 0.9) & 1.057 & 0.977 \\
{}Shin2022 & pre-specified (same criterion) & 1.08 & 0.971 \\
\bottomrule
\end{tabular}}%
\par\vspace{3pt}{\footnotesize \textit{Note.} On Lee2019 and Shin2022, the comparator is a full damped-Newton refit (§S4.1).
For HS-Stroke, the exploratory ratios and correlations were calculated using the original L-BFGS refits reported in Table 3a, without additional model fitting. The initial reference-mean verification failed to converge for 5,130 of 8,080 pairs. A subsequent implementation reproduced the cohort-level results but did not satisfy two numerical verification criteria (§S4.1; Table S16).\par}
\end{table}

\needspace{4\baselineskip}The HS-Stroke analyses examined the following components of the linear effect:\nopagebreak[4]

\begin{itemize}
\item Holding the Riemannian reference fixed at the base value leaves \textit{d} essentially unchanged: ratio 0.9997, pair-level r 0.9996, in the exploratory post hoc comparison against the original L-BFGS refits (Table S20).
Letting only the reference change gives d = 0.00003 points.
The results indicate that the effect in this cohort is predominantly classifier self-influence.
\item The dose response is sub-linear.
\end{itemize}

\begin{table}[!htbp]
{\small\RaggedRight \textbf{Table S21.} Full-refit \textit{d} for k copies of the scored trial (HS-Stroke, TS+LR, 8,080 pairs). The k = 1 reference is the original L-BFGS result; k = 2, 4 and 8 use the stored adaptive-reference, damped-Newton refits (§S4.1). Ratios use the original k = 1 mean.\par}\vspace{3pt}
\noindent{\footnotesize\setlength{\tabcolsep}{3pt}%
\begin{tabular}{@{}>{\RaggedRight\arraybackslash}p{0.1891\linewidth}>{\RaggedRight\arraybackslash}p{0.5015\linewidth}>{\RaggedRight\arraybackslash}p{0.2829\linewidth}@{}}
\toprule
{}copies k & d [95 \% t interval], positive/n & ratio to k = 1 \\
\midrule
{}1 & +1.18 [1.03, 1.32], 14/14 & 1 \\
{}2 & +2.20 [1.94, 2.46], 14/14 & 1.87 \\
{}4 & +3.87 [3.44, 4.31], 14/14 & 3.29 \\
{}8 & +6.25 [5.59, 6.91], 14/14 & 5.31 \\
\bottomrule
\end{tabular}}%
\end{table}

\begin{figure}[!tbp]
\centering
\includegraphics{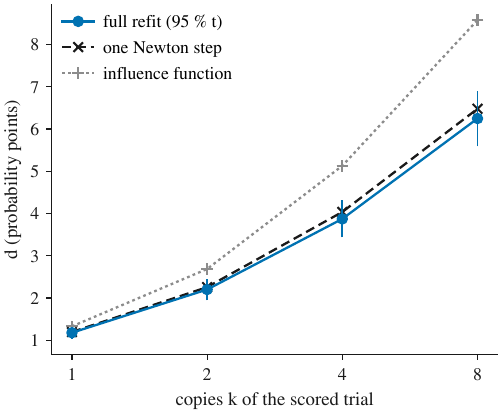}
\par\vspace{4pt}\begin{minipage}{\linewidth}\footnotesize \textbf{Figure S4.} Dose response of the linear decoder on HS-Stroke (Table S21): full refits with k copies of the scored trial, using the original L-BFGS result at k = 1 and the stored adaptive-reference, damped-Newton refits at k = 2, 4 and 8, with 95 \% t intervals over 14 participants. The two parameter-free predictions from the base model are one Newton step and the classical influence function.\end{minipage}
\end{figure}

On a larger multiset base, the one-step prediction was 0.664, against 0.660 from the full L-BFGS refits.

\Needspace{6\baselineskip}

\subsection*{S6.2 Benchmark inflation and its decomposition into exposure and support (article Section 4.2)}

\begin{table}[!htbp]
{\small\RaggedRight \textbf{Table S22.} Leaked − placebo balanced accuracy on HS-Stroke (14 participants; 210 folds in the rows for fold seeds 42--44).\par}\vspace{3pt}
\noindent{\footnotesize\setlength{\tabcolsep}{3pt}%
\begin{tabular}{@{}>{\RaggedRight\arraybackslash}p{0.1930\linewidth}>{\RaggedRight\arraybackslash}p{0.1350\linewidth}>{\RaggedRight\arraybackslash}p{0.2400\linewidth}>{\RaggedRight\arraybackslash}p{0.2377\linewidth}>{\RaggedRight\arraybackslash}p{0.1412\linewidth}@{}}
\toprule
{}split & decoder & status & all scored trials [95 \% t interval], positive/n & exposed / unexposed trials \\
\midrule
{}HS-Stroke, run-file split (fold seeds 42--46) & TS+LR & retrospective (outcome known; earlier analysis, reproduced exactly) & +2.42 (participant mean; no interval in the reproduction) & +3.59 / +0.12 \\
{}HS-Stroke, session split (fold seeds 42--46) & TS+LR & retrospective (outcome known; earlier analysis, reproduced exactly) & +10.54 (participant mean; no interval in the reproduction) & +15.51 / +0.72 \\
{}HS-Stroke, run-file split (seeds 42--44) & TS+LR & retrospective (outcome known) & +2.25 [1.84, 2.67], 14/14 & +3.48 / −0.09 \\
{}HS-Stroke, run-file split (seeds 42--44) & EEGNet & pre-specified & +9.40 [7.63, 11.16], 14/14 & +14.15 / +0.46 \\
{}HS-Stroke, run-file split (seeds 42--44) & ShallowConvNet & pre-declared descriptive (model comparison, first training-seed replicate) & +19.25 [16.19, 22.31], 14/14 & +29.13 / +0.60 \\
\bottomrule
\end{tabular}}%
\end{table}

The first two rows of Table S22 reproduce an earlier analysis of HS-Stroke conducted within the same research project. They are classified as retrospective results and are not considered independent evidence.

The ShallowConvNet row uses the same participants, folds, arms and scored trials as the EEGNet row. It comes from the model comparison (§S6.3), whose protocol lists this contrast as descriptive. It therefore belongs to no test family in Table S12 and has no Holm-adjusted p-value.

The benchmark-level contrasts on Shin2022 belong to a separate, earlier analysis of that release and are not reported here.
Shin2022 enters this study only through the trial-level identity swap (§S6.1).

\begin{table}[!htbp]
{\small\RaggedRight \textbf{Table S23.} Randomised split-half decomposition on exposed trials (HS-Stroke, BA points, 14 participants; Holm over 3 per decoder).
The full leaked − placebo contrast is the sum of three path terms: own-copy exposure, half support, and the other half's support with the own copy present; the exposure − support column is a tested difference, not a fourth term.
Support shares are ratios of cohort means.\par}\vspace{3pt}
\noindent{\scriptsize\setlength{\tabcolsep}{3pt}%
\begin{tabular}{@{}>{\RaggedRight\arraybackslash}p{0.0641\linewidth}>{\RaggedRight\arraybackslash}p{0.1236\linewidth}>{\RaggedRight\arraybackslash}p{0.1431\linewidth}>{\RaggedRight\arraybackslash}p{0.1094\linewidth}>{\RaggedRight\arraybackslash}p{0.1480\linewidth}>{\RaggedRight\arraybackslash}p{0.1209\linewidth}>{\RaggedRight\arraybackslash}p{0.1116\linewidth}>{\RaggedRight\arraybackslash}p{0.0868\linewidth}@{}}
\toprule
{}decoder & own-copy exposure, support fixed & support of half the same-run test copies & exposure − support & other half's support with own copy present & full leaked − placebo (exposed) & support terms along the path & unexposed trials \\
\midrule
{}EEGNet & +12.18 [9.51, 14.85], 14/14 & +1.27 [0.83, 1.70], 14/14 & +10.92 [8.17, 13.67], 14/14 & +0.70 [0.33, 1.08] & +14.15 (path sum +14.15) & 14 \% & +0.46 [−0.07, 0.99] \\
{}TS+LR & +2.25 [1.70, 2.81], 14/14 & +0.72 [0.38, 1.06], 13/14 & +1.53 [0.74, 2.33], 13/14 & +0.50 [0.16, 0.84] & +3.48 (path sum +3.48) & 35 \% & −0.09 [−0.38, 0.19] \\
\bottomrule
\end{tabular}}%
\end{table}

\needspace{4\baselineskip}The decomposition yielded the following observations:\nopagebreak[4]

\begin{itemize}
\item Own-copy exposure is the larger component for both decoders.
\item Support is not negligible for the linear decoder, although on the probability scale it is small (TS+LR, probability points: support +0.10 [−0.01, 0.21], 10/14, against own-copy exposure +1.02 [0.89, 1.15], 14/14), so its BA contribution comes mostly from decisions near the boundary.
\item The support terms along the path, 14 \% (EEGNet) and 35 \% (TS+LR), are (half support + the other half's support with the own copy) / full exposed-trial contrast.
Relative to the half-density contrast alone (own-copy exposure + half support), support is 9 \% and 24 \%.
Neither is a uniquely identified causal share: the last path term is measured with exposure present and may include interactions (§S3.2).
\item The decomposition is identified at half exposure density and along this path.
\item Benchmark inflation is a dilution of an effect on exposed trials: unexposed trials hardly move.
\end{itemize}

In the retrospective benchmark-level analysis of the linear decoder, a joint one-step prediction from the exact placebo model reproduces the probability-scale inflation:

\begin{itemize}
\item run-file split: +0.66 predicted vs +0.73 observed;
\item session split: +5.34 vs +5.09.
\end{itemize}

This is a consistency check, not a confirmation, because the outcomes were known.

\Needspace{6\baselineskip}

\subsection*{S6.3 Ranking and selection measured on the contaminated benchmarks (article Section 4.3)}

\Needspace{6\baselineskip}
\subsubsection*{Absolute balanced accuracy by dose (Lee2019)}

Both training-seed replicates are reported (Tables S24 and S25).

\begin{table}[!htbp]
{\small\RaggedRight \textbf{Table S24.} Absolute balanced accuracy (\%, mean [95 \% t interval] over 54 participants) by arm, first training-seed replicate.
TS+LR is fitted exactly and deterministically, so its values are identical in both replicates.\par}\vspace{3pt}
\noindent{\footnotesize\setlength{\tabcolsep}{3pt}%
\begin{tabular}{@{}>{\RaggedRight\arraybackslash}p{0.1646\linewidth}>{\RaggedRight\arraybackslash}p{0.1260\linewidth}>{\RaggedRight\arraybackslash}p{0.1260\linewidth}>{\RaggedRight\arraybackslash}p{0.1260\linewidth}>{\RaggedRight\arraybackslash}p{0.1260\linewidth}>{\RaggedRight\arraybackslash}p{0.1260\linewidth}>{\RaggedRight\arraybackslash}p{0.1260\linewidth}@{}}
\toprule
{}model, read-out & clean & placebo (δ = 0) & δ = 0.2 & δ = 0.4 & δ = 0.6 & δ = 1.0 \\
\midrule
{}TS+LR (exact) & 71.65 [67.66, 75.64] & 71.46 [67.44, 75.49] & 77.35 [73.98, 80.72] & 81.57 [78.77, 84.38] & 85.60 [83.31, 87.88] & 92.35 [91.02, 93.68] \\
{}EEGNet, final & 70.16 [65.64, 74.68] & 70.35 [65.78, 74.93] & 75.39 [71.40, 79.39] & 80.88 [77.72, 84.03] & 85.93 [83.54, 88.32] & 94.24 [93.16, 95.31] \\
{}EEGNet, early-stopped & 69.07 [64.39, 73.75] & 69.75 [65.01, 74.48] & 73.11 [68.68, 77.54] & 77.60 [73.77, 81.43] & 82.11 [78.66, 85.56] & 89.35 [86.91, 91.79] \\
{}ShallowConvNet, final & 69.46 [65.42, 73.51] & 69.31 [65.42, 73.21] & 76.53 [73.40, 79.67] & 82.73 [80.45, 85.00] & 88.72 [87.15, 90.29] & 99.90 [99.83, 99.98] \\
{}ShallowConvNet, early-stopped & 65.75 [61.29, 70.21] & 65.54 [61.10, 69.97] & 70.64 [66.51, 74.77] & 76.19 [72.56, 79.82] & 81.79 [78.63, 84.95] & 91.68 [89.28, 94.08] \\
\bottomrule
\end{tabular}}%
\end{table}

\begin{table}[!htbp]
{\small\RaggedRight \textbf{Table S25.} Absolute balanced accuracy (\%, mean [95 \% t interval] over 54 participants) by arm, second training-seed replicate.
TS+LR is fitted exactly and deterministically, so its values are identical in both replicates.\par}\vspace{3pt}
\noindent{\footnotesize\setlength{\tabcolsep}{3pt}%
\begin{tabular}{@{}>{\RaggedRight\arraybackslash}p{0.1638\linewidth}>{\RaggedRight\arraybackslash}p{0.1254\linewidth}>{\RaggedRight\arraybackslash}p{0.1254\linewidth}>{\RaggedRight\arraybackslash}p{0.1254\linewidth}>{\RaggedRight\arraybackslash}p{0.1254\linewidth}>{\RaggedRight\arraybackslash}p{0.1254\linewidth}>{\RaggedRight\arraybackslash}p{0.1299\linewidth}@{}}
\toprule
{}model, read-out & clean & placebo (δ = 0) & δ = 0.2 & δ = 0.4 & δ = 0.6 & δ = 1.0 \\
\midrule
{}TS+LR (exact) & 71.65 [67.66, 75.64] & 71.46 [67.44, 75.49] & 77.35 [73.98, 80.72] & 81.57 [78.77, 84.38] & 85.60 [83.31, 87.88] & 92.35 [91.02, 93.68] \\
{}EEGNet, final & 70.15 [65.55, 74.75] & 70.13 [65.52, 74.74] & 75.83 [71.95, 79.72] & 81.32 [78.22, 84.43] & 85.76 [83.36, 88.16] & 94.18 [93.04, 95.32] \\
{}EEGNet, early-stopped & 69.51 [64.80, 74.22] & 69.66 [64.95, 74.36] & 73.62 [69.13, 78.10] & 77.78 [73.87, 81.69] & 82.27 [78.90, 85.64] & 89.23 [86.76, 91.70] \\
{}ShallowConvNet, final & 69.38 [65.40, 73.36] & 69.10 [65.12, 73.09] & 76.06 [72.94, 79.19] & 82.40 [80.10, 84.70] & 88.73 [87.15, 90.31] & 99.88 [99.77, 100.00] \\
{}ShallowConvNet, early-stopped & 65.81 [61.37, 70.25] & 65.55 [61.06, 70.04] & 70.49 [66.37, 74.61] & 76.27 [72.67, 79.87] & 81.48 [78.36, 84.60] & 91.21 [88.54, 93.89] \\
\bottomrule
\end{tabular}}%
\end{table}

\Needspace{6\baselineskip}
\subsubsection*{Reversal, change of the selected architecture and apparent choice gaps}

The within-benchmark apparent choice gap is the placebo-arm accuracy of the clean winner minus that of the contaminated choice, on the same test trials whose placebo-arm scores define the clean winner.
Its cohort mean is therefore non-negative by construction, and neither its t interval nor its bootstrap, which re-selects on the same scores, accounts for choosing and scoring on the same trials: it is an apparent choice gap, not an independent estimate of the cost on new data, and it is never pooled with the held-out-run regret.
Relevance threshold: 2 BA points.

\begin{table}[!htbp]
{\small\RaggedRight \textbf{Table S26.} HS-Stroke natural duplicates: ShallowConvNet − EEGNet gap on the placebo and leaked arms, the distortion D (Holm over 3 pairs), the reversal class, and the apparent choice gap of selecting on the leaked arm (participant 95 \% t interval, as in the main text, and the participant-bootstrap percentile interval).\par}\vspace{3pt}
\noindent{\footnotesize\setlength{\tabcolsep}{3pt}%
\begin{tabular}{@{}>{\RaggedRight\arraybackslash}p{0.0983\linewidth}>{\RaggedRight\arraybackslash}p{0.1156\linewidth}>{\RaggedRight\arraybackslash}p{0.1110\linewidth}>{\RaggedRight\arraybackslash}p{0.1203\linewidth}>{\RaggedRight\arraybackslash}p{0.0983\linewidth}>{\RaggedRight\arraybackslash}p{0.1769\linewidth}>{\RaggedRight\arraybackslash}p{0.2002\linewidth}@{}}
\toprule
{}replicate & gap, placebo arm [95 \% t] & gap, leaked arm [95 \% t] & D [95 \% t], positive/n & reversal class & selected (leaked) vs best (placebo) & apparent choice gap [95 \% t]; bootstrap percentile 95 \% \\
\midrule
{}first & −1.97 [−3.13, −0.82] & +7.88 [5.95, 9.82] & +9.85 [8.28, 11.43], 14/14 & supported reversal & ShallowConvNet (leaked) vs EEGNet (placebo) & 1.97 [0.82, 3.13]; bootstrap [1.00, 3.00] \\
{}second & −1.69 [−3.06, −0.32] & +8.21 [6.21, 10.20] & +9.89 [7.76, 12.03], 14/14 & supported reversal & ShallowConvNet (leaked) vs EEGNet (placebo) & 1.69 [0.32, 3.06]; bootstrap [0.53, 2.89] \\
\bottomrule
\end{tabular}}%
\end{table}

The reversal was supported in both replicates.
The point estimate of the apparent choice gap is just below the 2-point threshold, and its interval does not exclude values above 2.
The decoder set was chosen with knowledge of ShallowConvNet's Lee2019 sensitivity, so the result demonstrates that a reversal can occur; it is not a prospective prediction.

\Needspace{26\baselineskip}

{\footnotesize\setlength{\tabcolsep}{3pt}
\begin{longtable}{@{}>{\RaggedRight\arraybackslash}p{0.0983\linewidth}>{\RaggedRight\arraybackslash}p{0.1249\linewidth}>{\RaggedRight\arraybackslash}p{0.0536\linewidth}>{\RaggedRight\arraybackslash}p{0.2390\linewidth}>{\RaggedRight\arraybackslash}p{0.2598\linewidth}>{\RaggedRight\arraybackslash}p{0.1581\linewidth}@{}}
\multicolumn{6}{@{}p{\linewidth}@{}}{\small\RaggedRight \textbf{Table S27.} Lee2019 controlled doses: the architecture chosen on the leaked arm vs the best on the placebo arm, the apparent choice gap on the placebo arm (bootstrap 95 \%), and the status of the top-1 change, per replicate, read-out and dose.}\\[3pt]
\toprule
{}replicate & read-out & δ & chosen (leaked) / best (placebo) & apparent choice gap [bootstrap 95 \%] & top-1 change \\
\midrule
\endfirsthead
\multicolumn{6}{l}{\footnotesize\itshape (continued)}\\
\toprule
{}replicate & read-out & δ & chosen (leaked) / best (placebo) & apparent choice gap [bootstrap 95 \%] & top-1 change \\
\midrule
\endhead
\bottomrule
\endlastfoot
{}first & final & 0.2 & TS+LR / TS+LR & 0.00 [0.00, 1.57] & no change \\
{}first & final & 0.4 & ShallowConvNet / TS+LR & 2.15 [0.00, 3.56] & descriptive change \\
{}first & final & 0.6 & ShallowConvNet / TS+LR & 2.15 [0.72, 3.81] & supported change \\
{}first & final & 1.0 & ShallowConvNet / TS+LR & 2.15 [0.72, 3.81] & supported change \\
{}first & early-stopped & 0.2 & TS+LR / TS+LR & 0.00 [0.00, 0.20] & no change \\
{}first & early-stopped & 0.4 & TS+LR / TS+LR & 0.00 [0.00, 0.20] & no change \\
{}first & early-stopped & 0.6 & TS+LR / TS+LR & 0.00 [0.00, 0.20] & no change \\
{}first & early-stopped & 1.0 & TS+LR / TS+LR & 0.00 [0.00, 6.74] & no change \\
{}second & final & 0.2 & TS+LR / TS+LR & 0.00 [0.00, 0.73] & no change \\
{}second & final & 0.4 & ShallowConvNet / TS+LR & 2.36 [0.00, 3.69] & descriptive change \\
{}second & final & 0.6 & ShallowConvNet / TS+LR & 2.36 [0.72, 4.18] & supported change \\
{}second & final & 1.0 & ShallowConvNet / TS+LR & 2.36 [0.72, 4.18] & supported change \\
{}second & early-stopped & 0.2 & TS+LR / TS+LR & 0.00 [0.00, 0.04] & no change \\
{}second & early-stopped & 0.4 & TS+LR / TS+LR & 0.00 [0.00, 0.04] & no change \\
{}second & early-stopped & 0.6 & TS+LR / TS+LR & 0.00 [0.00, 0.04] & no change \\*
{}second & early-stopped & 1.0 & TS+LR / TS+LR & 0.00 [0.00, 6.41] & no change \\
\end{longtable}}

The selection endpoint shares its fits with the unsupported ranking prediction (§S6.4).
Its point estimates exceed the 2-point threshold at δ ≥ 0.6 in the final-epoch read-out, but the intervals include values below 2.
With early stopping, the selected architecture did not change.

\Needspace{6\baselineskip}

\subsection*{S6.4 Forecasts from single-copy effects (article Section 4.4)}

\Needspace{6\baselineskip}
\subsubsection*{Temporal specificity of a single copy}

\begin{table}[!htbp]
{\small\RaggedRight \textbf{Table S28.} \textit{d} for copies of the same trial's window shifted in time (Lee2019, 2-s windows).
The fine and coarse experiments used different pair samples and are not pooled.\par}\vspace{3pt}
\noindent{\footnotesize\setlength{\tabcolsep}{3pt}%
\begin{tabular}{@{}>{\RaggedRight\arraybackslash}p{0.2320\linewidth}>{\RaggedRight\arraybackslash}p{0.3013\linewidth}>{\RaggedRight\arraybackslash}p{0.2108\linewidth}>{\RaggedRight\arraybackslash}p{0.2162\linewidth}@{}}
\toprule
{}shift & experiment & TS+LR d [95 \% t], positive/n & EEGNet d [95 \% t], positive/n \\
\midrule
{}0 ms & fine-shift experiment (1,080 pairs) & +12.51 [11.49, 13.53], 54/54 & +13.38 [12.02, 14.75], 54/54 \\
{}62.5 ms & fine-shift experiment (1,080 pairs) & +11.54 [10.58, 12.51], 54/54 & +10.32 [9.26, 11.37], 54/54 \\
{}125 ms & fine-shift experiment (1,080 pairs) & +10.79 [9.84, 11.74], 54/54 & +8.40 [7.48, 9.32], 54/54 \\
{}250 ms & fine-shift experiment (1,080 pairs) & +9.63 [8.68, 10.59], 54/54 & +4.38 [3.38, 5.38], 49/54 \\
{}500 ms & fine-shift experiment (1,080 pairs) & +8.21 [7.31, 9.12], 54/54 & +3.42 [2.93, 3.91], 54/54 \\
{}1,000 ms & fine-shift experiment (1,080 pairs) & +5.59 [4.96, 6.22], 54/54 & +1.17 [0.74, 1.60], 45/54 \\
{}0 s & coarse-shift experiments (8,640 / 2,160 pairs) & +12.84 [12.02, 13.66], 54/54 & +13.30 [12.10, 14.51], 54/54 \\
{}0.5 s & coarse-shift experiments (8,640 / 2,160 pairs) & +8.31 [7.53, 9.08], 54/54 & not run (design) \\
{}1 s & coarse-shift experiments (8,640 / 2,160 pairs) & +5.63 [5.07, 6.19], 54/54 & +1.14 [0.80, 1.48], 40/54 \\
{}1.5 s & coarse-shift experiments (8,640 / 2,160 pairs) & +3.21 [2.88, 3.55], 54/54 & not run (design) \\
{}2 s (no shared samples) & coarse-shift experiments (8,640 / 2,160 pairs) & +1.21 [1.03, 1.39], 54/54 & +0.50 [0.33, 0.68], 41/54 \\
{}pre-cue window of the same trial & coarse-shift experiments (8,640 / 2,160 pairs) & +1.32 [1.16, 1.48], 54/54 & +0.39 [0.19, 0.58], 39/54 \\
\bottomrule
\end{tabular}}%
\end{table}

\needspace{4\baselineskip}The temporal-shift results showed the following patterns:\nopagebreak[4]

\begin{itemize}
\item At a 250-ms shift, TS+LR and EEGNet retained 75 \% and 38 \% of their exact-copy effects, respectively. The participant-mean retention for EEGNet was significantly below one half (Holm p = 0.006).
\item We detected no difference between a copy from later in the same imagery episode and a pre-cue copy of the same trial: TS+LR −0.11 [−0.23, 0.01], 26/54; EEGNet +0.12 [−0.14, 0.38], 34/54.
No equivalence margin was declared.
\item These single-copy curves did \textbf{not} reliably forecast realistic sliding-window inflation (see below).
\end{itemize}

\Needspace{6\baselineskip}
\subsubsection*{Forecast 1: does the single-copy temporal curve forecast sliding-window inflation?}

\needspace{4\baselineskip}The columns in the sliding-window results are defined as follows:\nopagebreak[4]

\begin{itemize}
\item \textbf{Loss difference vs overlap.} The overlap predictor's loss minus the curve's loss.
Positive means the curve forecast better.
\item \textbf{q.} The share of the exact-copy effect realised in realistic sliding-window training without an exact copy, at strides of 1,000 / 500 / 250 ms (50 / 75 / 87.5 \% overlap).
\item \textbf{Inflation.} Leaked minus overlap-free (grouped) training.
\item \textbf{Conventional cross-validation.} Random-window five-fold cross-validation minus trial-grouped cross-validation at a 500-ms stride (75 \% overlap).
\item \textbf{Non-overlapping window.} The participant-mean retention of a same-trial window that shares no sample with the scored window.
\end{itemize}

\begin{table}[!htbp]
{\small\RaggedRight \textbf{Table S29.} The pre-specified forecast (54 Lee2019 participants; new endpoints on known participants).\par}\vspace{3pt}
\noindent{\scriptsize\setlength{\tabcolsep}{3pt}%
\begin{tabular}{@{}>{\RaggedRight\arraybackslash}p{0.0641\linewidth}>{\RaggedRight\arraybackslash}p{0.0927\linewidth}>{\RaggedRight\arraybackslash}p{0.1248\linewidth}>{\RaggedRight\arraybackslash}p{0.0915\linewidth}>{\RaggedRight\arraybackslash}p{0.0915\linewidth}>{\RaggedRight\arraybackslash}p{0.1212\linewidth}>{\RaggedRight\arraybackslash}p{0.0824\linewidth}>{\RaggedRight\arraybackslash}p{0.1252\linewidth}>{\RaggedRight\arraybackslash}p{0.1007\linewidth}@{}}
\toprule
{}decoder & fixed density: classification & fixed density: loss difference vs overlap [95 \% t], positive/n & realistic: observed q & realistic: predicted q & realistic: loss difference vs overlap [95 \% t], positive/n & inflation by stride (BA) & conventional cross-validation inflation (BA) & non-overlapping window retention \\
\midrule
{}EEGNet & transfer supported (relative) & +0.633 [0.466, 0.799], 44/54 & 0.306 / 0.547 / 0.733 & 0.124 / 0.338 / 0.552 & −0.104 [−0.132, −0.076], 7/54 & +6.9 / +12.2 / +14.9 & +12.5 & 0.034 \\
{}TS+LR & transfer supported (strong) & +0.061 [0.041, 0.081], 45/54 & 0.314 / 0.538 / 0.706 & 0.345 / 0.587 / 0.764 & +0.003 [0.002, 0.004], 42/54 & +6.0 / +8.9 / +11.0 & +9.1 & 0.074 \\
\bottomrule
\end{tabular}}%
\end{table}

\needspace{4\baselineskip}The sliding-window forecast was classified as follows:\nopagebreak[4]

\begin{itemize}
\item The overall classification was partial transfer (by the pre-declared rule).
\item At fixed density, the curve transferred for both decoders.
For EEGNet its accuracy failed only at the 250-ms lag (upper 90 \% bound +0.115 against the pre-declared ±0.10 margin).
\item Under realistic sliding-window training with EEGNet, the prediction was \textbf{contradicted}: it under-predicted q at every stride, and the plain overlap fraction predicted better.
\item Under realistic sliding-window training with TS+LR, the curve was accurate, but its comparison with overlap had been declared non-discriminating in advance.
\end{itemize}

EEGNet's steep single-copy curve does not mean it is less exposed to sliding windows.
Its window-contamination inflation is larger than the linear decoder's at the 500- and 250-ms strides.

These magnitudes are not comparable with cross-subject clinical benchmarks that use other overlap levels.

\begin{figure}[!tbp]
\centering
\includegraphics{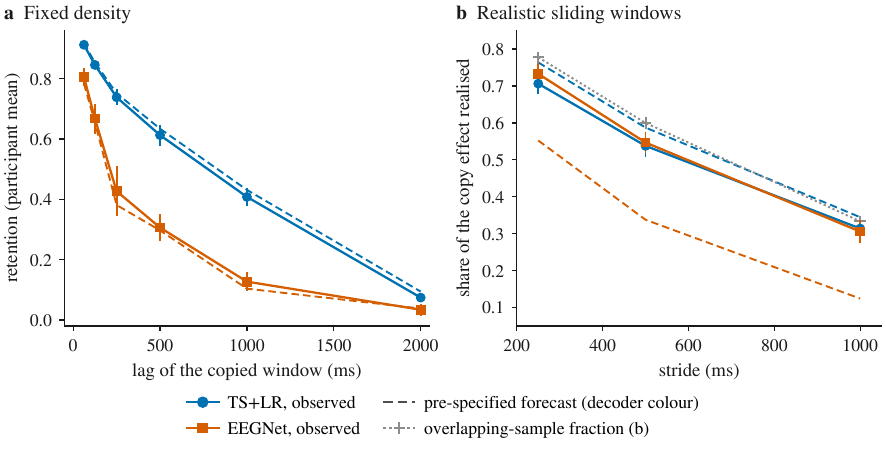}
\par\vspace{4pt}\begin{minipage}{\linewidth}\footnotesize \textbf{Figure S5.} The pre-specified sliding-window forecast (Table S29).
(a) Fixed density: participant-mean retention of the copy effect for a copied window at each lag, observed (95 \% intervals over 54 participants) and forecast from the single-copy shift curve (dashed).
(b) Realistic sliding-window training: the share of the exact-copy effect realised at each stride, observed and forecast, with the plain overlap fraction (grey) as the competing predictor.\end{minipage}
\end{figure}

\Needspace{6\baselineskip}
\subsubsection*{Forecast 2: the ranking prediction and its decomposition (Lee2019 controlled doses)}

\begin{table}[!htbp]
{\small\RaggedRight \textbf{Table S30.} The predictions, fixed before any outcome: the slope dc (the difference between the two decoders' single-copy accuracy effects), the prior clean-run gap, and the predicted distortion δ·dc at each dose (BA points).\par}\vspace{3pt}
\noindent{\footnotesize\setlength{\tabcolsep}{3pt}%
\begin{tabular}{@{}>{\RaggedRight\arraybackslash}p{0.3648\linewidth}>{\RaggedRight\arraybackslash}p{0.0816\linewidth}>{\RaggedRight\arraybackslash}p{0.1093\linewidth}>{\RaggedRight\arraybackslash}p{0.0912\linewidth}>{\RaggedRight\arraybackslash}p{0.0912\linewidth}>{\RaggedRight\arraybackslash}p{0.0912\linewidth}>{\RaggedRight\arraybackslash}p{0.0912\linewidth}@{}}
\toprule
{}pair, read-out & dc & prior gap & δ = 0.2 & δ = 0.4 & δ = 0.6 & δ = 1.0 \\
\midrule
{}ShallowConvNet − EEGNet, final (primary) & +7.42 & −0.26 & +1.48 & +2.97 & +4.45 & +7.42 \\
{}ShallowConvNet − EEGNet, early-stopped (primary) & +7.00 & −3.09 & +1.40 & +2.80 & +4.20 & +7.00 \\
{}EEGNet − TS+LR, final & +5.39 & −1.48 & +1.08 & +2.15 & +3.23 & +5.39 \\
{}EEGNet − TS+LR, early-stopped & −0.09 & −3.64 & −0.02 & −0.03 & −0.05 & −0.09 \\
{}ShallowConvNet − TS+LR, final & +12.80 & −3.85 & +2.56 & +5.12 & +7.68 & +12.80 \\
{}ShallowConvNet − TS+LR, early-stopped & +6.91 & −7.48 & +1.38 & +2.76 & +4.15 & +6.91 \\
\bottomrule
\end{tabular}}%
\end{table}

\begin{table}[!htbp]
{\small\RaggedRight \textbf{Table S31.} Classification of the pre-specified distortion prediction per pair and read-out.\par}\vspace{3pt}
\noindent{\footnotesize\setlength{\tabcolsep}{3pt}%
\begin{tabular}{@{}>{\RaggedRight\arraybackslash}p{0.2055\linewidth}>{\RaggedRight\arraybackslash}p{0.1310\linewidth}>{\RaggedRight\arraybackslash}p{0.1310\linewidth}>{\RaggedRight\arraybackslash}p{0.2295\linewidth}>{\RaggedRight\arraybackslash}p{0.2499\linewidth}@{}}
\toprule
{}pair, read-out & first replicate & second replicate & vs no-distortion baseline, Holm p (first / second) & vs ceiling baseline, Holm p (first / second) \\
\midrule
{}ShallowConvNet − EEGNet, final (primary) & strongly supported & partially supported & 0.0001 / 0.002 & 0.005 / 0.332 \\
{}ShallowConvNet − EEGNet, early-stopped (primary) & partially supported & not supported & 0.005 / 0.117 & 0.483 (ceiling baseline better) / 0.332 (ceiling baseline better) \\
{}EEGNet − TS+LR, final & contradicted & contradicted & 1.000 (no-distortion baseline better) / 1.000 & 0.002 (ceiling baseline better) / 0.003 (ceiling baseline better) \\
{}EEGNet − TS+LR, early-stopped & not supported & not supported & not discriminating a priori / not discriminating a priori & 0.363 / 0.285 \\
{}ShallowConvNet − TS+LR, final & partially supported & partially supported & 0.027 / 0.032 & 1.000 / 1.000 \\
{}ShallowConvNet − TS+LR, early-stopped & not supported & not supported & 1.000 / 1.000 & not discriminating a priori / not discriminating a priori \\
\bottomrule
\end{tabular}}%
\end{table}

The label ``baseline better'' marks only the direction of the point estimate, whatever the p-value; unmarked comparisons favour the prediction in the point estimate.
A comparison declared non-discriminating in advance is not tested.

The overall classification was not supported (the lower of the two replicates, by the rule fixed in advance).

\begin{table}[!htbp]
{\small\RaggedRight \textbf{Table S32.} Dose at which the gap changes sign: predicted point and 95 \% interval, and the observed crossing with its bootstrap 95 \% interval, per replicate.\par}\vspace{3pt}
\noindent{\footnotesize\setlength{\tabcolsep}{3pt}%
\begin{tabular}{@{}>{\RaggedRight\arraybackslash}p{0.2777\linewidth}>{\RaggedRight\arraybackslash}p{0.1736\linewidth}>{\RaggedRight\arraybackslash}p{0.2523\linewidth}>{\RaggedRight\arraybackslash}p{0.2566\linewidth}@{}}
\toprule
{}pair & predicted [95 \% interval] & observed, first replicate [bootstrap 95 \%] & observed, second replicate [bootstrap 95 \%] \\
\midrule
{}ShallowConvNet − EEGNet, early-stopped (primary) & 0.442 [0.297, 0.644] & 0.648 [0.38, 0.85] & 0.714 [0.44, 0.93] \\
{}ShallowConvNet − TS+LR, final (secondary) & 0.301 [0.109, 0.442] & 0.283 [0.10, 0.41] & 0.322 [0.16, 0.44] \\
\bottomrule
\end{tabular}}%
\end{table}

\needspace{4\baselineskip}The observed and predicted sign-change doses were compared as follows:\nopagebreak[4]

\begin{itemize}
\item For the primary pair, the observed sign change came later than predicted in both replicates.
The first replicate missed the predicted upper bound by 0.003 (unrounded 0.0035).
\item For the secondary pair, the observed sign change fell inside its interval, but partly through offsetting errors.
\end{itemize}

\begin{table}[!htbp]
{\small\RaggedRight \textbf{Table S33.} Decomposition at δ = 0.4 (stitched counterfactuals; 54 participants): own-copy exposure with support fixed, $\Gamma(\mathrm{own},\mathrm{other})$; the single-copy accuracy effect used as the prediction's input (c); and same-run support, $\Gamma(\mathrm{other},\mathrm{placebo})$. The note to Table S6 gives the older labels.\par}\vspace{3pt}
\noindent{\footnotesize\setlength{\tabcolsep}{3pt}%
\begin{tabular}{@{}>{\RaggedRight\arraybackslash}p{0.1092\linewidth}>{\RaggedRight\arraybackslash}p{0.2536\linewidth}>{\RaggedRight\arraybackslash}p{0.2472\linewidth}>{\RaggedRight\arraybackslash}p{0.1092\linewidth}>{\RaggedRight\arraybackslash}p{0.2279\linewidth}@{}}
\toprule
{}replicate & model, read-out & $\Gamma(\mathrm{own},\mathrm{other})$ [95 \% t], positive/n & c (prior) & $\Gamma(\mathrm{other},\mathrm{placebo})$ [95 \% t], positive/n \\
\midrule
{}first & TS+LR & +16.86 [14.61, 19.12], 54/54 & 16.79 & +3.43 [2.55, 4.31], 46/54 \\
{}first & EEGNet, final & +21.53 [18.07, 24.99], 54/54 & 22.18 & +2.00 [1.31, 2.70], 41/54 \\
{}first & EEGNet, early-stopped & +16.34 [13.96, 18.72], 54/54 & 16.70 & +1.38 [0.51, 2.24], 34/54 \\
{}first & ShallowConvNet, final & +28.59 [24.85, 32.34], 54/54 & 29.59 & +2.09 [1.32, 2.86], 38/54 \\
{}first & ShallowConvNet, early-stopped & +22.42 [19.59, 25.24], 54/54 & 23.70 & +1.20 [0.42, 1.97], 34/54 \\
{}second & TS+LR & +16.86 [14.61, 19.12], 54/54 & 16.79 & +3.43 [2.55, 4.31], 46/54 \\
{}second & EEGNet, final & +21.77 [18.20, 25.34], 54/54 & 22.18 & +2.18 [1.30, 3.07], 38/54 \\
{}second & EEGNet, early-stopped & +15.54 [13.40, 17.68], 54/54 & 16.70 & +1.72 [0.93, 2.51], 38/54 \\
{}second & ShallowConvNet, final & +29.07 [25.21, 32.93], 54/54 & 29.59 & +1.75 [1.12, 2.39], 42/54 \\
{}second & ShallowConvNet, early-stopped & +22.64 [19.76, 25.52], 54/54 & 23.70 & +1.65 [0.85, 2.45], 39/54 \\
\bottomrule
\end{tabular}}%
\par\vspace{3pt}{\footnotesize \textit{Note.} The input c of TS+LR (16.79) is the 8,640-pair value on 300 training trials (Table S17); the network values come from the 1,080-pair experiment on 240 training and 60 validation trials. On the matched 240 + 60 base of §S9, the TS+LR value was 17.93 (Table S47). The pre-specified inputs are retained, and no forecast is recomputed.\par}
\end{table}

Despite the unsupported overall forecast, the ShallowConvNet − EEGNet distortion stayed within 0.90 BA of the pre-specified prediction at every dose, read-out and replicate.
The prediction nevertheless failed its pre-declared criteria, so this agreement is not a validation.

The exposure contrast at δ = 0.4 was within 1.28 BA of each decoder's single-copy estimate in all 10 cells, but no equivalence test was declared.
For every network − TS+LR pair, the support difference ranged from −2.23 to −1.25 BA over read-outs and replicates, and every 95 \% interval excluded zero.
Same-run support was larger for the linear decoder than for the networks, which accounts for the failure of the predictions involving TS+LR.

\Needspace{6\baselineskip}

\subsection*{S6.5 The held-out-run selection test (Dreyer2023, 83 participants; article Section 4.5)}

\begin{table}[!htbp]
{\small\RaggedRight \textbf{Table S34.} Mean balanced accuracy (\%, SD in parentheses) on the clean and contaminated selection run (run 5) and on the clean evaluation run (run 6), with the inflation caused by contamination.
Seed-averaged for the networks.\par}\vspace{3pt}
\noindent{\footnotesize\setlength{\tabcolsep}{3pt}%
\begin{tabular}{@{}>{\RaggedRight\arraybackslash}p{0.1927\linewidth}>{\RaggedRight\arraybackslash}p{0.2338\linewidth}>{\RaggedRight\arraybackslash}p{0.1301\linewidth}>{\RaggedRight\arraybackslash}p{0.1632\linewidth}>{\RaggedRight\arraybackslash}p{0.1049\linewidth}>{\RaggedRight\arraybackslash}p{0.1092\linewidth}@{}}
\toprule
{}cell & decoder & clean selection run & contaminated selection run & inflation (BA) & evaluation run \\
\midrule
{}cue window, final epoch (primary) & TS+LR & 64.43 (9.79) & 97.47 (4.23) & +33.04 & 63.64 (11.52) \\
{}cue window, final epoch (primary) & EEGNet & 67.52 (11.89) & 95.77 (2.79) & +28.25 & 70.21 (11.96) \\
{}cue window, final epoch (primary) & ShallowConvNet & 73.17 (12.59) & 99.99 (0.05) & +26.82 & 75.75 (12.09) \\
{}cue window, early-stopped & TS+LR (exact fit: no epochs; same as final) & 64.43 (9.79) & 97.47 (4.23) & +33.04 & 63.64 (11.52) \\
{}cue window, early-stopped & EEGNet & 67.11 (12.31) & 92.38 (6.93) & +25.27 & 69.93 (12.24) \\
{}cue window, early-stopped & ShallowConvNet & 69.89 (14.36) & 96.88 (5.38) & +26.99 & 72.66 (13.51) \\
{}cue + feedback, final epoch & TS+LR & 71.08 (16.51) & 95.96 (4.76) & +24.88 & 72.77 (15.96) \\
{}cue + feedback, final epoch & EEGNet & 71.84 (14.01) & 96.60 (2.59) & +24.76 & 74.37 (14.50) \\
{}cue + feedback, final epoch & ShallowConvNet & 72.51 (13.54) & 100.00 (0.00) & +27.49 & 74.58 (13.58) \\
{}cue + feedback, early-stopped & TS+LR (exact fit: no epochs; same as final) & 71.08 (16.51) & 95.96 (4.76) & +24.88 & 72.77 (15.96) \\
{}cue + feedback, early-stopped & EEGNet & 70.42 (15.03) & 90.95 (9.10) & +20.53 & 73.90 (14.52) \\
{}cue + feedback, early-stopped & ShallowConvNet & 68.05 (15.32) & 93.74 (9.24) & +25.69 & 71.16 (15.96) \\
\bottomrule
\end{tabular}}%
\end{table}

For the secondary family, the Holm-adjusted bootstrap-tail values are approximate p-values, calibrated at the 5 \% level only:

\begin{itemize}
\item cross-fitted early-stopped cue cell: 0.191;
\item cross-fitted cue + feedback final cell: 1.000;
\item in-sample cue final cell: 1.000.
\end{itemize}

\Needspace{10\baselineskip}

{\scriptsize\setlength{\tabcolsep}{3pt}
\begin{longtable}{@{}>{\RaggedRight\arraybackslash}p{0.0819\linewidth}>{\RaggedRight\arraybackslash}p{0.1182\linewidth}>{\RaggedRight\arraybackslash}p{0.1308\linewidth}>{\RaggedRight\arraybackslash}p{0.0885\linewidth}>{\RaggedRight\arraybackslash}p{0.0909\linewidth}>{\RaggedRight\arraybackslash}p{0.0637\linewidth}>{\RaggedRight\arraybackslash}p{0.0522\linewidth}>{\RaggedRight\arraybackslash}p{0.0728\linewidth}>{\RaggedRight\arraybackslash}p{0.0819\linewidth}>{\RaggedRight\arraybackslash}p{0.1000\linewidth}@{}}
\multicolumn{10}{@{}p{\linewidth}@{}}{\small\RaggedRight \textbf{Table S35.} Every estimand and cell: the architecture chosen on the clean → contaminated selection run, the fraction of cross-fitted folds whose choice changed, the regret on the evaluation run with its re-selection bootstrap 95 \% interval, and the bootstrap diagnostics. The in-sample rows are as originally computed; their sensitivity to the declared tie scale is given in Table S36 (post-outcome correction).}\\[3pt]
\toprule
{}cell & estimator & chosen: clean → contaminated & fraction of folds changed & regret [bootstrap 95 \%] & P(any change) & mass at zero & P(regret < 0) & bootstrap tail ≤ 0 & outcome \\
\midrule
\endfirsthead
\multicolumn{10}{l}{\footnotesize\itshape (continued)}\\
\toprule
{}cell & estimator & chosen: clean → contaminated & fraction of folds changed & regret [bootstrap 95 \%] & P(any change) & mass at zero & P(regret < 0) & bootstrap tail ≤ 0 & outcome \\
\midrule
\endhead
\bottomrule
\endlastfoot
{}cue window, final epoch (primary) & cross-fitted (primary estimator) & ShallowConvNet 83/83 → ShallowConvNet 83/83 & 0.00 & 0.00 [0.00, 0.00] & 0.000 & 1.000 & 0.000 & 1.000 & no change \\
{}cue window, final epoch (primary) & in-sample & ShallowConvNet → ShallowConvNet & 0.00 & 0.00 [0.00, 0.00] & 0.000 & 1.000 & 0.000 & 1.000 & no change \\
{}cue window, final epoch (primary) & two-block (descriptive) & block changes: no / no & --- & 0.00 & --- & --- & --- & --- & descriptive \\
{}cue window, early-stopped & cross-fitted (primary estimator) & ShallowConvNet 83/83 → TS+LR 83/83 & 1.00 & 9.01 [0.00, 11.16] & 0.940 & 0.060 & 0.004 & 0.064 & changed selection, regret not established \\
{}cue window, early-stopped & in-sample & ShallowConvNet → TS+LR & 1.00 & 9.01 [0.00, 11.35] & 0.810 & 0.190 & 0.000 & 0.190 & changed selection, regret not established \\
{}cue window, early-stopped & two-block (descriptive) & block changes: yes / no & --- & +4.19 & --- & --- & --- & --- & descriptive \\
{}cue + feedback, final epoch & cross-fitted (primary estimator) & ShallowConvNet 83/83 → ShallowConvNet 83/83 & 0.00 & 0.00 [−2.96, 0.83] & 0.548 & 0.453 & 0.431 & 0.884 & no change \\
{}cue + feedback, final epoch & in-sample & ShallowConvNet → ShallowConvNet & 0.00 & 0.00 [−1.81, 1.03] & 0.291 & 0.710 & 0.165 & 0.875 & no change \\
{}cue + feedback, final epoch & two-block (descriptive) & block changes: no / yes & --- & −0.84 & --- & --- & --- & --- & descriptive \\
{}cue + feedback, early-stopped & cross-fitted (primary estimator) & TS+LR 83/83 → TS+LR 83/83 & 0.00 & 0.00 [−1.83, 3.12] & 0.511 & 0.489 & 0.258 & 0.747 & no change \\
{}cue + feedback, early-stopped & in-sample & TS+LR → TS+LR & 0.00 & 0.00 [0.00, 3.30] & 0.317 & 0.683 & 0.010 & 0.693 & no change \\
{}cue + feedback, early-stopped & two-block (descriptive) & block changes: yes / no & --- & +0.10 & --- & --- & --- & --- & descriptive \\
\end{longtable}}

\needspace{4\baselineskip}The held-out-run results can be summarised as follows:\nopagebreak[4]

\begin{itemize}
\item \textbf{Primary cell.}
\begin{itemize}
\item The selected architecture did not change in any of the 83 cross-fitted folds.
\item The regret is identically zero in every fold and in every bootstrap resample, which are drawn from the same participants.
The interval is therefore a point mass for this set of decoders, read-out and cohort, and provides no bound for other settings.
\item The folds are not replications because they share almost all their selection participants.
\item The n = 70 pre-declared sensitivity cohort agreed (regret 0.00; bootstrap mass at zero 1.000).
\item The near-ceiling stress test used one set of decoders, one dose and one cohort and therefore provides a restricted result, not general evidence that selection is robust to contamination.
\end{itemize}
\item \textbf{Early-stopped cue cell.}
\begin{itemize}
\item Early stopping made the contaminated run favour TS+LR in all 83 cross-fitted folds of the seed-averaged analysis.
Analysed seed by seed, the choice changed in 83, 82, 79, 83 and 83 of the 83 folds (Table S38), and the in-sample choice changed for every seed.
\item On the contaminated run, TS+LR led ShallowConvNet by only 0.59 BA (exploratory).
\item In the contaminated arm, early-stopped ShallowConvNet was read out at a median epoch of 43 (IQR 15--83), so it fitted the copies less completely (exploratory).
\item The bootstrap tail exceeded the declared 0.05, so regret was not established.
No positive regret is claimed.
\item The fixed ShallowConvNet − TS+LR gap on the evaluation run (Table S37: +9.01 [6.35, 11.68], 63/83) has the same mean as the policy regret, because the two policies choose these two architectures in every fold, but its interval does not repeat the selection.
It does not establish policy regret, and neither interval can replace the other.
\end{itemize}
\end{itemize}

An error in the tie tolerance of the in-sample bootstrap was identified after all outcomes, in a later audit of the analysis code; the correction was reported as an additional analysis.
Table S35 reports the values as originally computed.

\begin{itemize}
\item Ties within 0.01 BA between cohort-mean selection-run scores are resolved in the predefined order of the candidate architectures (§S3.5).
Every point estimate, and the cross-fitted estimator with its bootstrap, apply the rule to means.
\item Inside each resample, the implementation applied the 0.01-BA tolerance to sums over the 83 resampled participants, which is a tolerance of 0.01/83 ≈ 0.00012 BA on the mean scale.
Near-ties that the declared rule resolves in the predefined order were therefore resolved by the larger sum.
\item The pre-outcome calibration (§S5.3) used the same implementation.
Its synthetic scores lie on a 1.25-BA grid, on which both scales recognise only exact ties; on its generator, 0 of 12,240 resampled selections differed between the two scales.
\item Table S36 re-runs the same 20,000 resamples under the declared rule.
It is a post-outcome sensitivity analysis, not a replacement.
No outcome class, Holm-adjusted value or conclusion changes.
The in-sample cue final cell, the only in-sample member of the secondary Holm family, has a bootstrap tail of 1.000 under both scales.
The primary estimator, the cross-fitted secondary cells and the n = 70 sensitivity cohort are unaffected.
\item Re-running the original code on the saved model outputs reproduced every value of Table S35 exactly.
A separate re-implementation reproduced them too, except two cross-fitted diagnostics of the cue + feedback final cell (bootstrap tail and P(regret < 0)); these differ by one resample in 20,000 and agree at the printed precision.
Every balanced accuracy lies on a 0.5-point grid, so some resampled regrets are exactly zero in exact arithmetic but are stored with a floating-point sign (|regret| < 10⁻¹⁴ BA).
This is a plausible cause of the discrepancy, not a confirmed one.
Counting such resamples as zero would change one printed value, the in-sample cue + feedback early-stopped P(regret < 0), from 0.010 to 0.009 under both tie scales.
\end{itemize}

\begin{table}[!htbp]
{\small\RaggedRight \textbf{Table S36.} In-sample (secondary) estimator: re-selection bootstrap with the tie tolerance as implemented (on resampled sums) and as declared (on means), over the same resamples; post-outcome sensitivity analysis.
Point estimates are unaffected.\par}\vspace{3pt}
\noindent{\scriptsize\setlength{\tabcolsep}{3pt}%
\begin{tabular}{@{}>{\RaggedRight\arraybackslash}p{0.1560\linewidth}>{\RaggedRight\arraybackslash}p{0.1127\linewidth}>{\RaggedRight\arraybackslash}p{0.1203\linewidth}>{\RaggedRight\arraybackslash}p{0.0798\linewidth}>{\RaggedRight\arraybackslash}p{0.0753\linewidth}>{\RaggedRight\arraybackslash}p{0.0798\linewidth}>{\RaggedRight\arraybackslash}p{0.1009\linewidth}>{\RaggedRight\arraybackslash}p{0.1824\linewidth}@{}}
\toprule
{}cell & tie tolerance & regret [bootstrap 95 \%] & P(any change) & mass at zero & P(regret < 0) & bootstrap tail ≤ 0 & outcome \\
\midrule
{}cue window, final epoch (primary) & as implemented (sums) & 0.00 [0.00, 0.00] & 0.000 & 1.000 & 0.000 & 1.000 & no change \\
{}cue window, final epoch (primary) & as declared (means) & 0.00 [0.00, 0.00] & 0.000 & 1.000 & 0.000 & 1.000 & no change \\
{}cue window, early-stopped & as implemented (sums) & 9.01 [0.00, 11.35] & 0.810 & 0.190 & 0.000 & 0.190 & changed selection, regret not established \\
{}cue window, early-stopped & as declared (means) & 9.01 [0.00, 11.35] & 0.813 & 0.187 & 0.000 & 0.188 & changed selection, regret not established \\
{}cue + feedback, final epoch & as implemented (sums) & 0.00 [−1.81, 1.03] & 0.291 & 0.710 & 0.165 & 0.875 & no change \\
{}cue + feedback, final epoch & as declared (means) & 0.00 [−1.82, 1.04] & 0.293 & 0.708 & 0.166 & 0.874 & no change \\
{}cue + feedback, early-stopped & as implemented (sums) & 0.00 [0.00, 3.30] & 0.317 & 0.683 & 0.010 & 0.693 & no change \\
{}cue + feedback, early-stopped & as declared (means) & 0.00 [0.00, 3.30] & 0.315 & 0.685 & 0.010 & 0.695 & no change \\
\bottomrule
\end{tabular}}%
\end{table}

\begin{table}[!htbp]
{\small\RaggedRight \textbf{Table S37.} Pairwise gaps on the clean evaluation run (BA points; paired over 83 participants; t-based 95 \% intervals; pre-declared descriptive).\par}\vspace{3pt}
\noindent{\footnotesize\setlength{\tabcolsep}{3pt}%
\begin{tabular}{@{}>{\RaggedRight\arraybackslash}p{0.2687\linewidth}>{\RaggedRight\arraybackslash}p{0.2264\linewidth}>{\RaggedRight\arraybackslash}p{0.2326\linewidth}>{\RaggedRight\arraybackslash}p{0.2326\linewidth}@{}}
\toprule
{}cell & EEGNet − TS+LR & ShallowConvNet − TS+LR & ShallowConvNet − EEGNet \\
\midrule
{}cue window, final epoch (primary) & +6.57 [3.97, 9.16], 60/83 & +12.10 [9.53, 14.68], 68/83 & +5.54 [3.98, 7.09], 65/83 \\
{}cue window, early-stopped & +6.29 [3.67, 8.91], 55/83 & +9.01 [6.35, 11.68], 63/83 & +2.72 [0.85, 4.60], 55/83 \\
{}cue + feedback, final epoch & +1.60 [−0.76, 3.96], 41/83 & +1.81 [−0.98, 4.60], 40/83 & +0.20 [−1.34, 1.75], 40/83 \\
{}cue + feedback, early-stopped & +1.13 [−1.17, 3.42], 41/83 & −1.61 [−4.59, 1.38], 29/83 & −2.73 [−4.43, −1.04], 30/83 \\
\bottomrule
\end{tabular}}%
\end{table}

\Needspace{10\baselineskip}

{\footnotesize\setlength{\tabcolsep}{3pt}
\begin{longtable}{@{}>{\RaggedRight\arraybackslash}p{0.1591\linewidth}>{\RaggedRight\arraybackslash}p{0.0437\linewidth}>{\RaggedRight\arraybackslash}p{0.1938\linewidth}>{\RaggedRight\arraybackslash}p{0.1626\linewidth}>{\RaggedRight\arraybackslash}p{0.1965\linewidth}>{\RaggedRight\arraybackslash}p{0.1780\linewidth}@{}}
\multicolumn{6}{@{}p{\linewidth}@{}}{\small\RaggedRight \textbf{Table S38.} Seed-level selections (pre-declared descriptive). For each network training seed, paired with the exact TS+LR fit: the in-sample choice (selection from all participants) on the clean → contaminated selection run and its regret on the evaluation run; and, for the cross-fitted estimator, the fraction of the 83 folds whose choice changed and its regret on the evaluation run.}\\[3pt]
\toprule
{}cell & seed & in-sample choice: clean → contaminated & in-sample regret on run 6 (BA) & cross-fitted: fraction of folds changed & cross-fitted: regret on run 6 (BA) \\
\midrule
\endfirsthead
\multicolumn{6}{l}{\footnotesize\itshape (continued)}\\
\toprule
{}cell & seed & in-sample choice: clean → contaminated & in-sample regret on run 6 (BA) & cross-fitted: fraction of folds changed & cross-fitted: regret on run 6 (BA) \\
\midrule
\endhead
\bottomrule
\endlastfoot
{}cue, final epoch (primary) & 0 & ShallowConvNet → ShallowConvNet & 0.00 & 0.00 & 0.00 \\
{}cue, final epoch (primary) & 1 & ShallowConvNet → ShallowConvNet & 0.00 & 0.00 & 0.00 \\
{}cue, final epoch (primary) & 2 & ShallowConvNet → ShallowConvNet & 0.00 & 0.00 & 0.00 \\
{}cue, final epoch (primary) & 3 & ShallowConvNet → ShallowConvNet & 0.00 & 0.00 & 0.00 \\
{}cue, final epoch (primary) & 4 & ShallowConvNet → ShallowConvNet & 0.00 & 0.00 & 0.00 \\
{}cue, early-stopped & 0 & ShallowConvNet → TS+LR & 8.52 & 1.00 & 8.52 \\
{}cue, early-stopped & 1 & ShallowConvNet → TS+LR & 8.13 & 0.99 & 7.95 \\
{}cue, early-stopped & 2 & ShallowConvNet → TS+LR & 9.40 & 0.95 & 9.04 \\
{}cue, early-stopped & 3 & ShallowConvNet → TS+LR & 9.70 & 1.00 & 9.70 \\
{}cue, early-stopped & 4 & ShallowConvNet → TS+LR & 9.31 & 1.00 & 9.31 \\
{}cue + feedback, final epoch & 0 & EEGNet → ShallowConvNet & 0.12 & 0.84 & 0.84 \\
{}cue + feedback, final epoch & 1 & ShallowConvNet → ShallowConvNet & 0.00 & 0.00 & 0.00 \\
{}cue + feedback, final epoch & 2 & ShallowConvNet → ShallowConvNet & 0.00 & 0.00 & 0.00 \\
{}cue + feedback, final epoch & 3 & ShallowConvNet → ShallowConvNet & 0.00 & 0.00 & 0.00 \\
{}cue + feedback, final epoch & 4 & ShallowConvNet → ShallowConvNet & 0.00 & 0.00 & 0.00 \\
{}cue + feedback, early-stopped & 0 & TS+LR → TS+LR & 0.00 & 0.12 & −0.54 \\
{}cue + feedback, early-stopped & 1 & TS+LR → TS+LR & 0.00 & 0.00 & 0.00 \\
{}cue + feedback, early-stopped & 2 & TS+LR → TS+LR & 0.00 & 0.11 & −0.30 \\
{}cue + feedback, early-stopped & 3 & TS+LR → TS+LR & 0.00 & 0.00 & 0.00 \\
{}cue + feedback, early-stopped & 4 & TS+LR → TS+LR & 0.00 & 0.00 & 0.00 \\
\end{longtable}}

\begin{table}[!htbp]
{\small\RaggedRight \textbf{Table S39.} Apparent choice gap on the clean selection run (pre-declared descriptive): the in-sample choices scored on the clean selection run (run 5).
This is an apparent choice gap on the same selection-run scores that define the clean choice (non-negative by construction); it is never pooled with the regret on the evaluation run.\par}\vspace{3pt}
\noindent{\footnotesize\setlength{\tabcolsep}{3pt}%
\begin{tabular}{@{}>{\RaggedRight\arraybackslash}p{0.2620\linewidth}>{\RaggedRight\arraybackslash}p{0.3182\linewidth}>{\RaggedRight\arraybackslash}p{0.3933\linewidth}@{}}
\toprule
{}cell & in-sample choice: clean → contaminated & apparent choice gap on the clean selection run (BA) \\
\midrule
{}cue, final epoch (primary) & ShallowConvNet → ShallowConvNet & 0.00 \\
{}cue, early-stopped & ShallowConvNet → TS+LR & 5.46 \\
{}cue + feedback, final epoch & ShallowConvNet → ShallowConvNet & 0.00 \\
{}cue + feedback, early-stopped & TS+LR → TS+LR & 0.00 \\
\bottomrule
\end{tabular}}%
\end{table}

\begin{figure}[!tbp]
\centering
\includegraphics{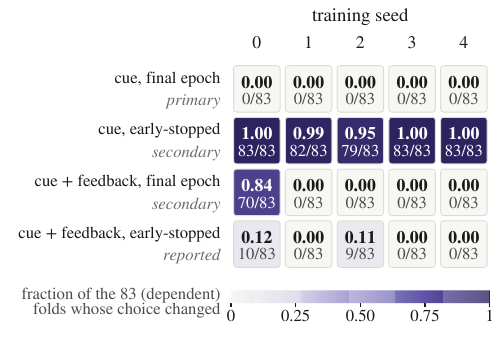}
\par\vspace{4pt}\begin{minipage}{\linewidth}\footnotesize \textbf{Figure S6.} Seed-level selection changes in the held-out-run test: for each training seed and cell, the fraction of the 83 cross-fitted folds in which the contaminated selection run chose a different architecture from the clean one.
Each cell prints the fraction and the number of folds (k/83); on the sequential colour scale (0--1), darker cells have larger fractions, in colour and in grayscale.
The 83 leave-one-participant-out folds share almost all selection participants, so they are not independent replications, and the five seeds are shown separately, not pooled.
Table S35 reports the estimates over seeds, and Table S38 every seed.\end{minipage}
\end{figure}

\FloatBarrier
\section*{S7 The accounting identity and a post hoc simulation study of operating characteristics (synthetic data)}

\addcontentsline{toc}{section}{S7 The accounting identity and a post hoc simulation study of operating characteristics (synthetic data)}

A retrospective simulation study was conducted to examine the operating characteristics of the selection-regret analysis using synthetic data. The simulation parameters and evaluation criteria were specified following preliminary pilot experiments and before the full simulations.

Following Section 5.2, let $p$, $q$ and $c$ denote the probabilities of correct classification after clean training, after exposure to copies of other scored trials without the trial's own copy, and with its own copy, respectively. For $q$ and $c$, the other copies are held fixed. Let $Z$ indicate whether the trial's own copy is included in training. All expectations are class-balanced, with $P=E[p]$, $Q=E[q]$ and $\delta=E[Z]$. The contaminated balanced accuracy on the 0--1 scale satisfies

\[
S=P+(Q-P)+E[Z(c-q)].
\]

Under the correction-rate model $c=q+(1-q)r$, this becomes

\[
S=P+(Q-P)+E[Z(1-q)r].
\]

For $q<1$, $r=(c-q)/(1-q)$; at $q=1$, the correction-rate model assumes $c=1$, whereas the general identity also allows $c<1$. When exposure is independent of $(1-q)r$ under the averaging distribution, the final term reduces to $\delta E[(1-q)r]$; the factorisation is also exact at full exposure. In the absence of spill-over and with constant $r$, under this factorisation condition, $S=P+\delta(1-P)r$. For two decoders at the same dose with equal mean spill-over and a common constant $r\in[0,1]$, under the same condition, contamination scales the clean margin by $1-\delta r$ without producing a strict reversal.

The data-generating model operates at the trial level on the logit scale.
It combines:

\begin{itemize}
\item participant ability (SD 0.5, shared by decoders);
\item a decoder × participant interaction (SD 0.3 centrally);
\item trial difficulty (SD 1.0);
\item training-seed noise (SD 0.1);
\item a session term for designs on different days.
\end{itemize}

In the simulation, a copied trial's correct-classification probability is $q+(1-q)r$, whereas an uncopied trial retains probability $q$. The simulations therefore illustrate the implications of the accounting identity under a specified data-generating model. Each data set has n participants, 5 seeds and, unless stated, 40 selection-run and 40 evaluation-run trials per participant.
Selection follows the held-out-run test: a leave-one-participant-out choice, with ties within 0.01 BA resolved in the predefined order and regret measured on the evaluation run.
Regret is declared when the selection policies choose different architectures for at least one participant in the original sample and the 5th percentile of a participant bootstrap that repeats the selection (1,000 draws) exceeds zero.
Each cell has 400 data sets; the Monte Carlo SE of a rate is at most 0.025.

The tie-break simulation used five decoders: one at 64 \% clean accuracy with correction rate 0.6, one at 68 \% with correction rate 0.9, and a designated decoder at 66, 70 or 74 \% with two others at 68 \% and 54 \%, these three sharing a correction rate r. The 48 simulation cells span four correction rates, three designated-decoder accuracies, two participant counts (51 and 83), and two trial counts per run (40 and 200). Each cell was evaluated at four contamination doses ($\delta \in \{0.25, 0.5, 0.75, 1.0\}$), yielding 192 cell--dose combinations (Table S40).

\begin{table}[!htbp]
{\small\RaggedRight \textbf{Table S40.} Share of simulated data sets in which the tie rule decided the contaminated choice (tie-breaking in the predefined order and in the reverse order gives different choices): minimum--maximum across the 12 simulation cells for each correction-rate and dose combination, with 400 simulated data sets per cell.
At r = 1 and δ = 1 every decoder with r = 1 scores exactly 100 \%, so 1.000 follows by construction.\par}\vspace{3pt}
\noindent{\footnotesize\setlength{\tabcolsep}{3pt}%
\begin{tabular}{@{}>{\RaggedRight\arraybackslash}p{0.3318\linewidth}>{\RaggedRight\arraybackslash}p{0.1538\linewidth}>{\RaggedRight\arraybackslash}p{0.1538\linewidth}>{\RaggedRight\arraybackslash}p{0.1538\linewidth}>{\RaggedRight\arraybackslash}p{0.1538\linewidth}@{}}
\toprule
{}net correction rate r of the three decoders & δ = 0.25 & δ = 0.5 & δ = 0.75 & δ = 1 \\
\midrule
{}0.95 & 0.000--0.010 & 0.000--0.013 & 0.000--0.013 & 0.000--0.068 \\
{}0.99 & 0.000--0.010 & 0.000--0.008 & 0.000--0.010 & 0.033--0.255 \\
{}0.999 & 0.000--0.020 & 0.000--0.008 & 0.000--0.018 & 0.393--0.795 \\
{}1 & 0.000--0.010 & 0.000--0.005 & 0.000--0.010 & 1.000--1.000 \\
\bottomrule
\end{tabular}}%
\end{table}

\needspace{4\baselineskip}The operating characteristics of the regret rule were examined using three decoders:\nopagebreak[4]

\begin{itemize}
\item a leader at 72 \% with correction rate 0.4;
\item a challenger at 72 − Δ \% on both runs, so that choosing it costs Δ BA points on the evaluation run;
\item a third decoder at 64 \% with correction rate 0.6.
\end{itemize}

The challenger's correction rate (or, where needed, its spill-over) is solved so that its population contaminated score exceeds the leader's by F BA points at δ = 0.5.
Each rate is P(regret declared | Δ, F): it conditions on the population scenario, not on a flip observed in the sample.

\begin{table}[!htbp]
{\small\RaggedRight \textbf{Table S41.} Probability that the rule used in the held-out-run test declares regret, by true regret Δ (BA points) and population flip margin F, δ = 0.5, 40 + 40 trials per participant; every simulated cell of this design, 400 data sets per cell.\par}\vspace{3pt}
\noindent{\scriptsize\setlength{\tabcolsep}{3pt}%
\begin{tabular}{@{}>{\RaggedRight\arraybackslash}p{0.0825\linewidth}>{\RaggedRight\arraybackslash}p{0.2436\linewidth}>{\RaggedRight\arraybackslash}p{0.0969\linewidth}>{\RaggedRight\arraybackslash}p{0.0969\linewidth}>{\RaggedRight\arraybackslash}p{0.0969\linewidth}>{\RaggedRight\arraybackslash}p{0.0969\linewidth}>{\RaggedRight\arraybackslash}p{0.0969\linewidth}>{\RaggedRight\arraybackslash}p{0.0969\linewidth}@{}}
\toprule
{}n & flip margin F (BA) & Δ = 0 & Δ = 1 & Δ = 2 & Δ = 3 & Δ = 4 & Δ = 6 \\
\midrule
{}83 & −2 & 0.000 & 0.000 & 0.000 & 0.000 & 0.000 & 0.000 \\
{}83 & −0.5 & 0.000 & 0.000 & 0.000 & 0.003 & 0.020 & 0.030 \\
{}83 & +0.5 & 0.000 & 0.000 & 0.020 & 0.188 & 0.395 & 0.415 \\
{}83 & +2 & 0.000 & 0.075 & 0.440 & 0.808 & 0.938 & 0.975 \\
{}83 & +5 & 0.013 & 0.115 & 0.505 & 0.860 & 0.983 & 1.000 \\
{}51 & −2 & 0.003 & 0.000 & 0.000 & 0.000 & 0.000 & 0.000 \\
{}51 & −0.5 & 0.000 & 0.000 & 0.000 & 0.003 & 0.008 & 0.040 \\
{}51 & +0.5 & 0.000 & 0.000 & 0.008 & 0.048 & 0.200 & 0.340 \\
{}51 & +2 & 0.000 & 0.023 & 0.203 & 0.533 & 0.755 & 0.923 \\
{}51 & +5 & 0.020 & 0.100 & 0.275 & 0.593 & 0.863 & 0.998 \\
\bottomrule
\end{tabular}}%
\end{table}

The rule declared regret in at most 0.020 of data sets in the Δ = 0 column.
In three further null regimes it did so in at most 0.000 (δ = 0.5) and 0.018 (δ = 1); these regimes are no contamination effect, a 2-BA clean gap without a contamination effect, and a heterogeneous gap with equal evaluation-run accuracy.
Where contamination improved the choice, the rate was at most 0.003.
F is not controlled at δ = 1.
In 28 of the 60 cells (all with F ≤ +0.5), a different decoder becomes the contaminated winner, so those cells are not read as power.
With F = +2, n = 83 and Δ = 2, the rule declared regret in 0.493 of data sets at δ = 1 (0.440 at δ = 0.5).
This is in line with the pre-outcome calibration (0.500; Table S13), whose generator shared these variance components, so the agreement is not independent confirmation.

\begin{table}[!htbp]
{\small\RaggedRight \textbf{Table S42.} Sensitivity of the probability of declaring regret (rule as used, δ = 0.5, F = +2); every simulated sensitivity and design cell.\par}\vspace{3pt}
\noindent{\footnotesize\setlength{\tabcolsep}{3pt}%
\begin{tabular}{@{}>{\RaggedRight\arraybackslash}p{0.2340\linewidth}>{\RaggedRight\arraybackslash}p{0.3230\linewidth}>{\RaggedRight\arraybackslash}p{0.0942\linewidth}>{\RaggedRight\arraybackslash}p{0.0942\linewidth}>{\RaggedRight\arraybackslash}p{0.0942\linewidth}>{\RaggedRight\arraybackslash}p{0.0942\linewidth}@{}}
\toprule
{}factor & setting & n = 83, Δ = 2 & n = 83, Δ = 3 & n = 51, Δ = 2 & n = 51, Δ = 3 \\
\midrule
{}central setting (as in Table S41) & decoder × participant SD 0.3; one run, 40 + 40 trials & 0.440 & 0.808 & 0.203 & 0.533 \\
{}between-decoder correlation, higher & decoder × participant SD 0.15 & 0.878 & 0.995 & 0.560 & 0.945 \\
{}between-decoder correlation, lower & decoder × participant SD 0.5 & 0.040 & 0.303 & 0.000 & 0.048 \\
{}memorisation heterogeneous across participants & participant SD 0.5 of the correction rate (logit scale) & 0.395 & 0.790 & 0.153 & 0.478 \\
{}design & one run, 40 + 40 trials (independent generator stream) & 0.428 & 0.805 & 0.210 & 0.463 \\
{}design & three same-day replicates pooled, 120 + 120 trials & 0.493 & 0.873 & 0.263 & 0.680 \\
{}design & selection and evaluation on different days, 200 + 200 trials, session SD 0.25 & 0.290 & 0.690 & 0.090 & 0.348 \\
{}design & selection and evaluation on different days, 200 + 200 trials, session SD 0.40 & 0.065 & 0.380 & 0.010 & 0.113 \\
\bottomrule
\end{tabular}}%
\end{table}

In the generator, the logit-scale correlation between two decoders' participant abilities is 0.74 for decoder × participant SD 0.3, 0.92 for SD 0.15 and 0.50 for SD 0.5; the session SDs are 0.25 and 0.40.
In the primary cell of the held-out-run test, the standard deviations behind Tables S34 and S37 imply correlations of participant-level evaluation-run accuracy of 0.49 (EEGNet vs TS+LR), 0.50 (ShallowConvNet vs TS+LR) and 0.82 (ShallowConvNet vs EEGNet).
On the same scale, the generator gives 0.67 centrally (5th--95th percentile 0.57--0.77), 0.48 in the low setting and 0.81 in the high setting.

\needspace{4\baselineskip}The simulation results and their limitations are summarised as follows:\nopagebreak[4]

\begin{itemize}
\item With near-complete memorisation, copying every scored trial can make the contaminated choice depend on the tie rule, whereas copying half of the trials rarely does (Table S40).
\item With a population reversal of +2 BA, a 2-BA regret is declared in about a fifth (n = 51) to a half (n = 83) of data sets.
\item Power depends strongly on the between-decoder correlation: it is nearer the low row for changes involving the linear decoder and nearer the high row between the networks.
It depends little on trials per run, and it drops when selection and evaluation are on different days (Table S42).
\item With a reversal margin of +0.5 BA, even a 6-BA regret was declared in at most 0.415 of data sets.
\item In these simulations, the probability of declaring regret depends on the population reversal margin as well as the evaluation-run regret.
\item The parameters were selected with the EEG results known, and contaminated accuracies in the operating-characteristics simulation remained far from the ceiling of the primary EEG cell.
\end{itemize}

\FloatBarrier
\clearpage
\section*{S8 Baseline dependence of the identity-swap effect (exploratory)}

\addcontentsline{toc}{section}{S8 Baseline dependence of the identity-swap effect (exploratory)}

{\footnotesize\setlength{\tabcolsep}{3pt}
\begin{longtable}{@{}>{\RaggedRight\arraybackslash}p{0.4889\linewidth}>{\RaggedRight\arraybackslash}p{0.2565\linewidth}>{\RaggedRight\arraybackslash}p{0.2281\linewidth}@{}}
\multicolumn{3}{@{}p{\linewidth}@{}}{\small\RaggedRight \textbf{Table S43.} Participant-level correlation between the identity-swap effect and baseline decodability (partner-arm balanced accuracy), on the probability scale and on the log-odds scale (ε = 0.001), for each cohort × decoder source.}\\[3pt]
\toprule
{}source & r, probability scale & r, log-odds scale \\
\midrule
\endfirsthead
\multicolumn{3}{l}{\footnotesize\itshape (continued)}\\
\toprule
{}source & r, probability scale & r, log-odds scale \\
\midrule
\endhead
\bottomrule
\endlastfoot
{}HS-Stroke, TS+LR & −0.08 & 0.30 \\
{}HS-Stroke, EEGNet & −0.59 & −0.16 \\
{}Lee2019, TS+LR & −0.96 & −0.94 \\
{}Lee2019, EEGNet (no validation split) & −0.93 & −0.83 \\
{}Lee2019, EEGNet (validation split), final & −0.92 & −0.79 \\
{}Lee2019, EEGNet (validation split), early-stopped & −0.34 & −0.02 \\
{}Lee2019, ShallowConvNet, final & −0.99 & −0.96 \\
{}Lee2019, ShallowConvNet, early-stopped & −0.49 & 0.19 \\
{}Shin2022, TS+LR & −0.76 & −0.55 \\
{}Shin2022, EEGNet & −0.90 & −0.86 \\
{}Lee2019, TCFormer, final & −0.93 & −0.88 \\
{}Lee2019, TCFormer, early-stopped & −0.53 & −0.30 \\
{}Lee2019, CBraMod fine-tuned, final & −0.96 & −0.93 \\
{}Lee2019, CBraMod fine-tuned, early-stopped & −0.19 & 0.03 \\
{}Lee2019, CBraMod frozen encoder + linear probe & −0.78 & −0.47 \\
\end{longtable}}

\begin{figure}[!tbp]
\centering
\includegraphics{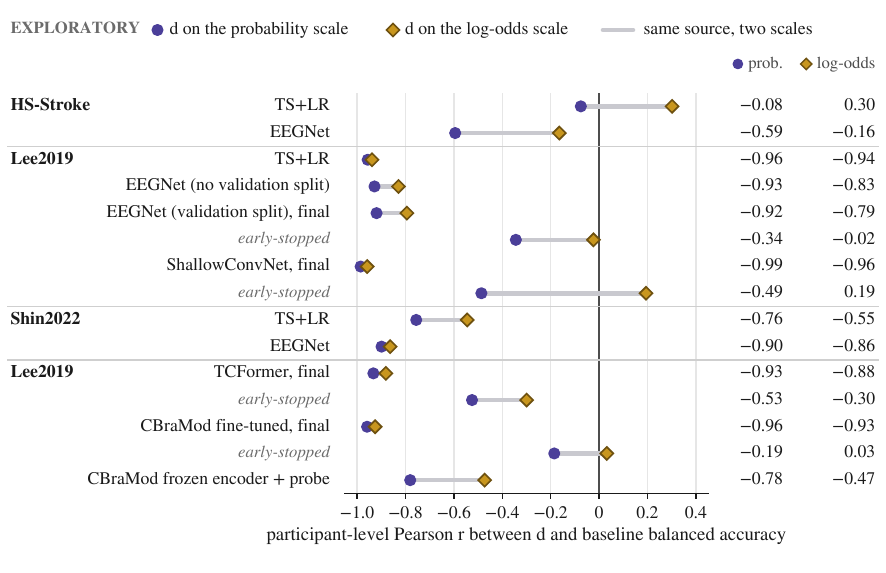}
\par\vspace{4pt}\begin{minipage}{\linewidth}\footnotesize \textbf{Figure S7.} Baseline dependence (exploratory; Table S43): participant-level Pearson correlation between the identity-swap effect and baseline balanced accuracy for each cohort × decoder source, with the effect on the probability scale (indigo circles) and on the log-odds scale (ochre diamonds).
The grey bar joins the two scales of the same source; it is not a change over time or a transition.
Sources are in the order of Table S43, with the cohort named once per block and each early-stopped read-out under its final-epoch row; the values are printed at the right.
No intervals or tests are shown.\end{minipage}
\end{figure}

\needspace{4\baselineskip}The baseline-dependence analysis yielded the following observations:\nopagebreak[4]

\begin{itemize}
\item Participants with lower decodability show larger effects in most sources.
\item Within baseline bands, the log-odds association is zero or positive wherever it is estimable.
\item The pre-declared classification was \textit{mixed} for every source: neither its ceiling-artefact criterion nor its substantive criterion was met.
The analysis was exploratory, because the sources had been examined before.
\item The pattern is consistent with baseline risk: a copy helps most where the model is not yet confident.
It does not support a separate property of the form ``weak decoders are more susceptible''.
\end{itemize}

\FloatBarrier
\section*{S9 Validation of the trial-level measurement}

\addcontentsline{toc}{section}{S9 Validation of the trial-level measurement}

This section provides the methodological details and results of the validation described in Sections 3.9 and 4.1. The validation comprised a synthetic study with known effects (§S9.1) and a matched-training-set study using Lee2019 (§S9.2--§S9.6). The validation protocol was specified before the experiments, and the candidate configurations were selected using the development participants before evaluation on the confirmation participants. The Lee2019 analysis examined additional endpoints in the previously studied cohort (Table S1).

\Needspace{6\baselineskip}

\subsection*{S9.1 Known truth and deliberate defects}

Every synthetic case passed through the same code as the EEG analysis: two independent refits per pair (\ensuremath{\mathcal{S}} + a′ and \ensuremath{\mathcal{S}} + b′), the estimator of all readings (§S9.3) and the participant aggregation used throughout this article. Each learner was trained on its own arm's rows only; none received a test identity, label, hash list or mask. The synthetic study had 12 participants × 2 folds, a training base of 120 trials, 40 validation trials and 192 pairs per linear case.

\begin{itemize}
\item In the zero-by-construction cases, the learner reads its rows only through a fixed feature map, and the two trials of a \textit{twin} pair have distinct raw content but an identical feature vector, so both arms receive the same effective training data and the true effect is zero.
\item In the known-positive-effect cases, an identity memory built only from the arm's own training rows adds $\gamma$ times the vote of exact matches to the decision logit; its effect is computed in closed form by an oracle written independently of the estimator, with its own ridge solution, vote, temperature fit and aggregation.
\item For the code paths used on EEG, the TS+LR code path was checked on twins (identical covariance matrices) and against an independent implementation; the network trainer was checked on the GPU with twins and with a memory of known strength added to a trained network.
\item Seven realistic implementation errors were applied to the estimator output of every pair (Table S45).
\end{itemize}

\Needspace{12\baselineskip}
{\footnotesize\setlength{\tabcolsep}{3pt}
\begin{longtable}{@{}>{\RaggedRight\arraybackslash}p{0.0920\linewidth}>{\RaggedRight\arraybackslash}p{0.1380\linewidth}>{\RaggedRight\arraybackslash}p{0.0598\linewidth}>{\RaggedRight\arraybackslash}p{0.1012\linewidth}>{\RaggedRight\arraybackslash}p{0.0506\linewidth}>{\RaggedRight\arraybackslash}p{0.1196\linewidth}>{\RaggedRight\arraybackslash}p{0.1104\linewidth}>{\RaggedRight\arraybackslash}p{0.1104\linewidth}>{\RaggedRight\arraybackslash}p{0.1104\linewidth}@{}}
\multicolumn{9}{@{}p{\linewidth}@{}}{\small\RaggedRight \textbf{Table S44.} Known-truth validation on synthetic data (12 synthetic participants × 2 folds for the linear cases). Each learner was trained on its own arm's rows and passed through the estimator and aggregation code used for Lee2019. Twin pairs have distinct raw content but an identical input to the learners of Z1--Z5, so their response there is zero by construction; in P3 and P5, an identity memory of exact matches distinguishes the twins and responds with a known effect. The linear positive cases P1--P3 are compared with an independently written closed-form oracle; P4 is compared with an independent implementation of the TS+LR code path and has no closed-form truth; P5 adds a memory of known strength to a trained network, and its error is in logit-margin units. d in probability points, mean [95~\% t interval] over synthetic participants (variability between participants, not numerical error); error columns: largest pair-level absolute difference from the reference of that row.}\\[3pt]
\toprule
{}case & learner & pairs & truth & true d & measured d & max error, d & max error, calibrated d & signed BA contrast \\
\midrule
\endfirsthead
\multicolumn{9}{l}{\footnotesize\itshape (continued)}\\
\toprule
{}case & learner & pairs & truth & true d & measured d & max error, d & max error, calibrated d & signed BA contrast \\
\midrule
\endhead
{}Z1 & ridge regression on the feature map & 192 twin & 0 by construction & 0.00 & 0.00 [0.00, 0.00] & 0 & 0 & 0.00 [0.00, 0.00] \\
{}Z2 & L2 logistic regression (damped Newton) & 192 twin & 0 by construction & 0.00 & 0.00 [0.00, 0.00] & 0 & 0 & 0.00 [0.00, 0.00] \\
{}Z3 & ridge + identity memory keyed on the feature map & 192 twin & 0 by construction & 0.00 & 0.00 [0.00, 0.00] & 0 & 0 & 0.00 [0.00, 0.00] \\
{}P1 & ridge regression & 192 ordinary & closed-form oracle & 2.15 & +2.15 [1.93, 2.36] & \mbox{$2.5\times10^{-13}$} & \mbox{$1.8\times10^{-12}$} & +4.95 [2.49, 7.41] \\
{}P2, $\gamma$ = 0.5 & ridge + identity memory & 192 ordinary & closed-form oracle & 11.52 & +11.52 [11.01, 12.04] & \mbox{$2.3\times10^{-13}$} & \mbox{$1.6\times10^{-12}$} & +19.79 [16.59, 23.00] \\
{}P2, $\gamma$ = 2 & ridge + identity memory & 192 ordinary & closed-form oracle & 30.09 & +30.09 [28.47, 31.71] & \mbox{$2.1\times10^{-13}$} & \mbox{$1.2\times10^{-12}$} & +30.21 [25.55, 34.87] \\
{}P2, $\gamma$ = 8 & ridge + identity memory & 192 ordinary & closed-form oracle & 38.88 & +38.88 [36.48, 41.29] & \mbox{$2.1\times10^{-13}$} & \mbox{$8.8\times10^{-13}$} & +30.21 [25.55, 34.87] \\
{}P3, $\gamma$ = 0.5 & ridge + identity memory & 192 twin & closed-form oracle & 9.31 & +9.31 [8.99, 9.63] & \mbox{$4.3\times10^{-14}$} & \mbox{$7.9\times10^{-13}$} & +11.98 [8.83, 15.13] \\
{}P3, $\gamma$ = 2 & ridge + identity memory & 192 twin & closed-form oracle & 27.18 & +27.18 [25.71, 28.66] & \mbox{$1.3\times10^{-13}$} & \mbox{$2.1\times10^{-12}$} & +21.35 [15.62, 27.09] \\
{}P3, $\gamma$ = 8 & ridge + identity memory & 192 twin & closed-form oracle & 35.39 & +35.39 [32.94, 37.84] & \mbox{$1.7\times10^{-13}$} & \mbox{$1.0\times10^{-12}$} & +21.35 [15.62, 27.09] \\
{}Z4 & TS+LR code path (covariance, tangent space, logistic regression) & 36 twin & 0 by construction & 0.00 & 0.00 (every pair) & 0 & 0 & 0.00 (every pair) \\
{}P4 & TS+LR code path vs an independent implementation & 36 ordinary & independent implementation & --- & +0.11 [0.09, 0.14] & \mbox{$8.4\times10^{-9}$} (between implementations) & --- & 0.00 [0.00, 0.00] \\
{}Z5 & EEGNet trainer (GPU), fixed channel selection & 6 twin & 0 by construction & 0.00 & 0.00 (every pair) & 0 & --- & 0.00 (every pair) \\
{}P5 & trained EEGNet base + identity memory ($\gamma$ = 2 nats) & twin & closed form & --- & --- & \mbox{$1.4\times10^{-14}$} (logit margin) & --- & --- \\
{}Z5 & ShallowConvNet trainer (GPU), fixed channel selection & 6 twin & 0 by construction & 0.00 & 0.00 (every pair) & 0 & --- & 0.00 (every pair) \\*
{}P5 & trained ShallowConvNet base + identity memory ($\gamma$ = 2 nats) & twin & closed form & --- & --- & \mbox{$2.8\times10^{-14}$} (logit margin) & --- & --- \\*
\noalign{\vskip\aboverulesep\hrule height\heavyrulewidth\nobreak\vskip\belowrulesep\nobreak}
\multicolumn{9}{@{}p{\linewidth}@{}}{\footnotesize \textit{Note.} Construction and software checks, not EEG evidence. In P1--P3, decision endpoints matched the oracle exactly in every pair. In P4, both arms' fitted inverse temperatures reached the upper bound ($\beta = 10^{3}$, the lowest admissible temperature) in all 36 pairs, because the synthetic validation data were perfectly separated; the calibrated reading was therefore not identified there, and its calibrated d, exactly zero in every pair, is uninformative. Repeated fits of the first pair of every case, and the A/A repeats inside each network fit, were bit-identical. Source: aggregate result file of the known-truth study.}\\
\end{longtable}}

\Needspace{12\baselineskip}
{\footnotesize\setlength{\tabcolsep}{3pt}
\begin{longtable}{@{}>{\RaggedRight\arraybackslash}p{0.4348\linewidth}>{\RaggedRight\arraybackslash}p{0.1976\linewidth}>{\RaggedRight\arraybackslash}p{0.1581\linewidth}>{\RaggedRight\arraybackslash}p{0.1680\linewidth}@{}}
\multicolumn{4}{@{}p{\linewidth}@{}}{\small\RaggedRight \textbf{Table S45.} Deliberate implementation defects injected into the estimator output of every synthetic pair: which cases exposed them.}\\[3pt]
\toprule
{}defect & positive cases failing & caught by zero cases & placebo interval still contains 0 \\
\midrule
\endfirsthead
\multicolumn{4}{l}{\footnotesize\itshape (continued)}\\
\toprule
{}defect & positive cases failing & caught by zero cases & placebo interval still contains 0 \\
\midrule
\endhead
{}arms swapped (sign of the contrast flipped) & 7/7 & no & 3 of 7 \\
{}class sign swapped & 7/7 & no & 3 of 7 \\
{}only one arm used & 7/7 & no & 7 of 7 \\
{}unit error (fraction instead of points) & 7/7 & no & 3 of 7 \\
{}only one of the two directions used & 7/7 & no & 7 of 7 \\
{}temperature fitted on the scored trials & 7/7 & no & 3 of 7 \\*
{}additive bias of +5 probability points & 7/7 & yes & 7 of 7 \\*
\noalign{\vskip\aboverulesep\hrule height\heavyrulewidth\nobreak\vskip\belowrulesep\nobreak}
\multicolumn{4}{@{}p{\linewidth}@{}}{\footnotesize \textit{Note.} Zero cases caught only the additive bias, because a defect that scales or flips a zero still returns zero; the sign-randomised placebo interval still contained zero under every defect in at least 3 of the 7 positive cases. Known non-zero effects are therefore needed to validate the estimator; the placebo cannot certify it.}\\
\end{longtable}}

Every zero case returned exactly zero. In the seven linear positive cases (P1--P3), d equalled the closed-form oracle to within $2.5\times10^{-13}$ probability points (calibrated d: $2.1\times10^{-12}$), and decisions matched exactly. The TS+LR code path agreed with an independent implementation to within $8.4\times10^{-9}$ probability points (P4, an agreement check, not a known truth), and the network memory cases matched their closed form to within $2.8\times10^{-14}$ logit-margin units (P5). The response was graded in $\gamma$ on every continuous scale; on the decision scale, the aggregate signed BA contrast was the same at $\gamma$ = 2 and 8 (P2 +30.21, P3 +21.35 BA points), an observed plateau of the aggregate decision response, which is one reason to report several scales. With the correct estimator, the signed placebo interval of the four ordinary-pair cases was +0.08 [0.01, 0.14] probability points (one placebo draw shared by those cases): an interval of a zero-expectation check that excludes zero by chance, not evidence of bias. On twins it was zero by construction. Repeated fits were bit-identical.

The estimator, its calibration and standardisation, its decision readings and the participant aggregation behave as defined on these synthetic cases: zero where the response is zero by construction, a recovered and graded response where it is known in closed form, agreement with an independent implementation, bit-identical repeats, and visible failures under realistic defects. Zero cases alone missed six of the seven defects, and the sign-randomised placebo cannot certify an estimator. None of this is evidence about how EEG decoders respond to their own copies.

\Needspace{6\baselineskip}

\subsection*{S9.2 Matched-base design on Lee2019}

The frozen pair plan of the validation-split experiment (Table S1) was reused: 54 participants, 216 participant × held-out-run groups and 1,080 same-class, same-run pairs. All three pipelines were fitted on the same 240 base training trials (plus each arm's one copied row) and read with the same 60 clean-validation trials per fold, with paired fits for every pair and for its placebo swap; the TS+LR training-size ladder below, on nested subsets of 120 and 60 of the 240 trials, is the only exception.

\begin{itemize}
\item \textbf{TS+LR} (CPU): C $\in$ \{100, 1, $10^{-2}$, $10^{-4}$\} with 240 training trials, and C = 1 with nested class-balanced subsets of 60 and 120 trials (54 participants; 22,464 fits).
\item \textbf{EEGNet-8,2 and ShallowConvNet} (one GPU): weight decay 0, the standard recipes, read at the final epoch and early-stopped, for all 54 participants; weight decay 1 for ShallowConvNet for all 54 participants; weight decay 1, 10 and 100 for EEGNet and 10 and 100 for ShallowConvNet for the 18 development participants only. Weight decay was decoupled and applied to convolution and dense weights only.
\end{itemize}

No fit failed, no participant or pair was excluded, and no reading was undefined. With weight decay 0, the network trainer reproduced the archived probabilities of the validation-split experiment bit for bit in all 216 groups of each network, with the same early-stopping epoch in every group (a reproduction of the same fits on the same participants, not an independent replication); readings from the new logits and from the archived probabilities differed by at most $1.2\times10^{-5}$ probability points (single- versus double-precision sigmoid), with identical decisions and clean BA. The A/A repeat was bit-identical in every group of every pipeline. Every TS+LR fit converged (final gradient sup-norm at most $10^{-10}$, after at most one safeguarded Newton step).

Participants were assigned to development (n = 18) and confirmation (n = 36) sets using a deterministic SHA-256-based partition of participant indices, independently of experimental outcomes. The confirmation analyses were conducted after the candidate configurations had been selected.

The network cells with weight decay 0 are the fits of the validation-split experiment (Tables 3b, S18 and S19). TS+LR was refitted on the networks' 240 training trials; on the same pairs, the new fit minus the archived 300-trial fit was +0.57 [0.40, 0.74] probability points in d and +1.16 [−0.13, 2.45] BA points in the signed BA contrast (Table S48). The historical 300-trial base is therefore not directly matched to the networks' base. Table 3a and the other experiments keep their original training bases.

The validation required 1.83 GPU-hours and 0.09 CPU-hours. Diagnostic analyses of solver convergence and temperature calibration were restricted to the development participants before confirmation.

\Needspace{6\baselineskip}

\subsection*{S9.3 Readings, calibration and controls}

For a pair (a, b), let $m_{xy}$ be the correct-class logit margin of trial $x$ under the arm trained with the copy of trial $y$ ($x, y \in \{a, b\}$, so that $m_{aa}$ and $m_{bb}$ are own-copy cases), $p = 100\,\mathrm{sigm}(m)$ the correct-class probability in probability points and $c = 1[m > 0]$ a correct decision (a tie is incorrect). Every reading is the own-minus-partner contrast averaged over the two directions, as for d (Section 3.3; §S3.1):

\begin{itemize}
\item \textbf{d}, unchanged, in probability points.
\item \textbf{Calibrated d}, $d_{\mathrm{cal}}$: d computed on $100\,\mathrm{sigm}(\beta m)$, with an inverse temperature $\beta$ fitted separately to each arm by minimising the negative log-likelihood of its 60 clean-validation trials, $\beta \in [10^{-3}, 10^{3}]$, found by geometric bisection \parencite{Guo2017}. A pair's calibration is identified when both arms' $\beta$ are interior; a cell's when at most 5~\% of its pairs are not identified, counted as pairs/size. Sensitivity versions: one temperature per pair fitted on both arms, and $\beta$ restricted to $[0.05, 20]$.
\item \textbf{Standardised margin}, $d_{\mathrm{std}}$: the contrast of $m/s$, where $s$ is the sample standard deviation of the arm's decision logits on its validation trials; undefined when $s = 0$, with no constant added. It was defined for every pair here. A version with the pair's pooled standard deviation is a sensitivity analysis.
\item \textbf{Decisions}: signed BA contrast $= 100 \cdot \tfrac{1}{2}\big[(c_{aa}-c_{ab})+(c_{bb}-c_{ba})\big]$ $=$ gain $-$ loss, the BA contrast on paired trials of Table S6; gain (loss), the percentage of the pair's two scored trials that are correct (incorrect) only with their own copy; disagreement $=$ gain $+$ loss. With $c = 1[m > 0]$, disagreement counts changes of correctness; for binary decisions it equals the rate of predicted-class changes when neither arm has an exact tie ($m = 0$). Because $|\text{gain} - \text{loss}| \le \text{gain} + \text{loss}$, the absolute signed BA contrast never exceeds the disagreement on the same paired trials; this bound concerns these paired trial-level decisions only, not benchmark inflation, rankings or selection.
\item \textbf{Absolute responses}: the mean absolute own-versus-partner change on a scale, which, like disagreement, does not let opposite changes cancel.
\item \textbf{Clean BA}: balanced accuracy of the two arms on the held-out run's scored trials other than a and b; an accuracy guardrail, not an outcome.
\end{itemize}

Every reading was also computed for the placebo swap of the same pair: two further matched refits, \ensuremath{\mathcal{S}} + c′ and \ensuremath{\mathcal{S}} + e′, separate from the identity-swap fits, in which the added row copies one of two matched training trials and no scored trial is exposed (Section 3.3; §S3.1). Signed readings were multiplied by the pair's pre-drawn sign, so their expectation is zero by construction for any pipeline, conditional on the fitted predictions; they show refitting variability and cannot show that the estimator is unbiased. Absolute readings and disagreement do not depend on the sign; for the placebo they give the \textit{no-exposure reference}, the change between two refits that differ by one copied training row without exposing a scored trial. It is an empirical reference for each recipe; it is not a lower bound on the own-copy response, and an own-copy response need not exceed it.

After all outcomes, every stored logit of both arms was multiplied by 0.1 and by 10, and arm A's by 0.1 with arm B's by 10. For fixed logits, decisions ($c = 1[m > 0]$, ties included) are invariant to any positive rescaling, $d_{\mathrm{std}}$ to a positive rescaling of each arm, and $d_{\mathrm{cal}}$ only while both fitted inverse temperatures stay interior; d is not invariant (Table S49). These are properties of the readings applied to fixed predictions, not of any decoder; a change of training recipe changes the predictions themselves (§S9.5).

The readings are reported side by side; none is combined into a single susceptibility score, and none is a ranking of intrinsic sensitivity.

\Needspace{6\baselineskip}

\subsection*{S9.4 Results on the matched base}

\Needspace{12\baselineskip}
{\footnotesize\setlength{\tabcolsep}{3pt}
\begin{longtable}{@{}>{\RaggedRight\arraybackslash}p{0.2423\linewidth}>{\RaggedRight\arraybackslash}p{0.1678\linewidth}>{\RaggedRight\arraybackslash}p{0.1491\linewidth}>{\RaggedRight\arraybackslash}p{0.0932\linewidth}>{\RaggedRight\arraybackslash}p{0.1398\linewidth}>{\RaggedRight\arraybackslash}p{0.1398\linewidth}@{}}
\multicolumn{6}{@{}p{\linewidth}@{}}{\small\RaggedRight \textbf{Table S46.} Matched-base Lee2019 cells, all 54 participants (1,080 pairs; 240 base training trials plus each arm's one copied row, and 60 clean-validation trials per fold, except the TS+LR training-size ladder, which uses nested subsets of 120 and 60 of the 240 trials): continuous readings. Mean [95~\% t interval]. d and calibrated d in probability points; $d_{\mathrm{std}}$ in validation-SD units; calibrated absolute response in probability points.}\\[3pt]
\toprule
{}cell & d & calibrated d & pairs at a bound (\%) & $d_{\mathrm{std}}$ & calibrated absolute response \\
\midrule
\endfirsthead
\multicolumn{6}{l}{\footnotesize\itshape (continued)}\\
\toprule
{}cell & d & calibrated d & pairs at a bound (\%) & $d_{\mathrm{std}}$ & calibrated absolute response \\
\midrule
\endhead
{}TS+LR, C = 1 (deterministic) & +9.66 [8.66, 10.66], 54/54 & +8.68 [7.63, 9.73] & 4.72 & +0.347 [0.292, 0.401] & 8.86 [7.79, 9.93] \\
{}EEGNet-8,2, final epoch & +14.04 [12.32, 15.76], 54/54 & +8.48 [7.18, 9.77] & 12.78\textsuperscript{\dag} & +0.552 [0.461, 0.644] & 8.69 [7.38, 9.99] \\
{}EEGNet-8,2, early-stopped & +8.65 [7.50, 9.80], 54/54 & +8.46 [7.20, 9.72] & 11.39\textsuperscript{\dag} & +0.421 [0.359, 0.484] & 8.75 [7.47, 10.03] \\
{}ShallowConvNet, final epoch & +30.84 [26.60, 35.08], 54/54 & +17.62 [15.33, 19.90] & 5.46\textsuperscript{\dag} & +1.105 [0.951, 1.259] & 17.69 [15.40, 19.97] \\
{}ShallowConvNet, early-stopped & +17.59 [15.34, 19.84], 54/54 & +11.90 [9.75, 14.05] & 13.15\textsuperscript{\dag} & +0.736 [0.651, 0.820] & 12.12 [9.96, 14.28] \\
{}ShallowConvNet, weight decay 1, final & +30.62 [26.55, 34.69], 54/54 & +17.80 [15.49, 20.11] & 5.65\textsuperscript{\dag} & +1.103 [0.946, 1.261] & 17.97 [15.66, 20.27] \\
{}ShallowConvNet, weight decay 1, early-stopped & +18.18 [15.65, 20.71], 54/54 & +12.82 [10.38, 15.25] & 12.87\textsuperscript{\dag} & +0.758 [0.664, 0.851] & 13.09 [10.64, 15.53] \\
{}TS+LR, C = 100 & +24.58 [21.33, 27.84], 54/54 & +8.80 [7.59, 10.00] & 5.00 & +0.337 [0.290, 0.384] & 9.57 [8.29, 10.84] \\
{}TS+LR, C = $10^{-2}$ & +0.56 [0.52, 0.61], 54/54 & +2.20 [1.84, 2.55] & 9.91\textsuperscript{\dag} & +0.171 [0.144, 0.197] & 2.22 [1.86, 2.58] \\
{}TS+LR, C = $10^{-4}$ & +0.01 [0.01, 0.01], 54/54 & +0.18 [0.12, 0.24] & 16.39\textsuperscript{\dag} & +0.121 [0.102, 0.140] & 0.20 [0.14, 0.26] \\
{}TS+LR, C = 1, 120 training trials & +11.52 [10.37, 12.67], 54/54 & +9.74 [8.52, 10.96] & 3.52 & +0.488 [0.417, 0.559] & 9.87 [8.64, 11.10] \\*
{}TS+LR, C = 1, 60 training trials & +13.09 [11.90, 14.29], 54/54 & +10.29 [8.93, 11.64] & 7.41\textsuperscript{\dag} & +0.659 [0.571, 0.748] & 10.42 [9.06, 11.77] \\*
\noalign{\vskip\aboverulesep\hrule height\heavyrulewidth\nobreak\vskip\belowrulesep\nobreak}
\multicolumn{6}{@{}p{\linewidth}@{}}{\footnotesize \textit{Note.} \textsuperscript{\dag} Calibration not identified: more than 5 \% of pairs had an arm-specific temperature at a bound of $[10^{-3}, 10^{3}]$ (inverse temperature), so the calibrated values of that cell are descriptive only. With the narrower bounds $[0.05, 20]$, the TS+LR standard cell also exceeded 5 \% (5.37 \%), and on the 36 confirmation participants alone it reached 5.69 \%. TS+LR with C = 100 had exactly 5.00 \% of pairs at a bound (54 of 1,080) and is identified only under the count/size computation of amendment 1 (Table S16; the earlier computation exceeded 0.05 by rounding). On the development participants alone, the ShallowConvNet standard cell had 4.72 \% of pairs at a bound. The TS+LR ladder cells are descriptive (n = 120 and 60 are nested subsets of the 240 training trials).}\\
\end{longtable}}

\Needspace{12\baselineskip}
{\footnotesize\setlength{\tabcolsep}{3pt}
\begin{longtable}{@{}>{\RaggedRight\arraybackslash}p{0.1952\linewidth}>{\RaggedRight\arraybackslash}p{0.1333\linewidth}>{\RaggedRight\arraybackslash}p{0.0809\linewidth}>{\RaggedRight\arraybackslash}p{0.1286\linewidth}>{\RaggedRight\arraybackslash}p{0.1286\linewidth}>{\RaggedRight\arraybackslash}p{0.1238\linewidth}>{\RaggedRight\arraybackslash}p{0.1286\linewidth}@{}}
\multicolumn{7}{@{}p{\linewidth}@{}}{\small\RaggedRight \textbf{Table S47.} Matched-base Lee2019 cells, all 54 participants: decisions. Signed BA contrast = gain − loss (BA points); gain (loss), \% of the pair's scored trials correct (incorrect) only with their own copy; disagreement = gain + loss (\%); placebo columns use the placebo swap of the same pair (two separate matched refits, each with one copied training row; no scored trial exposed); clean BA, balanced accuracy of the two arms on the held-out run's other scored trials (\%). Training bases as in Table S46, including the 120- and 60-trial ladder rows.}\\[3pt]
\toprule
{}cell & signed BA contrast & gain / loss & disagreement, own copy & placebo, signed BA & placebo disagreement & clean BA \\
\midrule
\endfirsthead
\multicolumn{7}{l}{\footnotesize\itshape (continued)}\\
\toprule
{}cell & signed BA contrast & gain / loss & disagreement, own copy & placebo, signed BA & placebo disagreement & clean BA \\
\midrule
\endhead
{}TS+LR, C = 1 (deterministic) & +17.93 [15.18, 20.68] & 17.93 / 0.00 & 17.93 [15.18, 20.68] & −0.15 [−0.63, 0.33] & 1.14 [0.74, 1.55] & 71.85 [67.88, 75.82] \\
{}EEGNet-8,2, final epoch & +22.18 [18.23, 26.12] & 22.18 / 0.00 & 22.18 [18.23, 26.12] & +0.02 [−0.85, 0.89] & 4.03 [2.99, 5.06] & 69.63 [65.17, 74.09] \\
{}EEGNet-8,2, early-stopped & +16.70 [13.99, 19.41] & 16.93 / 0.22 & 17.15 [14.35, 19.95] & −0.17 [−1.03, 0.69] & 4.59 [3.27, 5.92] & 68.80 [64.16, 73.44] \\
{}ShallowConvNet, final epoch & +29.59 [25.18, 34.00] & 29.59 / 0.00 & 29.59 [25.18, 34.00] & +0.17 [−0.64, 0.98] & 3.91 [2.98, 4.84] & 69.41 [65.38, 73.45] \\
{}ShallowConvNet, early-stopped & +23.70 [20.63, 26.76] & 23.87 / 0.17 & 24.04 [20.92, 27.15] & +0.16 [−0.80, 1.11] & 5.51 [4.14, 6.88] & 65.71 [61.21, 70.21] \\
{}ShallowConvNet, weight decay 1, final & +29.67 [25.37, 33.98] & 29.67 / 0.00 & 29.67 [25.37, 33.98] & −0.54 [−1.47, 0.39] & 5.33 [3.95, 6.71] & 69.81 [65.79, 73.83] \\
{}ShallowConvNet, weight decay 1, early-stopped & +23.59 [20.25, 26.94] & 23.79 / 0.20 & 23.99 [20.59, 27.39] & −0.52 [−1.38, 0.33] & 5.16 [3.78, 6.54] & 66.76 [62.23, 71.28] \\
{}TS+LR, C = 100 & +25.46 [21.64, 29.27] & 25.46 / 0.00 & 25.46 [21.64, 29.27] & −0.03 [−0.36, 0.30] & 0.49 [0.13, 0.85] & 69.74 [65.70, 73.79] \\
{}TS+LR, C = $10^{-2}$ & +5.46 [4.34, 6.58] & 5.46 / 0.00 & 5.46 [4.34, 6.58] & +0.05 [−0.39, 0.48] & 1.45 [0.92, 1.98] & 67.82 [63.72, 71.93] \\
{}TS+LR, C = $10^{-4}$ & +0.57 [0.12, 1.02] & 0.57 / 0.00 & 0.57 [0.12, 1.02] & −0.05 [−0.24, 0.15] & 0.16 [−0.03, 0.35] & 52.84 [50.61, 55.08] \\
{}TS+LR, C = 1, 120 training trials & +20.34 [17.02, 23.65] & 20.34 / 0.00 & 20.34 [17.02, 23.65] & not run (design) & not run (design) & 69.51 [65.42, 73.60] \\*
{}TS+LR, C = 1, 60 training trials & +21.61 [18.22, 25.00] & 21.61 / 0.00 & 21.61 [18.22, 25.00] & not run (design) & not run (design) & 66.87 [62.81, 70.93] \\*
\noalign{\vskip\aboverulesep\hrule height\heavyrulewidth\nobreak\vskip\belowrulesep\nobreak}
\multicolumn{7}{@{}p{\linewidth}@{}}{\footnotesize \textit{Note.} The placebo signed contrast is multiplied by a sign drawn at random before any outcome, so its expectation is zero by construction for any pipeline, conditional on the fitted predictions; its absolute counterpart (placebo disagreement) is not sign-randomised and measures how many decisions switch between two refits that differ by one copied training row, without exposing a scored trial. The TS+LR training-size ladder had no placebo arm.}\\
\end{longtable}}

\Needspace{12\baselineskip}
{\footnotesize\setlength{\tabcolsep}{3pt}
\begin{longtable}{@{}>{\RaggedRight\arraybackslash}p{0.2691\linewidth}>{\RaggedRight\arraybackslash}p{0.1345\linewidth}>{\RaggedRight\arraybackslash}p{0.1345\linewidth}>{\RaggedRight\arraybackslash}p{0.1345\linewidth}>{\RaggedRight\arraybackslash}p{0.1345\linewidth}>{\RaggedRight\arraybackslash}p{0.1249\linewidth}@{}}
\multicolumn{6}{@{}p{\linewidth}@{}}{\small\RaggedRight \textbf{Table S48.} Paired comparisons on the matched base (54 participants; differences of participant values, mean [95~\% t interval]; descriptive, no multiplicity adjustment).}\\[3pt]
\toprule
{}contrast & d & calibrated d & $d_{\mathrm{std}}$ & signed BA contrast & clean BA \\
\midrule
\endfirsthead
\multicolumn{6}{l}{\footnotesize\itshape (continued)}\\
\toprule
{}contrast & d & calibrated d & $d_{\mathrm{std}}$ & signed BA contrast & clean BA \\
\midrule
\endhead
{}EEGNet final − TS+LR & +4.38 [3.33, 5.44] & −0.21 [−1.29, 0.88] & +0.206 [0.151, 0.260] & +4.24 [1.45, 7.04] & −2.22 [−4.19, −0.26] \\
{}ShallowConvNet final − TS+LR & +21.18 [17.73, 24.63] & +8.94 [7.07, 10.80] & +0.758 [0.645, 0.872] & +11.66 [8.58, 14.74] & −2.44 [−4.19, −0.69] \\
{}ShallowConvNet final − EEGNet final & +16.80 [13.93, 19.67] & +9.14 [7.76, 10.52] & +0.553 [0.478, 0.627] & +7.42 [4.69, 10.14] & −0.22 [−1.14, 0.71] \\
{}EEGNet early-stopped − TS+LR & −1.01 [−2.10, 0.09] & −0.22 [−1.30, 0.85] & +0.075 [0.036, 0.113] & −1.23 [−3.48, 1.02] & −3.05 [−5.15, −0.96] \\
{}ShallowConvNet early-stopped − TS+LR & +7.93 [5.98, 9.89] & +3.22 [1.27, 5.18] & +0.389 [0.318, 0.460] & +5.77 [3.42, 8.12] & −6.14 [−8.30, −3.99] \\
{}EEGNet early-stopped − final & −5.39 [−6.80, −3.98] & −0.02 [−0.31, 0.28] & −0.131 [−0.172, −0.090] & −5.47 [−7.86, −3.09] & −0.83 [−1.19, −0.48] \\
{}ShallowConvNet early-stopped − final & −13.25 [−16.86, −9.64] & −5.71 [−7.00, −4.42] & −0.370 [−0.473, −0.266] & −5.89 [−8.76, −3.03] & −3.70 [−4.55, −2.86] \\*
{}TS+LR on 240 trials − archived TS+LR on 300 trials (same pairs) & +0.57 [0.40, 0.74] & not applicable & not applicable & +1.16 [−0.13, 2.45] & not applicable \\*
\noalign{\vskip\aboverulesep\hrule height\heavyrulewidth\nobreak\vskip\belowrulesep\nobreak}
\multicolumn{6}{@{}p{\linewidth}@{}}{\footnotesize \textit{Note.} Calibrated differences that involve a network rest on cells whose calibration was not identified (Table S46) and are descriptive; an interval that includes zero does not show that two pipelines respond equally. The last row compares the new TS+LR fits with the archived 300-trial TS+LR probabilities on the same pairs; the archive has no validation set, so only d and decisions are available.}\\
\end{longtable}}

\needspace{4\baselineskip}The matched-base analysis yielded the following observations:\nopagebreak[4]

\begin{itemize}
\item In every standard and early-stopped cell, the own copy changed d, $d_{\mathrm{std}}$ and decisions, with every interval excluding zero; the calibrated intervals also excluded zero but are descriptive in the four network cells, whose calibration was not identified. Losses were rare (at most 0.22~\% of scored trials).
\item Every signed placebo interval of these cells contained zero. Placebo disagreement was 1.14~\% for TS+LR and 3.91--5.51~\% for the network cells: two refits that differ by one copied training row, without exposing a scored trial, already switch some network decisions. The own-copy disagreement was 3.7--15.7 times larger in every cell.
\item Inverse temperatures reached a bound for 4.72~\% of the TS+LR standard pairs (identified under the rule) and for 5.46--13.15~\% of the pairs of the four network cells (not identified), mostly because an arm's validation margins were not positive on average (lower bound of $\beta$) or the arm separated its 60 validation trials perfectly (upper bound of $\beta$). The two sensitivity versions changed the calibrated means of these five cells by at most 0.38 probability points. \textit{Not identified} is the protocol's label for these cells, with 60 validation trials and these bounds; it is not a proof that the temperature cannot be identified, and it depends on the subset and the bounds: on the development participants alone the ShallowConvNet standard cell met the rule (4.72~\%), whereas the TS+LR standard cell exceeded 5~\% with the narrower bounds or on the confirmation participants alone (note to Table S46).
\item EEGNet's excess over TS+LR at the final epoch was clear in d, $d_{\mathrm{std}}$ and decisions but was not detected in $d_{\mathrm{cal}}$, a descriptive reading for EEGNet (Table S48); the standardised and calibrated readings therefore do not lead to the same conclusion for this pair, and a calibrated interval that includes zero does not show equal responses. At the final epoch, ShallowConvNet exceeded both other pipelines in d, $d_{\mathrm{std}}$ and decisions (its calibrated values, also larger, are descriptive).
\end{itemize}

\Needspace{12\baselineskip}
{\footnotesize\setlength{\tabcolsep}{3pt}
\begin{longtable}{@{}>{\RaggedRight\arraybackslash}p{0.2797\linewidth}>{\RaggedRight\arraybackslash}p{0.1640\linewidth}>{\RaggedRight\arraybackslash}p{0.1254\linewidth}>{\RaggedRight\arraybackslash}p{0.1350\linewidth}>{\RaggedRight\arraybackslash}p{0.2411\linewidth}@{}}
\multicolumn{5}{@{}p{\linewidth}@{}}{\small\RaggedRight \textbf{Table S49.} Post hoc rescaling of the same stored predictions (every logit of both arms × 0.1 and × 10, and arm A × 0.1 with arm B × 10). Largest change over pairs and the three rescalings.}\\[3pt]
\toprule
{}cell & decisions, disagreement and clean BA bit-identical & max change, $d_{\mathrm{std}}$ & max change, calibrated d & d: original → × 0.1 / × 10 \\
\midrule
\endfirsthead
\multicolumn{5}{l}{\footnotesize\itshape (continued)}\\
\toprule
{}cell & decisions, disagreement and clean BA bit-identical & max change, $d_{\mathrm{std}}$ & max change, calibrated d & d: original → × 0.1 / × 10 \\
\midrule
\endhead
{}TS+LR, C = 1 & yes & \mbox{$1.6\times10^{-15}$} & \mbox{$2.7\times10^{-1}$} & 9.64 → 1.19 / 17.58 \\
{}EEGNet final & yes & \mbox{$8.9\times10^{-16}$} & \mbox{$9.2\times10^{-1}$} & 13.96 → 1.93 / 22.37 \\
{}EEGNet early-stopped & yes & \mbox{$2.7\times10^{-15}$} & \mbox{$1.3\times10^{-2}$} & 8.57 → 1.19 / 15.64 \\
{}ShallowConvNet final & yes & \mbox{$8.9\times10^{-16}$} & \mbox{$1.9\times10^{0}$} & 30.80 → 11.41 / 29.47 \\
{}ShallowConvNet early-stopped & yes & \mbox{$1.1\times10^{-15}$} & \mbox{$9.6\times10^{0}$} & 17.57 → 4.24 / 23.38 \\
{}ShallowConvNet, weight decay 1, final & yes & \mbox{$8.9\times10^{-16}$} & \mbox{$1.8\times10^{0}$} & 30.56 → 10.00 / 29.79 \\
{}TS+LR, C = $10^{-2}$ & yes & \mbox{$1.1\times10^{-15}$} & \mbox{$2.0\times10^{-1}$} & 0.56 → 0.06 / 3.37 \\*
{}TS+LR, C = $10^{-4}$ & yes & \mbox{$3.6\times10^{-15}$} & \mbox{$3.7\times10^{1}$} & 0.01 → 0.00 / 0.08 \\*
\noalign{\vskip\aboverulesep\hrule height\heavyrulewidth\nobreak\vskip\belowrulesep\nobreak}
\multicolumn{5}{@{}p{\linewidth}@{}}{\footnotesize \textit{Note.} Calibrated d is invariant only where both temperatures stay interior; its largest changes arise from pairs whose temperature reached a bound. d is shown as the unweighted mean over pairs, as in the check, not as the class-balanced participant mean of the other tables. Pure rescaling leaves decisions and $d_{\mathrm{std}}$ unchanged; a change of training recipe (for example the TS+LR penalty) is not a pure rescaling and changes all readings (Table S46).}\\
\end{longtable}}

\begin{figure}[!tbp]
\centering
\includegraphics{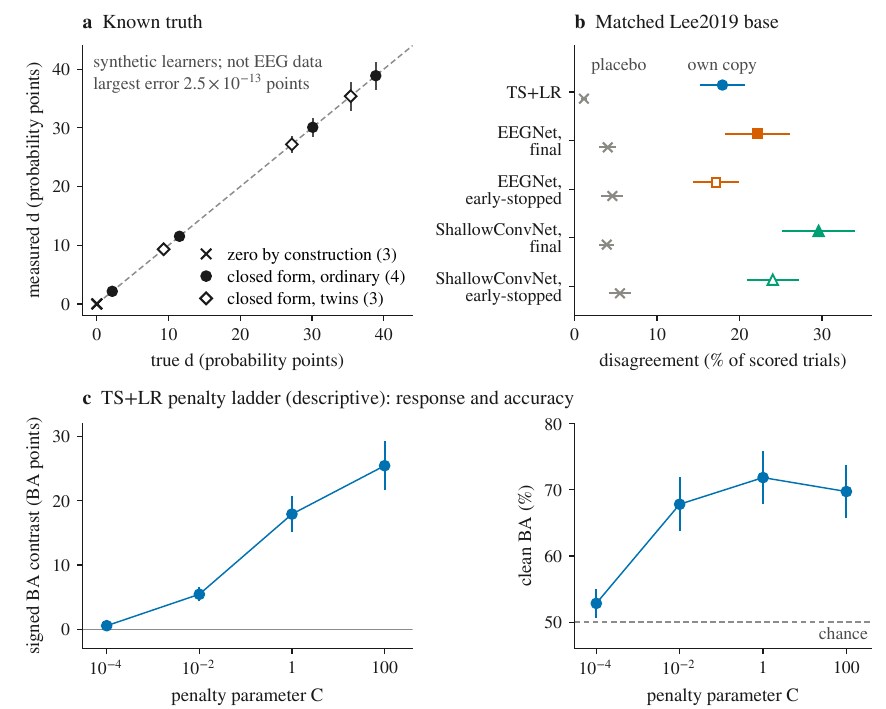}
\par\vspace{4pt}\begin{minipage}{\linewidth}\footnotesize \textbf{Figure S8.} Validation of the trial-level measurement.
(a) Known truth (synthetic learners, not EEG data; the linear cases of Table S44): measured against true identity-swap effect d for the three cases that are zero by construction (crosses) and the seven closed-form cases (filled, ordinary pairs; open, twins), with 95~\% t intervals over 12 synthetic participants, which show variability between synthetic participants, not numerical error; dashed line, identity. The largest pair-level error of the seven closed-form cases against their oracle was $2.5\times10^{-13}$ probability points.
(b) Matched Lee2019 base (54 participants; Table S47): disagreement, the percentage of scored trials that are correct in one arm and incorrect in the other, for the identity swap (own copy; decoder colour and marker, filled final-epoch or deterministic, open early-stopped) and for the placebo swap of the same pairs (grey crosses; separate matched refits that expose no scored trial), with 95~\% t intervals over participants; both are absolute readings of the same endpoint.
(c) TS+LR penalty ladder on the matched base (descriptive; Tables S46 and S47): signed BA contrast (left) and clean BA (right) against the penalty parameter C, with 95 \% t intervals; dashed line, chance.
Values: Tables S44 and S46--S47.\end{minipage}
\end{figure}

\Needspace{6\baselineskip}

\subsection*{S9.5 Recipe dependence}

\begin{itemize}
\item Weakening the penalty from C = 1 to 100 raised d 2.5-fold while $d_{\mathrm{cal}}$ and $d_{\mathrm{std}}$ hardly changed, so most of that change in d followed the logit scale; but the signed BA contrast also rose, from 17.93 to 25.46, which no positive rescaling of fixed logits can produce. Strengthening it to C = $10^{-2}$ reduced d to 0.56 points, but $d_{\mathrm{cal}}$ (2.20; descriptive, calibration not identified) and $d_{\mathrm{std}}$ (0.171) fell less and 5.46~\% of decisions still switched, at a cost of 4.03 points of clean BA; at C = $10^{-4}$ the decoder was near chance (Tables S46 and S47; Figure S8c). Regularisation is therefore not a pure rescaling, and no monotone relation between penalty and response is claimed beyond these four settings.
\item At C = 1, with 60, 120 and 240 training trials, d was 13.09, 11.52 and 9.66 points and $d_{\mathrm{std}}$ 0.659, 0.488 and 0.347 (descriptive).
\item The parameter-free one-step prediction (§S6.1) matched the exact refit at C = 1 (ratio of participant means 1.069; pair-level r 0.957) and at the two strong penalties, but not at C = 100 (ratio 0.78; r 0.73); descriptive.
\item In paired analyses of 54 participants (Table S48), early stopping reduced EEGNet's d and the decision effect, and its $d_{\mathrm{cal}}$ changed by −0.02 [−0.31, 0.28] (descriptive; calibration not identified); for ShallowConvNet it reduced d, $d_{\mathrm{cal}}$ and the decision effect, at a cost of 3.70 points of clean BA.
\item Among development participants only (Table S50), weight decay 100 reduced d to 2.36 (EEGNet) and 3.26 (ShallowConvNet) points but left the own-copy disagreement (25.98~\% and 33.73~\%) at the level of the placebo disagreement (25.95~\% and 33.34~\%), with losses of 6.59 and 12.07 points of clean BA: one-row instability, not a low response.
\end{itemize}

\Needspace{6\baselineskip}

\subsection*{S9.6 The low-response gate}

The low-response gate assessed whether any tested recipe of the three pipelines retained useful accuracy while responding negligibly to a trial's own copy.

The candidates, in the declared order, were as follows: for TS+LR, C = $10^{-2}$ and $10^{-4}$; for each network, the early-stopped read-out with weight decay 0, then the final and early-stopped read-outs with weight decay 1, 10 and 100.

The following margins were fixed before any outcome and were not changed: calibrated signed d within ±0.25 probability points (about one fifth of the smallest identity-swap effect of Table 3a, +1.18 for HS-Stroke TS+LR; Table S17); signed BA contrast within ±1 BA point (half the 2-BA relevance threshold of §S5.1); disagreement below 2~\% (chosen to match the same 2-BA threshold: because the absolute signed BA contrast never exceeds the disagreement, this bounds the signed BA contrast of a single own copy on the same paired trials below 2 BA points; it does not bound benchmark inflation, rankings or selection);  calibrated absolute response below 1 probability point; clean BA non-inferior to the standard recipe with a margin of 3 BA points; and calibration identified. Each criterion used one-sided t bounds \parencite{Schuirmann1987} at $\alpha' = 0.05/3$, a Bonferroni split over the three pipeline-level claims, and the gate required every criterion jointly (intersection--union; \cite{Berger1982}): rejected if any criterion failed, otherwise not evaluable if any criterion could not be evaluated, and established only if all passed.

Before any outcome, it was stated that, with 36 confirmation participants and 40 scored trials each, the 2~\% disagreement bound would be attainable only if the true flip rate was at most about 1.2~\%, and the ±1 BA bound only if it was below about 2.5~\% with no systematic gain.

During development selection (Table S50), a candidate was eligible if its mean clean BA was at most 3 points below its standard recipe and its calibration was identified (and, for TS+LR, its solver converged); the eligible candidate with the smallest mean disagreement would be selected. TS+LR and EEGNet had no eligible candidate. ShallowConvNet with weight decay 1 at the final epoch was the only eligible candidate (exactly 18 of 360 pairs at a temperature bound, 5.00~\%; clean BA +0.26 points) and was selected.

The proportion of pairs reaching a temperature bound was calculated directly from their count to avoid floating-point rounding errors at the 5~\% threshold. This computational correction was introduced after the linear development diagnostics but before the network development summaries and confirmation analyses (Table S16). The correction affected the eligibility of the ShallowConvNet candidate, which subsequently failed the confirmation criteria.

On the 36 confirmation participants (Table S51), the ShallowConvNet candidate was rejected: the signed BA contrast and the disagreement exceeded their margins, and its clean BA passed non-inferiority. Its calibration was not identified (5.97~\% of pairs at a bound), so the calibrated signed d and the calibrated absolute response, whose numerical bounds also exceeded their margins, are descriptive and do not carry the rejection. The gates of TS+LR and EEGNet were not evaluable, because neither had an eligible development candidate.

For the networks, the placebo disagreement of the standard and early-stopped cells (3.91--5.51~\%) exceeded the absolute margin of 2~\%, and so did their placebo calibrated absolute response (1.99--2.53 points against 1 point; descriptive, because the identification of the placebo arms' calibration was not assessed). These placebo values are empirical references for the recipes tested, not lower bounds: they do not imply that another recipe's own-copy response must exceed them, nor that such a recipe's own placebo disagreement would have to fall below them. They do limit the interpretation of the gate for these networks, because even the placebo swaps of the standard recipes, which expose no scored trial, exceeded the absolute margins, and their flip rates also exceed the flip rate of about 2.5~\% below which the ±1 bound on the signed BA contrast was attainable with 36 participants (see the precision assessment above), so the signed criterion was similarly hard to meet. A future gate of this kind could set its margins relative to the no-exposure reference; this is a suggestion, not part of the protocol, and no gate was changed. None of this shows that a low response cannot be achieved.

No empirical low response was established. The only setting with a near-zero response (TS+LR, C = $10^{-4}$; disagreement 0.57~\%) did not decode usefully (clean BA 52.84~\%), and among the settings that decode, the smallest disagreement was 5.46~\% (TS+LR, C = $10^{-2}$), with calibration not identified and a loss of 4.03 points of clean BA. The result is restricted to the recipes, cohort and participants tested.

\Needspace{12\baselineskip}
{\footnotesize\setlength{\tabcolsep}{3pt}
\begin{longtable}{@{}>{\RaggedRight\arraybackslash}p{0.2196\linewidth}>{\RaggedRight\arraybackslash}p{0.0654\linewidth}>{\RaggedRight\arraybackslash}p{0.0794\linewidth}>{\RaggedRight\arraybackslash}p{0.0794\linewidth}>{\RaggedRight\arraybackslash}p{0.0841\linewidth}>{\RaggedRight\arraybackslash}p{0.0841\linewidth}>{\RaggedRight\arraybackslash}p{0.0794\linewidth}>{\RaggedRight\arraybackslash}p{0.0935\linewidth}>{\RaggedRight\arraybackslash}p{0.1075\linewidth}@{}}
\multicolumn{9}{@{}p{\linewidth}@{}}{\small\RaggedRight \textbf{Table S50.} Development selection (18 development participants; point estimates, no test). A candidate was eligible if its mean clean BA was at most 3 points below its pipeline's standard cell and its calibration was identified (at most 5 \% of pairs at a temperature bound, counted as pairs/size after amendment 1); among eligible candidates the one with the smallest mean disagreement would be selected.}\\[3pt]
\toprule
{}candidate cell & d & calibrated d & signed BA contrast & dis\-agree\-ment (\%) & placebo dis\-agree\-ment (\%) & clean BA − standard & pairs at a bound (\%) & status \\
\midrule
\endfirsthead
\multicolumn{9}{l}{\footnotesize\itshape (continued)}\\
\toprule
{}candidate cell & d & calibrated d & signed BA contrast & dis\-agree\-ment (\%) & placebo dis\-agree\-ment (\%) & clean BA − standard & pairs at a bound (\%) & status \\
\midrule
\endhead
{}TS+LR, C = $10^{-2}$ & 0.55 & 2.14 & 5.70 & 5.70 & 1.69 & −3.94 & 13.33 & not eligible \\
{}TS+LR, C = $10^{-4}$ & 0.01 & 0.14 & 0.00 & 0.00 & 0.00 & −19.86 & 17.50 & not eligible \\
{}EEGNet, early-stopped & 9.67 & 9.49 & 16.45 & 16.76 & 4.19 & −0.50 & 11.11 & not eligible \\
{}EEGNet, weight decay 1, final & 15.71 & 9.86 & 23.07 & 23.07 & 5.74 & +0.67 & 13.33 & not eligible \\
{}EEGNet, weight decay 1, early-stopped & 10.51 & 10.23 & 17.37 & 17.65 & 6.64 & +0.18 & 10.56 & not eligible \\
{}EEGNet, weight decay 10, final & 13.35 & 8.13 & 19.59 & 29.62 & 25.18 & −0.68 & 14.17 & not eligible \\
{}EEGNet, weight decay 10, early-stopped & 11.45 & 11.85 & 20.83 & 23.45 & 17.63 & +2.10 & 10.00 & not eligible \\
{}EEGNet, weight decay 100, final & 2.36 & 1.68 & 4.81 & 25.98 & 25.95 & −6.59 & 26.11 & not eligible \\
{}EEGNet, weight decay 100, early-stopped & 1.80 & 2.59 & 6.58 & 18.29 & 16.31 & −2.16 & 12.50 & not eligible \\
{}ShallowConvNet, early-stopped & 19.99 & 14.05 & 25.73 & 26.23 & 4.92 & −3.65 & 11.94 & not eligible \\
{}ShallowConvNet, weight decay 1, final & 32.62 & 20.52 & 31.63 & 31.63 & 4.94 & +0.26 & 5.00 & selected \\
{}ShallowConvNet, weight decay 1, early-stopped & 20.62 & 15.26 & 25.65 & 25.88 & 4.88 & −2.50 & 11.39 & not eligible \\
{}ShallowConvNet, weight decay 10, final & 21.13 & 12.21 & 24.81 & 36.06 & 33.50 & −5.00 & 3.06 & not eligible \\
{}ShallowConvNet, weight decay 10, early-stopped & 24.46 & 20.34 & 27.39 & 27.67 & 12.31 & +0.88 & 8.06 & not eligible \\
{}ShallowConvNet, weight decay 100, final & 3.26 & 2.04 & 7.96 & 33.73 & 33.34 & −12.07 & 18.06 & not eligible \\*
{}ShallowConvNet, weight decay 100, early-stopped & 4.57 & 6.41 & 16.86 & 23.57 & 15.80 & −5.24 & 7.50 & not eligible \\*
\noalign{\vskip\aboverulesep\hrule height\heavyrulewidth\nobreak\vskip\belowrulesep\nobreak}
\multicolumn{9}{@{}p{\linewidth}@{}}{\footnotesize \textit{Note.} Development only: the weight-decay settings 10 and 100 (both networks) and 1 (EEGNet) were not run on the confirmation participants (\textit{not run (design)} for that set). Heavy weight decay reduced d but not disagreement, which stayed at the level of its placebo (one-row instability), at a loss of clean BA; it is not a low-response recipe. The ShallowConvNet candidate had exactly 18 of 360 pairs at a bound (5.00 \%), eligible under the written rule only after amendment 1; without it no ShallowConvNet candidate would have been eligible and the overall status would be the same.}\\
\end{longtable}}

\Needspace{16\baselineskip}
\Needspace{12\baselineskip}
{\footnotesize\setlength{\tabcolsep}{3pt}
\begin{longtable}{@{}>{\RaggedRight\arraybackslash}p{0.1871\linewidth}>{\RaggedRight\arraybackslash}p{0.1969\linewidth}>{\RaggedRight\arraybackslash}p{0.1969\linewidth}>{\RaggedRight\arraybackslash}p{0.1280\linewidth}>{\RaggedRight\arraybackslash}p{0.2363\linewidth}@{}}
\multicolumn{5}{@{}p{\linewidth}@{}}{\small\RaggedRight \textbf{Table S51.} Low-response gate on the 36 confirmation participants: the locked ShallowConvNet candidate (weight decay 1, final epoch) against its standard recipe. Each criterion uses one-sided bounds at $\alpha' = 0.05/3$ (Bonferroni over the three pipeline-level claims); the gate is an intersection--union test, rejected if any criterion fails. Mean [lower, upper one-sided bound].}\\[3pt]
\toprule
{}criterion & margin & candidate & status & standard recipe, same margins \\
\midrule
\endfirsthead
\multicolumn{5}{l}{\footnotesize\itshape (continued)}\\
\toprule
{}criterion & margin & candidate & status & standard recipe, same margins \\
\midrule
\endhead
{}calibrated signed d & equivalence, ±0.25 probability points & +16.44 [13.48, 19.41] & fails (margin exceeded); descriptive, calibration not identified & +16.39 [13.45, 19.34], fails (margin exceeded); descriptive, calibration not identified \\
{}signed BA contrast & equivalence, ±1 BA point & +28.70 [22.54, 34.86] & fails (margin exceeded) & +28.13 [22.05, 34.21], fails (margin exceeded) \\
{}disagreement & upper bound below 2 \% & 28.70 [22.54, 34.86] & fails (margin exceeded) & 28.13 [22.05, 34.21], fails (margin exceeded) \\
{}calibrated absolute response & upper bound below 1 probability point & 16.66 [13.71, 19.62] & fails (margin exceeded); descriptive, calibration not identified & 16.49 [13.54, 19.44], fails (margin exceeded); descriptive, calibration not identified \\
{}clean BA − standard recipe & lower bound above −3 BA points & +0.46 [0.10, 0.83] & passes & not applicable \\*
{}calibration identified & at most 5 \% of pairs at a bound & 5.97 \% & not evaluable & 5.83 \%, not evaluable \\*
\noalign{\vskip\aboverulesep\hrule height\heavyrulewidth\nobreak\vskip\belowrulesep\nobreak}
\multicolumn{5}{@{}p{\linewidth}@{}}{\footnotesize \textit{Note.} Gate: rejected. TS+LR and EEGNet: no eligible development candidate, gate not evaluable. Overall status: no empirical low response established among the tested recipes. The right-hand column reads the standard recipe against the same margins, descriptively. The rejection rests on the signed BA contrast and the disagreement; the calibrated rows report their numerical status as computed, but they are descriptive because calibration was not identified for either the candidate or the standard recipe at confirmation. For the standard and early-stopped network recipes, the two absolute margins (2 \% disagreement, 1 probability point) lay below the values of their placebo swaps, which expose no scored trial (Table S47; the placebo calibrated values are descriptive, because the identification of the placebo arms' calibration was not assessed); these placebo values are empirical references, not lower bounds (§S9.6). Descriptively, the candidate's disagreement exceeded its own placebo disagreement by +23.17 [18.13, 28.21] points (mean [95~\% t interval]). The margins were fixed before any outcome and were not changed.}\\
\end{longtable}}

\Needspace{6\baselineskip}

\subsection*{S9.7 Scope and limitations of the validation}

\begin{itemize}
\item The validation covered one cohort (Lee2019), three pipelines and their tested recipes, and exact copies only; the participants and pairs had been analysed before (Table S1).
\item The synthetic component was a construction and software check; it does not show that any EEG decoder behaves like the synthetic learners.
\item With 60 validation trials per arm and the declared bounds, calibration was not identified for the network cells on all 54 participants (some network cells met the rule on the development participants); calibrated network values and contrasts are descriptive and numerically sensitive to the bounds.
\item Network weight decay 10 and 100, and 1 for EEGNet, were run on the 18 development participants only.
\item One correction of how the calibration rule was computed followed the linear development diagnostics and preceded the network development summaries and any confirmation outcome (§S9.6).

\end{itemize}

\FloatBarrier
\section*{S10 Scope of the supplementary analyses}

\addcontentsline{toc}{section}{S10 Scope of the supplementary analyses}

The principal limitations of this study are discussed in Section 6. This section provides additional information on the scope of the supplementary analyses, including experimental conditions not evaluated, shared participants across experiments and the interpretation of the simulation study.

\needspace{4\baselineskip}The following conditions were outside the scope of the study:\nopagebreak[4]

\begin{itemize}
\item EEGNet at the 0.5-s and 1.5-s shifts of the coarse-shift experiments (Table S28);
\item a second foundation model in the sliding-window test (§S4.3);
\item sliding-window strides of 125 and 62.5 ms, excluded on grounds of computational cost before any outcome;
\item TCFormer in the controlled-dose comparison, excluded before any outcome because its earlier contrast rested on a 216-pair subset;
\item any contamination, ranking or selection analysis with the three pretrained models of the feasibility screen (§S4.3);
\item the validation of the trial-level measurement (§S9) on other cohorts, other pipelines, near-duplicates or released checkpoints.
\end{itemize}

\needspace{4\baselineskip}The following analyses shared participants:\nopagebreak[4]

\begin{itemize}
\item Subsequent Lee2019 analyses use the same participant cohort, with pair samples and experimental configurations varying across analyses. These analyses provide new endpoints on previously examined participants rather than independent confirmations.
\item The HS-Stroke analyses share participants and folds, and some benchmark fits are shared with the model comparison (Table S5).
\end{itemize}

The retrospective simulation results (§S7) depend on the specified synthetic data-generating model and its parameter settings.

\FloatBarrier
\section*{S11 References}
\addcontentsline{toc}{section}{S11 References}

\nocite{Altaheri2025,BCIReport2026,Dreyer2023,Jiang2024,Lawhern2018,Lee2019,Lu2026,Luo2026,Schirrmeister2017,Shin2022,Wang2025,Yang2026,Guo2017,Schuirmann1987,Berger1982}
\printbibliography[heading=none]

@article{Aggul2026,
  author = {Aggul, B.},
  title = {{Window leakage in clinical EEG machine learning: matched subject-independent evaluation across ADHD and Parkinson cohorts}},
  date = {2026},
  journaltitle = {Frontiers in Neuroinformatics},
  volume = {20},
  eid = {1930795},
  doi = {10.3389/fninf.2026.1930795}
}

@article{Altaheri2025,
  author = {Altaheri, H. and Karray, F. and Karimi, A.},
  title = {{Temporal convolutional transformer for EEG based motor imagery decoding}},
  date = {2025},
  journaltitle = {Scientific Reports},
  volume = {15},
  eid = {32959},
  doi = {10.1038/s41598-025-16219-7}
}

@article{Barachant2012,
  author = {Barachant, A. and Bonnet, S. and Congedo, M. and Jutten, C.},
  title = {{Multiclass brain--computer interface classification by Riemannian geometry}},
  date = {2012},
  journaltitle = {IEEE Transactions on Biomedical Engineering},
  volume = {59},
  number = {4},
  pages = {920--928},
  doi = {10.1109/TBME.2011.2172210}
}

@article{Barz2020,
  author = {Barz, B. and Denzler, J.},
  title = {{Do we train on test data? Purging CIFAR of near-duplicates}},
  date = {2020},
  journaltitle = {Journal of Imaging},
  volume = {6},
  number = {6},
  eid = {41},
  doi = {10.3390/jimaging6060041}
}

@online{BCIReport2026,
  author = {{BCI Report}},
  title = {{What do the files show once a public EEG dataset is checked end to end?}},
  date = {2026},
  url = {https://bci.report/topics/data-quality/},
  note = {Accessed 2026-11-10; archived releases DOI: 10.5281/zenodo.23123296}
}

@article{Brookshire2024,
  author = {Brookshire, G. and others},
  title = {{Data leakage in deep learning studies of translational EEG}},
  date = {2024},
  journaltitle = {Frontiers in Neuroscience},
  volume = {18},
  eid = {1373515},
  doi = {10.3389/fnins.2024.1373515}
}

@online{Cui2026,
  author = {Cui, H. and Zhu, Y. and Huang, S. and Xu, T.},
  title = {{Shared experimental materials inflate and reorder cross-participant decoding benchmarks}},
  date = {2026},
  publisher = {bioRxiv},
  doi = {10.64898/2026.10.07.757228},
  note = {Version 2 posted 2026-11-10; version 1 posted 2026-10-14 under an earlier title. Preprint}
}

@article{DelPup2025,
  author = {Del Pup, F. and others},
  title = {{The role of data partitioning on the performance of EEG-based deep learning models in supervised cross-subject analysis: a preliminary study}},
  date = {2025},
  journaltitle = {Computers in Biology and Medicine},
  volume = {196},
  eid = {110608},
  doi = {10.1016/j.compbiomed.2025.110608}
}

@article{Dreyer2023,
  author = {Dreyer, P. and Roc, A. and Pillette, L. and Rimbert, S. and Lotte, F.},
  title = {{A large EEG database with users' profile information for motor imagery brain-computer interface research}},
  date = {2023},
  journaltitle = {Scientific Data},
  volume = {10},
  eid = {580},
  doi = {10.1038/s41597-023-02445-z}
}

@article{Efron1979,
  author = {Efron, B.},
  title = {{Bootstrap methods: another look at the jackknife}},
  date = {1979},
  journaltitle = {Annals of Statistics},
  volume = {7},
  number = {1},
  pages = {1--26},
  doi = {10.1214/aos/1176344552}
}

@inproceedings{Feldman2020,
  author = {Feldman, V. and Zhang, C.},
  title = {{What neural networks memorize and why: discovering the long tail via influence estimation}},
  date = {2020},
  booktitle = {NeurIPS 33},
  eprint = {2008.03703},
  eprinttype = {arxiv},
  url = {https://arxiv.org/abs/2008.03703}
}

@inproceedings{Ilyas2022,
  author = {Ilyas, A. and Park, S. M. and Engstrom, L. and Leclerc, G. and Madry, A.},
  title = {{Datamodels: understanding predictions with data and data with predictions}},
  date = {2022},
  booktitle = {ICML 2022},
  eprint = {2202.00622},
  eprinttype = {arxiv},
  url = {https://arxiv.org/abs/2202.00622},
  note = {PMLR 162}
}

@inproceedings{Jiang2024,
  author = {Jiang, W.-B. and Zhao, L.-M. and Lu, B.-L.},
  title = {{Large brain model for learning generic representations with tremendous EEG data in BCI}},
  date = {2024},
  booktitle = {ICLR 2024},
  eprint = {2405.18765},
  eprinttype = {arxiv},
  url = {https://arxiv.org/abs/2405.18765}
}

@online{Kilgallen2025,
  author = {Kilgallen, J. A. and Pearlmutter, B. A. and Siskind, J. M.},
  title = {{The repeated-stimulus confound in electroencephalography}},
  date = {2025},
  eprint = {2508.00531},
  eprinttype = {arxiv},
  url = {https://arxiv.org/abs/2508.00531},
  note = {Preprint}
}

@inproceedings{Koh2017,
  author = {Koh, P. W. and Liang, P.},
  title = {{Understanding black-box predictions via influence functions}},
  date = {2017},
  booktitle = {ICML 2017},
  eprint = {1703.04730},
  eprinttype = {arxiv},
  url = {https://arxiv.org/abs/1703.04730}
}

@article{Lawhern2018,
  author = {Lawhern, V. J. and others},
  title = {{EEGNet: a compact convolutional neural network for EEG-based brain--computer interfaces}},
  date = {2018},
  journaltitle = {Journal of Neural Engineering},
  volume = {15},
  number = {5},
  eid = {056013},
  doi = {10.1088/1741-2552/aace8c}
}

@article{Lee2019,
  author = {Lee, M.-H. and others},
  title = {{EEG dataset and OpenBMI toolbox for three BCI paradigms: an investigation into BCI illiteracy}},
  date = {2019},
  journaltitle = {GigaScience},
  volume = {8},
  number = {5},
  doi = {10.1093/gigascience/giz002},
  eid = {giz002}
}

@inproceedings{Lei2025,
  author = {Lei, P. and Wu, M. and Yi, W. and Mo, H.},
  title = {{Impact of trial-wise and test data leakage on EEG-based emotion classification}},
  date = {2025},
  booktitle = {Proc. 1st Workshop on 4D Micro-Expression Recognition (4DMR 2025) at IJCAI 2025},
  note = {CEUR-WS Vol-4115, 69--77}
}

@article{Li2021,
  author = {Li, R. and others},
  title = {{The perils and pitfalls of block design for EEG classification experiments}},
  date = {2021},
  journaltitle = {IEEE TPAMI},
  volume = {43},
  number = {1},
  pages = {316--333},
  doi = {10.1109/TPAMI.2020.2973153}
}

@online{Lin2026,
  author = {Lin, J.-Y. and Wu, Y. C. and Jung, T.-P.},
  title = {{The identity trap in EEG foundation models: a diagnostic audit}},
  date = {2026},
  eprint = {2606.06647},
  eprinttype = {arxiv},
  url = {https://arxiv.org/abs/2606.06647},
  note = {(preprint)}
}

@article{Lu2026,
  author = {Lu, R. and Luo, J. and Zhong, S.-H. and Gao, T.},
  title = {{An upper-limb motor imagery EEG dataset of chronic stroke patients}},
  date = {2026},
  journaltitle = {Scientific Data},
  volume = {13},
  eid = {1509},
  doi = {10.1038/s41597-026-07742-x}
}

@online{Luo2026,
  author = {Luo, J.},
  title = {{HS Stroke dataset: an upper-limb motor imagery EEG dataset of chronic stroke patients}},
  date = {2026},
  organization = {figshare},
  doi = {10.6084/m9.figshare.30747806.v1},
  note = {Analysed version 1 (2026-04-24); updated version 6 (2026-07-24) documents removal of within-session duplicates; version 6 DOI: 10.6084/m9.figshare.30747806.v6}
}

@inproceedings{Magar2022,
  author = {Magar, I. and Schwartz, R.},
  title = {{Data contamination: from memorization to exploitation}},
  date = {2022},
  booktitle = {Proc. ACL 2022 (Short Papers)},
  doi = {10.18653/v1/2022.acl-short.18},
  note = {157--165}
}

@article{Nichols2002,
  author = {Nichols, T. E. and Holmes, A. P.},
  title = {{Nonparametric permutation tests for functional neuroimaging: a primer with examples}},
  date = {2002},
  journaltitle = {Human Brain Mapping},
  volume = {15},
  number = {1},
  pages = {1--25},
  doi = {10.1002/hbm.1058}
}

@article{Pregibon1981,
  author = {Pregibon, D.},
  title = {{Logistic regression diagnostics}},
  date = {1981},
  journaltitle = {Annals of Statistics},
  volume = {9},
  number = {4},
  pages = {705--724},
  doi = {10.1214/aos/1176345513}
}

@article{Rad2020,
  author = {Rad, K. R. and Maleki, A.},
  title = {{A scalable estimate of the out-of-sample prediction error via approximate leave-one-out cross-validation}},
  date = {2020},
  journaltitle = {JRSS B},
  volume = {82},
  number = {4},
  pages = {965--996},
  doi = {10.1111/rssb.12374}
}

@article{Rangaiah2026,
  author = {Rangaiah, P. K. B. and Kumar, B. P. P. and Augustine, R.},
  title = {{Duplicate leakage and evaluation integrity on a public synthetic sleep-health tabular dataset: a methodological case study}},
  date = {2026},
  journaltitle = {Computers in Biology and Medicine},
  volume = {216},
  eid = {111943},
  doi = {10.1016/j.compbiomed.2026.111943}
}

@online{Roth2026,
  author = {Roth, S.},
  title = {{Which leakage types matter? A quantitative landscape across 2,047 benchmark datasets}},
  date = {2026},
  eprint = {2604.04199},
  eprinttype = {arxiv},
  url = {https://arxiv.org/abs/2604.04199},
  note = {(preprint)}
}

@article{Schirrmeister2017,
  author = {Schirrmeister, R. T. and others},
  title = {{Deep learning with convolutional neural networks for EEG decoding and visualization}},
  date = {2017},
  journaltitle = {Human Brain Mapping},
  volume = {38},
  number = {11},
  pages = {5391--5420},
  doi = {10.1002/hbm.23730}
}

@article{Shin2022,
  author = {Shin, H. and Suma, D. and He, B.},
  title = {{Closed-loop motor imagery EEG simulation for brain--computer interfaces}},
  date = {2022},
  journaltitle = {Frontiers in Human Neuroscience},
  volume = {16},
  eid = {951591},
  doi = {10.3389/fnhum.2022.951591}
}

@inproceedings{Wang2025,
  author = {Wang, J. and others},
  title = {{CBraMod: a criss-cross brain foundation model for EEG decoding}},
  date = {2025},
  booktitle = {ICLR 2025},
  eprint = {2412.07236},
  eprinttype = {arxiv},
  url = {https://arxiv.org/abs/2412.07236}
}

@online{Xiao2026,
  author = {Xiao, X. and Cheng, Y.},
  title = {{Contamination inflates scores but rarely reorders large language model leaderboards}},
  date = {2026},
  eprint = {2609.02899},
  eprinttype = {arxiv},
  url = {https://arxiv.org/abs/2609.02899},
  note = {(preprint)}
}

@inproceedings{Yang2026,
  author = {Yang, L. and Sun, Q. and Li, A. and Van Hulle, M. M.},
  title = {{Are EEG foundation models worth it? Comparative evaluation with traditional decoders in diverse BCI tasks}},
  date = {2026},
  booktitle = {ICLR 2026},
  url = {https://openreview.net/forum?id=5Xwm8e6vbh}
}

@online{Zare2026,
  author = {Zare, M.},
  title = {{Stress-Testing EEG Foundation Models for Clinical Decoding: Dataset Identity and Targeted Negative Controls}},
  date = {2026},
  eprint = {2607.24519v1},
  eprinttype = {arxiv},
  url = {https://arxiv.org/abs/2607.24519v1},
  note = {Preprint, version 1 (2026-07-27); later versions of this preprint have different titles}
}

@inproceedings{Zhang2023,
  author = {Zhang, C. and Ippolito, D. and Lee, K. and Jagielski, M. and Tramèr, F. and Carlini, N.},
  title = {{Counterfactual memorization in neural language models}},
  date = {2023},
  booktitle = {NeurIPS 36},
  doi = {10.52202/075280-1708}
}

@article{Berger1982,
  author = {Berger, R. L.},
  title = {{Multiparameter hypothesis testing and acceptance sampling}},
  date = {1982},
  journaltitle = {Technometrics},
  volume = {24},
  number = {4},
  pages = {295--300},
  doi = {10.1080/00401706.1982.10487790}
}

@inproceedings{Guo2017,
  author = {Guo, C. and Pleiss, G. and Sun, Y. and Weinberger, K. Q.},
  title = {{On calibration of modern neural networks}},
  date = {2017},
  booktitle = {Proceedings of the 34th International Conference on Machine Learning},
  series = {Proceedings of Machine Learning Research},
  volume = {70},
  pages = {1321--1330},
  publisher = {PMLR},
  url = {https://proceedings.mlr.press/v70/guo17a.html}
}

@article{Schuirmann1987,
  author = {Schuirmann, D. J.},
  title = {{A comparison of the two one-sided tests procedure and the power approach for assessing the equivalence of average bioavailability}},
  date = {1987},
  journaltitle = {Journal of Pharmacokinetics and Biopharmaceutics},
  volume = {15},
  number = {6},
  pages = {657--680},
  doi = {10.1007/BF01068419}
}
\clearpage
\end{refsection}

\end{document}